\ifx\XeTeXrevision\undefined\pdfoutput=1\fi
\documentclass[conference]{IEEEtran}

\usepackage[T1]{fontenc}
\usepackage{mathptmx}
\usepackage{microtype}
\usepackage{amsmath,amssymb}
\usepackage{graphicx}
\usepackage{placeins}
\usepackage{booktabs}
\usepackage{multirow}
\usepackage{xcolor}
\usepackage{tikz}
\usetikzlibrary{positioning,arrows.meta}
\usepackage[numbers,sort&compress]{natbib}

\usepackage[bookmarks=true,hidelinks]{hyperref}
\usepackage{bm}
\usepackage{listings}

\definecolor{codebg}{HTML}{F7F8FA}
\definecolor{coderule}{HTML}{D6DCE5}
\definecolor{codekw}{HTML}{0B5CAD}
\definecolor{codecmt}{HTML}{4E7A5B}
\definecolor{codestr}{HTML}{A31515}
\definecolor{codefg}{HTML}{1F2328}

\lstdefinestyle{mmpbase}{
  backgroundcolor=\color{codebg},
  rulecolor=\color{coderule},
  basicstyle=\ttfamily\fontsize{7.4}{9.0}\selectfont\color{codefg},
  keywordstyle=\bfseries\color{codekw},
  commentstyle=\itshape\color{codecmt},
  stringstyle=\color{codestr},
  frame=single,
  framerule=0.4pt,
  framesep=4pt,
  xleftmargin=4pt,
  xrightmargin=4pt,
  aboveskip=4pt,
  belowskip=4pt,
  columns=fixed,
  basewidth=0.52em,
  keepspaces=true,
  showstringspaces=false,
  tabsize=4,
  breaklines=true,
  upquote=false,
}
\lstdefinestyle{mmppy}{style=mmpbase,language=Python,morekeywords={as,None,True,False}}
\lstdefinestyle{mmpsh}{style=mmpbase,language=bash,deletekeywords={done},morekeywords={python}}

\newif\ifdraft
\draftfalse
\ifdraft
  \newcommand{\prov}[1]{\textcolor{orange!85!black}{#1}}
\else
  \newcommand{\prov}[1]{#1}
\fi
\newcommand{\AnCpuMin}{\prov{58}}
\newcommand{\AnCpuSafety}{0.8}
\newcommand{\AnCpuSucc}{98.9}
\newcommand{\AnEpisodes}{3,200}
\newcommand{\AnMjwarpS}{252}
\newcommand{\AnMjwarpSafety}{1.7}
\newcommand{\AnMjwarpSucc}{95.5}
\newcommand{\AnMmpMjS}{89}
\newcommand{\AnMmpMjSafety}{1.4}
\newcommand{\AnMmpMjSucc}{96.6}
\newcommand{\AnMmpS}{82}
\newcommand{\AnMmpSafety}{1.3}
\newcommand{\AnMmpSucc}{96.0}
\newcommand{\AnRefFinalIter}{12,500}
\newcommand{\AnRefFinalSucc}{98.7}
\newcommand{\AnRefSameSucc}{94.8}
\newcommand{\AnSpeedCpu}{42}
\newcommand{\AnSpeedMjwarp}{3.1}
\newcommand{\AnTrainBillion}{1.31}
\newcommand{\AnTrainEnvs}{16,384}
\newcommand{\AnTrainHours}{6.7}
\newcommand{\AnTrainIters}{2,500}
\newcommand{\AnTrainSucc}{93.9}
\newcommand{\AvCandidates}{600}
\newcommand{\AvClearMm}{4.11}
\newcommand{\AvInitPx}{11.4}
\newcommand{\AvMarginMm}{4.0}
\newcommand{\AvPairs}{340}
\newcommand{\AvQueries}{1,220}
\newcommand{\AvRotDeg}{1.07}
\newcommand{\AvTransMm}{2.25}
\newcommand{\DexFineMs}{483}
\newcommand{\DexFullMs}{470}
\newcommand{\DexInsertionSpeedup}{6.0}
\newcommand{\DexIsaacSeconds}{2.417}
\newcommand{\DexLiftBf}{20.3}
\newcommand{\DexLiftTf}{15.8}
\newcommand{\DexMlpMs}{80}
\newcommand{\DexMmpSeconds}{0.403}
\newcommand{\DexSmallMs}{140}
\newcommand{\DexWideMs}{216}
\newcommand{\DrBakedWall}{4.26}
\newcommand{\DrCapMs}{10.5}
\newcommand{\DrCapRobots}{39,936}
\newcommand{\DrMjwarpWall}{10.7}
\newcommand{\DuckTimeSaved}{35.4}
\newcommand{\GapActDeg}{2.81}
\newcommand{\GapActMm}{1.08}
\newcommand{\GapActSucc}{50}
\newcommand{\GapCands}{96}
\newcommand{\GapClearMm}{4.01}
\newcommand{\GapGearDeg}{0.69}
\newcommand{\GapGearMm}{0.94}
\newcommand{\GapGearSucc}{100}
\newcommand{\GapOpenDeg}{6.4}
\newcommand{\GapOpenMm}{5.56}
\newcommand{\GapOpenSucc}{0}
\newcommand{\GapPassDeg}{10.8}
\newcommand{\GapPassMm}{21.9}
\newcommand{\GapPassSucc}{0}
\newcommand{\GapPlanS}{1.47}
\newcommand{\GapTrials}{30}
\newcommand{\GoBakedCutlassSpeedup}{15.0}
\newcommand{\GoBakedCutlassWallTwo}{5.93}
\newcommand{\GoBakedWall}{30.4}
\newcommand{\GoBakedWpgWall}{10.3}
\newcommand{\GoCrossRmseMax}{0.058}
\newcommand{\GoCrossRmseMin}{0.030}
\newcommand{\GoMjwarpWall}{89}
\newcommand{\GoSpeedupMjwarp}{2.9}
\newcommand{\GoneMmp}{\prov{3.8}}
\newcommand{\GoneNewton}{\prov{11}}
\newcommand{\GoneTds}{\prov{5.2}}
\newcommand{\NcBatchNet}{0.187}
\newcommand{\NcBatchSolver}{44.8}
\newcommand{\NcDirectMs}{0.093}
\newcommand{\NcDriftPct}{0.075}
\newcommand{\NcFpSixteenFortyK}{1.54}
\newcommand{\NcFpSixteenTenK}{0.39}
\newcommand{\NcFpThirtyTwoTenK}{0.71}
\newcommand{\NcFrames}{3.6}
\newcommand{\NcMatchedFullMs}{0.287}
\newcommand{\NcMatchedHalfMs}{0.187}
\newcommand{\NcNedoMs}{2.237}
\newcommand{\NcNedoPassed}{1,009}
\newcommand{\NcNedoRatio}{12}
\newcommand{\NcOneNet}{0.049}
\newcommand{\NcOneSolver}{9.90}
\newcommand{\NcOneSpeedup}{202}
\newcommand{\NcParams}{0.78}
\newcommand{\NcPeriodS}{2.0000}
\newcommand{\NcSecRate}{5.9955}
\newcommand{\NcSpeedup}{239}
\newcommand{\OwMaxGib}{24.4}
\newcommand{\OwMaxHumanoids}{200,000}
\newcommand{\OwMaxMs}{124.8}
\newcommand{\OwMjwarpAtSixtyFour}{488}
\newcommand{\OwMjwarpMaxMs}{3,775}
\newcommand{\OwMmpAtSixtyFour}{1.00}
\newcommand{\OwSteelMaxMs}{18.0}
\newcommand{\PaFlipPct}{87}
\newcommand{\PaGearOutMm}{2.03}
\newcommand{\PaMs}{11.6}
\newcommand{\PaNoiseMm}{0.8}
\newcommand{\PaOccPct}{15}
\newcommand{\PaRectOutDeg}{7.04}
\newcommand{\PaRoundOutMm}{0.66}
\newcommand{\PcCamDisagree}{\prov{10}}
\newcommand{\PcClearance}{\prov{0.25}}
\newcommand{\PcClosedStop}{\prov{27}}
\newcommand{\PcFixtureErr}{\prov{2}}
\newcommand{\PcFrames}{\prov{73}}
\newcommand{\PcFriction}{\prov{0.4}}
\newcommand{\PcGearPlay}{\prov{13}}
\newcommand{\PcHoleMax}{\prov{0.85}}
\newcommand{\PcHoleMean}{\prov{0.3}}
\newcommand{\PcInsertMedian}{\prov{3.0}}
\newcommand{\PcMountDeg}{\prov{2.1}}
\newcommand{\PcMountMm}{\prov{21.5}}
\newcommand{\PcPlaneRms}{\prov{0.48}}
\newcommand{\PcPreviewFirst}{\prov{74}}
\newcommand{\PcPreviewMedian}{\prov{2.6}}
\newcommand{\PcPreviewRegrasp}{\prov{21}}
\newcommand{\PcRealOmega}{\prov{24}}
\newcommand{\PcRealZeta}{\prov{0.32}}
\newcommand{\PcReprojAfter}{\prov{15.8}}
\newcommand{\PcReprojBefore}{\prov{24.2}}
\newcommand{\PcSceneTol}{\prov{6}}
\newcommand{\PcSimHidden}{\prov{2}}
\newcommand{\PcSimOmega}{\prov{22.8}}
\newcommand{\PcSimRecovered}{\prov{1.999}}
\newcommand{\PcSimReprojAfter}{\prov{0.51}}
\newcommand{\PcSimReprojBefore}{\prov{34.8}}
\newcommand{\PcSimZeta}{\prov{0.34}}
\newcommand{\PcTouchFit}{\prov{1}}
\newcommand{\PcTouchNominal}{\prov{7--15}}
\newcommand{\PlBigDat}{3.03}
\newcommand{\PlBigNoDat}{2.24}
\newcommand{\PlBigSdf}{2.72}
\newcommand{\PlDatOffMs}{1.05}
\newcommand{\PlDatOffPlateMm}{134.3}
\newcommand{\PlDatOffTableMm}{195.7}
\newcommand{\PlDatOnMs}{1.26}
\newcommand{\PlDatOnPlateMm}{0.02}
\newcommand{\PlDatOnTableMm}{0.000}
\newcommand{\PlOneDat}{0.60}
\newcommand{\PlOneNoDat}{0.43}
\newcommand{\PlOneSdf}{0.53}
\newcommand{\PlOneSteel}{\prov{4.41}}
\newcommand{\PlSessSec}{61}
\newcommand{\PlSixteenDat}{0.71}
\newcommand{\PlSixteenNoDat}{0.53}
\newcommand{\PlSixteenSdf}{0.61}
\newcommand{\PlSixteenSteel}{\prov{20.38}}
\newcommand{\PpForce}{\prov{12.8}}
\newcommand{\PpPreview}{\prov{4,096}}
\newcommand{\PpReplaySpeed}{\prov{0.5}}
\newcommand{\PpSimInsert}{\prov{1023/\allowbreak 1024}}
\newcommand{\PpTrack}{\prov{3}}
\newcommand{\SpongeCorotatedMs}{13.68}
\newcommand{\SpongeCorotatedRms}{0.20}
\newcommand{\SpongeHybridMs}{19.27}
\newcommand{\SpongeHybridRms}{0.27}
\newcommand{\SpongeNedoMs}{18.22}
\newcommand{\SpongeNedoRms}{0.82}
\newcommand{\SpongeNeoMs}{13.23}
\newcommand{\SpongeNeoRms}{0.02}
\newcommand{\SpongeReducedMs}{11.39}
\newcommand{\SpongeReducedRms}{0.40}
\newcommand{\WujiTimeSaved}{11.1}

\newcommand{\MMP}{MMP}

\newcommand{\vect}[1]{\bm{#1}}

\hypersetup{
  pdftitle={Metamorphysics: A GPU Physics Engine for Real2Sim2Real Robotics},
  pdfauthor={Erwin Coumans, Eric Heiden, Stan Birchfield},
  pdfcreator={},
  pdfproducer={}
}

\begin{document}

\title{Metamorphysics: A GPU Physics Engine\\ for Real2Sim2Real Robotics}

\author{%
  \IEEEauthorblockN{Erwin Coumans}
  \IEEEauthorblockA{NVIDIA\\
  \texttt{ecoumans@nvidia.com}}
  \and
  \IEEEauthorblockN{Eric Heiden}
  \IEEEauthorblockA{NVIDIA\\
  \texttt{eheiden@nvidia.com}}
  \and
  \IEEEauthorblockN{Stan Birchfield}
  \IEEEauthorblockA{NVIDIA\\
  \texttt{sbirchfield@nvidia.com}}
}

\makeatletter
\g@addto@macro\@maketitle{%
  \vspace{-10pt}%
  \begin{center}%
    \begin{minipage}[t]{0.318\textwidth}%
      \centering%
      \includegraphics[height=3.85cm,width=\linewidth,keepaspectratio]{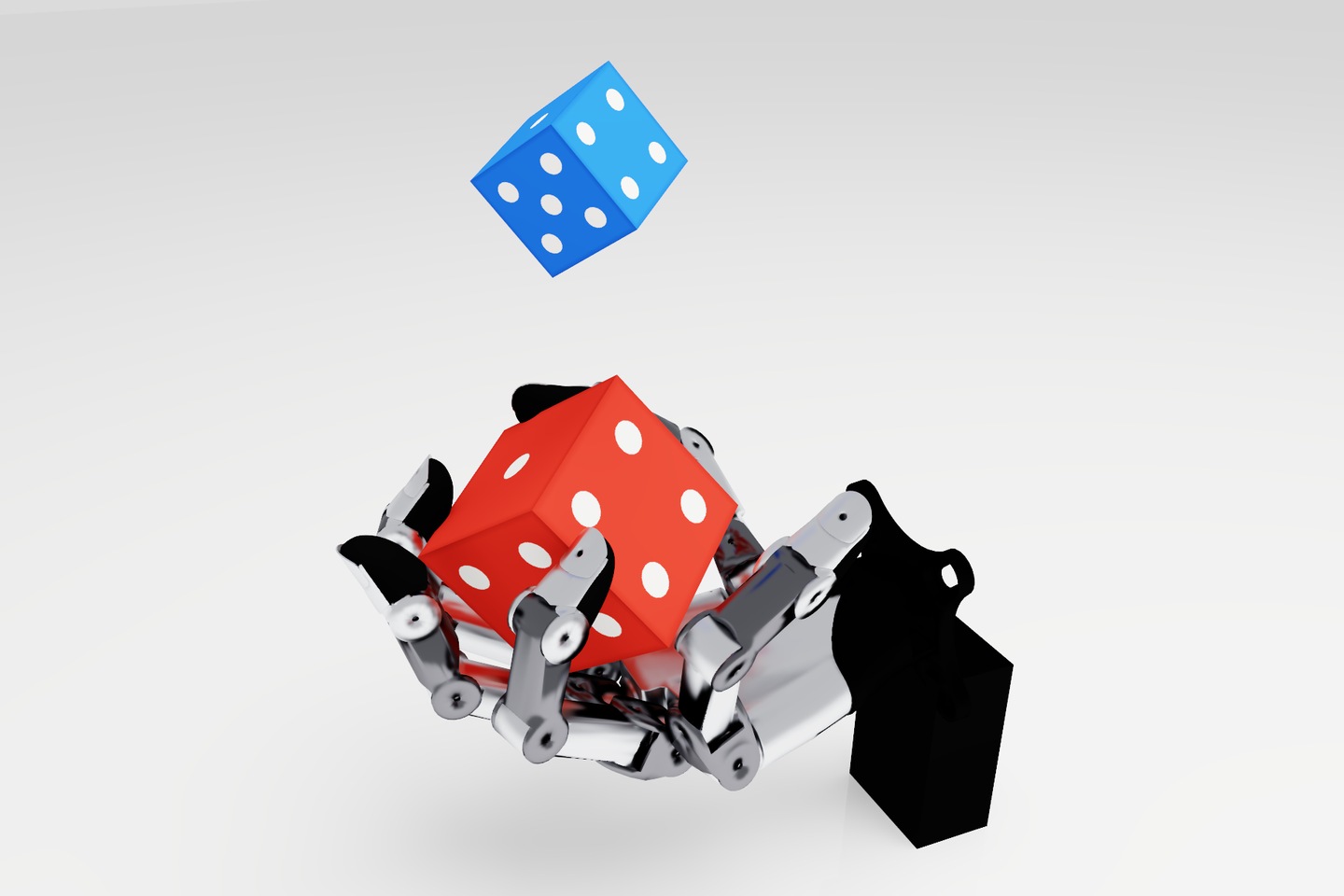}\\[2pt]%
      {\footnotesize (a) Wuji Hand~2 reorientation}%
    \end{minipage}\hfill%
    \begin{minipage}[t]{0.382\textwidth}%
      \centering%
      \includegraphics[height=3.85cm,width=\linewidth,keepaspectratio]{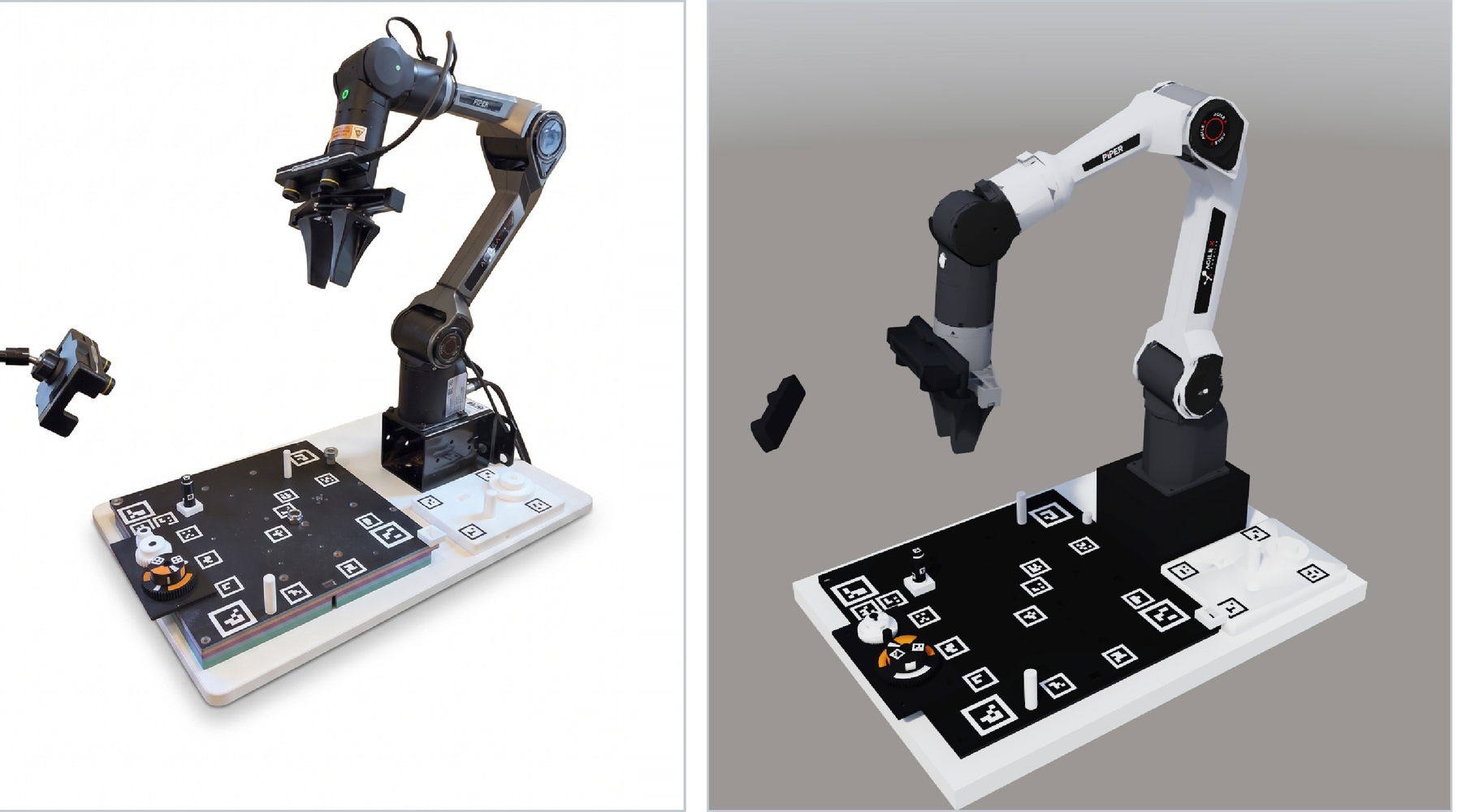}\\[2pt]%
      {\footnotesize (b) Real Piper NIST cell \& calibrated twin}%
    \end{minipage}\hfill%
    \begin{minipage}[t]{0.240\textwidth}%
      \centering%
      \includegraphics[height=3.85cm,width=\linewidth,keepaspectratio]{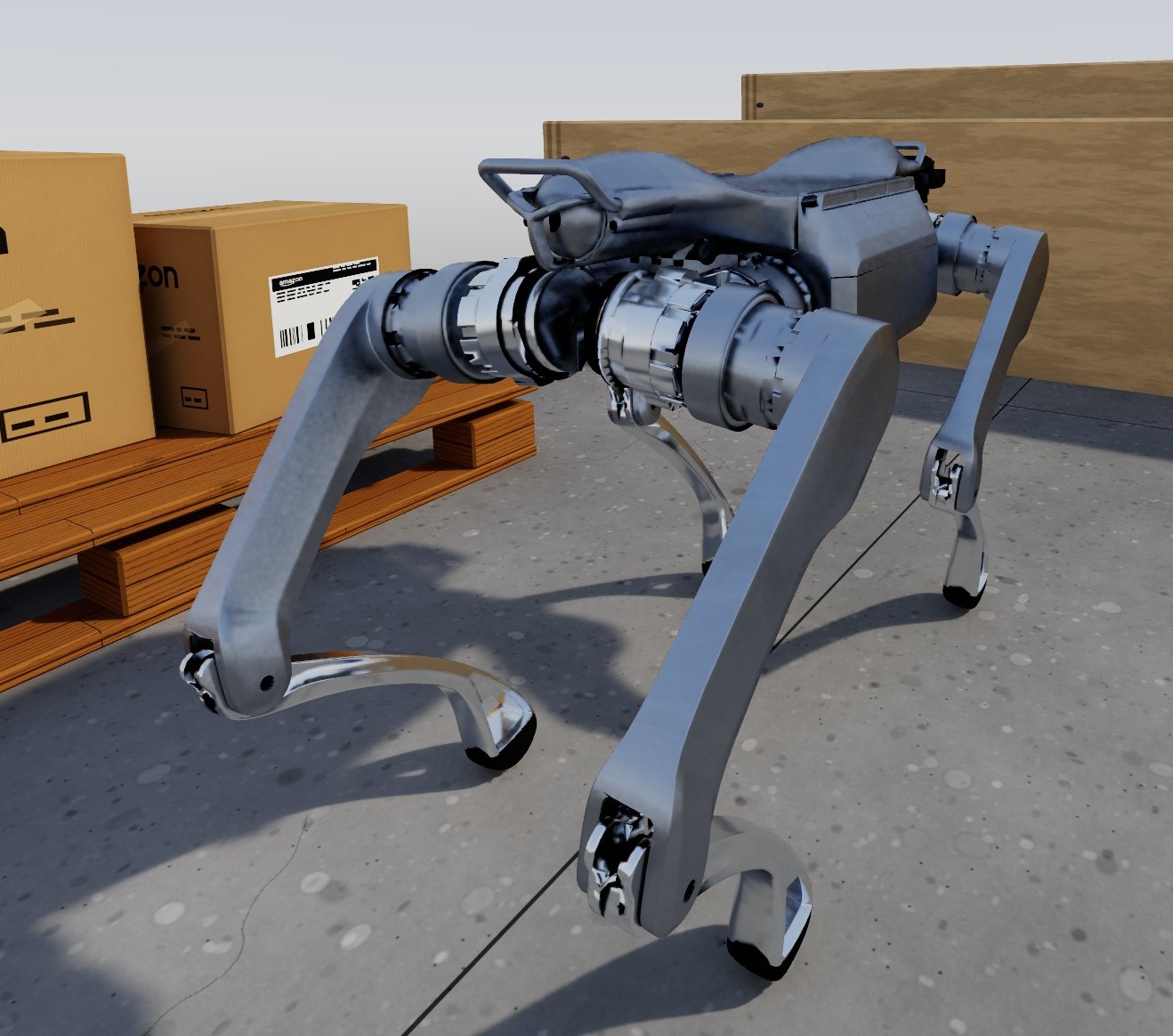}\\[2pt]%
      {\footnotesize (c) ViSiR-Parkour~\cite{wang2026visir}}%
    \end{minipage}\\[3pt]%
    \begin{minipage}{\textwidth}%
      \footnotesize Fig.~1.\hspace{0.5em}Three uses of Metamorphysics (\MMP). (a)~We train 16,384 Wuji hands to reorient a cube in parallel (App.~\ref{app:wuji}). (b)~The digital twin tracks an AgileX Piper arm and the parts on NIST Task Board~1. (c)~On the 34\,m ViSiR-Parkour course~\cite{wang2026visir}, a 20\,ms step for 4,096 Unitree~A2 robots takes 0.98\,ms with simplified sphere contacts and 4.8\,ms with box geometry.%
    \end{minipage}%
  \end{center}%
  \vspace{-12pt}%
}
\makeatother

\maketitle
\setcounter{figure}{1}
\thispagestyle{plain}

\begin{abstract}
Metamorphysics (\MMP) is a GPU physics engine for real-to-sim modeling, policy training in simulation and sim-to-real transfer. It combines Bullet~4, the next generation of Bullet Physics, with articulated dynamics from the Tiny Differentiable Simulator and supports analytical and neural solvers.

\MMP{} runs a calibrated digital twin alongside a real robot. The twin tracks the robot and objects online, comparing observed and predicted motion to reveal gaps between simulation and reality. The robot can preview policies and select camera views to recover the pose of an occluded part. Under simulated occlusion, active viewing reduced median translation error from \GapPassMm{} to \GapActMm\,mm.

From one snapshot of an AgileX Piper cell with NIST Task Board~1, we ran \PpPreview{} parallel rollouts of a gear-lifting policy. In a half-speed open-loop replay, the arm reproduced a regrasp predicted in an earlier preview. A prototype bridge connects the Piper simulation to RoboSimStudio.

By replacing PyTorch PPO with custom CUDA PPO, we capture the CUDA physics engine, CUDA environment and PPO updates in a single CUDA graph. On one RTX~5090, training throughput increased by at least an order of magnitude on three tasks. The speedup over MuJoCo Warp~+ PyTorch PPO was \GoBakedCutlassSpeedup$\times$ for Unitree Go2 locomotion. Against Isaac Lab~+ PyTorch PPO, speedups were \DexLiftBf$\times$ for NVIDIA Dex lifting with matched network widths and 10.2$\times$ for Wuji Hand~2 cube reorientation.

In \MMP{}, simulations can \emph{morph} along a continuum of cost and fidelity during training and inference. A physics curriculum can vary the level of detail, tune solver iteration counts, switch solvers or combine analytical and neural models. In single-seed trials, our curricula cut training-loop time by \DuckTimeSaved\% on MicroDuck and \WujiTimeSaved\% on Wuji Hand~2 compared with using the final physics throughout. We also compare direct state prediction with iterative learned optimization using NeDO.
\end{abstract}

\IEEEpeerreviewmaketitle

\section{Introduction and Hypotheses}
\label{sec:introduction}

As vision-language models, 3D reconstruction tools and video world models advance, a motivating question in robotics is whether purely learned world models should replace explicit physics simulators. We investigate combining both approaches. Just as language models call calculators and verifiers, robots can use explicit, geometry-based tools for precision manipulation. We pair learned perception and control with physics engines, inverse kinematics (IK) solvers, collision-checked motion planners~\cite{sundaralingam2023curobo} and renderers. This follows Goldberg's proposal to combine learning with what he calls ``good old-fashioned engineering'' (GOFE)~\cite{goldberg2025gofe}.

Sim-to-real methods vary simulator parameters during training~\cite{tobin2017domain,peng2018sim} or fit them to real trajectories~\cite{chebotar2019closing,ramos2019bayessim,memmel2024asid}. What can a robot do with its simulator after training?

Bullet~4 --- Metamorphysics (\MMP) runs an \emph{online digital twin} alongside a physical robot. From a single snapshot of our assembly cell, the twin can preview thousands of policy rollouts in parallel. As the arm moves, we use camera and joint measurements to update the twin and check its predictions.

The twin can also guide \emph{active perception}. In our assembly task, a gear has just \PcClearance\,mm of radial clearance around its pin. Contact can guide the gear into alignment~\cite{whitney1982quasi} or cause it to jam. If the gripper obscures the gear, the twin can render candidate views and check whether the wrist camera can reach a better viewpoint without a collision.

How much physics does a robot need, and when? A \emph{physics curriculum} increases simulation fidelity as the policy learns. On MicroDuck, we first refine the foot geometry from spheres to convex soles, then switch from projected Gauss--Seidel to primal~Newton.

Our CUDA/C++ engine combines Bullet~3's OpenCL rigid body pipeline~\cite{coumans2016} with articulated dynamics from Tiny Differentiable Simulator (TDS)~\cite{heiden2021neuralsim}. For \emph{agentic task-specific optimization}, coding agents specialize dynamics, collision and training kernels. Newton Physics~\cite{newton2025} and its solvers, including MuJoCo Warp~\cite{mujocowarp2025}, provide a foundation for developing and validating these task-specific optimizations. We test Go2 policies in the original Isaac Lab task with MuJoCo Warp. We envision Metamorphysics as a complementary tool within the Newton Physics ecosystem.

Our primary hypothesis concerns the parallel twin in an AgileX Piper cell with NIST Task Board~1~\cite{kimble2020benchmarking}. The others address perception, contact and simulation cost.

\textbf{H1. A parallel twin.} We hypothesize that combining SAM~3, FoundationPose and PPO with calibration, render-and-compare, preview and synchronized logging (Sec.~\ref{sec:loop}) reduces pose disagreement between the twin and the cell below 2\,mm, enables at least 80\% closed-loop assembly success and flags errors before hardware failure.

\textbf{H2. Active perception guided by simulation.} Under occlusion or slip, tracking the part relative to the gripper, selecting a collision-free view and comparing rendered and observed images should halve pose error relative to passive cameras.

\textbf{H3. Large-world GPU scaling and tunneling prevention.} We hypothesize that clearance-preserving geometry, speculative contacts and a geometric correction (Sec.~\ref{sec:solver}) prevent tunneling and limit peak plate overlap to 0.02\,mm. With compiled dynamics and fused GPU PPO (Sec.~\ref{sec:gpu}), we expect \MMP{} to scale better than \href{https://github.com/google-deepmind/mujoco_warp/releases/tag/v4.2.0}{MuJoCo Warp~4.2.0} and STEEL in \href{https://github.com/newton-physics/newton/releases/tag/v1.9.0}{Newton Physics~1.9.0} as the number of parallel training environments or robots in a shared world grows. We base this on the releases at the time of this preprint.

\textbf{H4. Physics Curriculum.} We hypothesize that starting policy training with simplified physics, then refining contact geometry and the solver, reduces training time relative to using the final physics throughout while preserving performance in independent evaluators at equal training transitions (Sec.~\ref{sec:surrogates}). Neural surrogates offer a related way to allocate computation during execution: we expect more than $100\times$ speedup within the training distribution. Switching to the analytical solver during disturbances and returning after sustained agreement with a shadow network should give at least a $10\times$ net speedup in manipulation previews with at most 2\% change in task success. We test the training schedule and execution-time switching separately and compare the clock surrogate with NeDO.

\section{Related Work}
\label{sec:related}

\textbf{Learned dynamics.} World models predict motion in latent, particle or image space~\cite{ha2018world,sanchezgonzalez2020learning,pfaff2021learning,hafner2025mastering}. PhysiCalWorld~\cite{luo2026physicalworld} uses short exploratory videos to calibrate a model without CAD geometry. For insertion, a predicted image alone gives little information about the clearance inside a bore. We retain a geometric model for these queries. Hybrid simulators often learn a correction to a physics model~\cite{ajay2018augmenting,heiden2021neuralsim}. In our clock experiment, a network advances the mechanism between disturbances, and the analytical solver takes over during interaction.

\textbf{Assembly and transfer.} RialTo~\cite{torne2024reconciling} reconstructs scenes from observations. ActiveAlign~\cite{qiu2026activealign} uses differentiable rendering and touch to refine alignment. Factory~\cite{narang2022factory}, IndustReal~\cite{tang2023industreal}, AlphaNIST~\cite{zhang2026alphanist} and AssembleNIST~\cite{sun2026assemblenist} study contact-rich assembly. Bronars et al.~\cite{bronars2026blind} show that a policy using proprioception alone can insert a grasped peg despite uncertainty in the grasp and fixture pose. Our arm also has to find and pick up a loose part. We use vision to locate the part and proprioceptive feedback~\cite{katz2019minicheetah} to control the arm during contact.

\textbf{Parallel simulation and contact.} Isaac Gym~\cite{makoviychuk2021isaac}, Isaac Lab~\cite{mittal2025isaaclab,mittal2023orbit}, ManiSkill3~\cite{tao2025maniskill3}, Brax~\cite{freeman2021brax}, MuJoCo Warp~\cite{todorov2012mujoco,mujocowarp2025} and STEEL in Newton Physics~\cite{newton2025,steel2026} support GPU simulation for reinforcement learning (RL)~\cite{rudin2022learning}. While these engines achieve high throughput across independent environments, scaling a single shared world with many interacting robots remains challenging. Velocity-level contact formulations~\cite{stewart1996implicit,anitescu1997formulating,horak2019similarities} admit direct and proximal solvers~\cite{carpentier2024compliant,tsounis2025solving} as well as iterative methods with small substeps~\cite{macklin2019small,catto2024solver2d}. Speculative contacts~\cite{catto2013continuous} anticipate motion along a contact normal. A rotating rim can still cross a neighboring surface between samples. Incremental Potential Contact~\cite{li2020incremental,ferguson2021intersection} and Divide and Truncate (DAT)~\cite{chen2026divide,chen2024vertex} address such crossings geometrically. We adapt DAT to correct rigid-body motion after the contact solve.

\section{Keeping the Simulation in Step with the Cell}
\label{sec:loop}

\begin{figure}[t]
  \centering
  \begin{tikzpicture}[
      box/.style={draw=black!55, rounded corners=2pt, fill=#1, align=center, font=\scriptsize,
                  text width=2.8cm, minimum height=0.9cm, inner sep=2.5pt},
      box/.default=white,
      lab/.style={font=\fontsize{6.5}{7.5}\selectfont, align=center, text=black!80},
      arr/.style={-{Stealth[length=1.8mm]}, thick, draw=black!60}]
    \node[box=green!8] (real) {\textbf{Real Cell}\\Piper arm, NIST board, dual ZEDs};
    \node[box=blue!8, right=15mm of real] (twin) {\textbf{Calibrated Twin}\\Arm, parts, tray and board};
    \node[box=blue!8, below=9.5mm of twin] (preview) {\textbf{Preview \& Active View}\\$N$ rollouts\\collision-checked views};
    \node[box=green!8, below=9.5mm of real] (exec) {\textbf{Parallel Execution}\\arm + twin, divergence log};
    \draw[arr] (real) -- node[lab, above=1pt] {ArUco / SAM~3\\FP / depth} (twin);
    \draw[arr] (twin) -- node[lab, right=1pt] {snapshot\\or occl.} (preview);
    \draw[arr] (preview) -- node[lab, below=1pt] {checked path\\or rollout} (exec);
    \draw[arr] (exec) -- node[lab, left=1pt] {act} (real);
    \draw[arr, dashed] (exec.north east) -- node[lab, sloped, above=0.5pt] {pixel / pose} node[lab, sloped, below=0.5pt] {divergence}
      (twin.south west);
  \end{tikzpicture}
  \caption{The digital twin uses camera observations and joint measurements to estimate the state of the cell. Before a motion, the twin can preview the policy or evaluate a new camera view. During the motion, we compare observations with the simulated trajectory.}
  \label{fig:loop}
\end{figure}
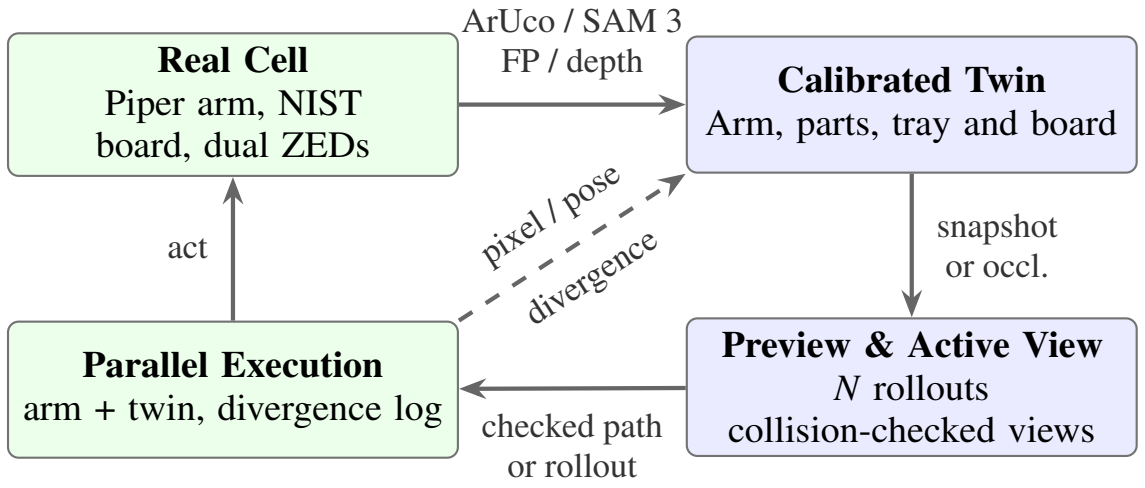

Our cell has a six-axis AgileX Piper arm, a parallel gripper, a 3D-printed NIST Task Board~1~\cite{kimble2020benchmarking} and a movable tray of loose parts. One ZED Mini stereo camera moves with the wrist. A second camera observes the workspace from a fixed mount. We first calibrate the arm, cameras and board in a common frame. We then update the twin as the arm moves and use it to predict what the cameras and the joint sensors should measure (Fig.~\ref{fig:loop}).

\subsection{Calibrating the twin from the cell}
\label{sec:calibration}

Calibration uses only the robot's contacts, cameras and drives, so it can be repeated whenever the cell changes.
\begin{itemize}
  \item \textbf{Contact.} The arm touches the board's four corner markers with the gripper closed. We use forward kinematics at each touch to estimate the board plane and height. In the twin, cuRobo~\cite{sundaralingam2023curobo} plans the approach and the simulation stops at the first finger--board contact.
  \item \textbf{Vision.} We fit the arm kinematics and the wrist camera pose jointly using structure from motion~\cite{schonberger2016sfm}. This gives the joint zero offsets and the camera transform relative to the gripper. We check the fit by projecting board marker corners~\cite{garrido2014aruco} into held-out views.
  \item \textbf{Drives.} We use Piper's MIT mode for joint impedance~\cite{katz2019minicheetah} (App.~\ref{app:piperhardware}), with $\tau=k_p(q^\ast{-}q)+k_d(\dot{q}^\ast{-}\dot{q})+\tau_{\mathrm{ff}}$. We compare its stiffness and step response with those of the implicit PD drives in Sec.~\ref{sec:robots}.
\end{itemize}

\subsection{Tracking the arm and parts}
\label{sec:tracking}

At each camera frame, we correct the joint readings for the fitted offsets and estimate the poses of the parts. Three sources of visual information are available.
\begin{itemize}
  \item \textbf{Fiducials.} A CUDA graph detects ArUco tags on the board, tray and parts. It thresholds the image, extracts connected components, refines corners and decodes IDs. The host estimates poses from the IDs and corners. At grazing angles, two poses may explain the same tag. We project the object's convex silhouette at each pose and compare its intersection over union with the observed silhouette.
  \item \textbf{Parts without visible markers.} SAM~3~\cite{carion2025sam3} provides masks from text prompts. FoundationPose~\cite{wen2024foundationpose} estimates the six-dimensional pose from RGB-D observations. When a tag or an ongoing grasp provides a pose estimate, we refine it independently in each frame to limit drift across occlusions.
  \item \textbf{Alignment to depth.} We render the meshes at candidate poses in parallel using the calibrated camera intrinsics. We align rendered depth and surface normals to stereo measurements with Levenberg--Marquardt updates on $\mathrm{SE}(3)$. We discard pixels whose depth residual exceeds a threshold to limit the effect of occlusion. Comparing the simulated and recorded wrist images also lets us inspect the residuals directly.
\end{itemize}

\subsection{Occlusion handling, active perception and parallel execution}
\label{sec:active}

The fingers can hide a part from both cameras. If the part is firmly grasped, its pose relative to the gripper provides a useful estimate. If it slips, the robot needs a new observation.
\begin{itemize}
  \item \textbf{Tracking through a grasp.} When the fingers close steadily around a part, we track it in the gripper frame. Consistent observations gradually refine the grasp offset. Persistent disagreement flags a possible slip and releases the tracking constraint.
  \item \textbf{Choosing a view.} We render candidate wrist poses or orientations of the grasped part around the current pose estimate. We score the views by marker visibility and conditioning, without access to the true pose. We check the paths against convex envelopes of the arm, camera mount, board and parts using GPU Gilbert--Johnson--Keerthi (GJK) distance queries. Conservative adaptive subdivision enforces a clearance margin. If observed and predicted poses diverge, we can repeat the search from the updated state.
\end{itemize}

\textbf{Preview and execution.} We combine about one second of observations of the stationary cell into a snapshot. Starting from that snapshot, we run the policy in parallel under the perception noise used in training and estimate the success rate and duration. We withhold execution if the arm or a tracked part has moved more than \PcSceneTol\,mm from its initial position. During execution, we synchronize joint readings, motor currents and tracked poses with the simulated trajectory. We look for the first point at which these records disagree. Appendix~\ref{app:r2s2r} compares this procedure with execution monitoring in Real2Sim2Real coding agents.

\textbf{Policy training.} We train manipulation policies with proximal policy optimization (PPO)~\cite{schulman2017proximal} following AssembleNIST~\cite{sun2026assemblenist}. The policy observes noisy object poses. We randomize friction, drive gains and torque bias. The controller limits the commanded force and stops the arm if the estimated force exceeds a threshold. We used different limits in training and on hardware. To reduce reliance on artifacts of a particular solver, we can run half the training environments in MuJoCo Warp~\cite{mujocowarp2025} and half in \MMP{}.

\section{Penetration-Resistant Contact}
\label{sec:solver}

A policy can earn an insertion reward in simulation by pushing a peg through a fixture wall. The risk is particularly acute when the allowable penetration is comparable to the clearance of the parts. We use \texttt{mjFit} convex decomposition~\cite{bronars2026blind} to preserve the gaps around mating pegs and gear teeth. For helical threads and concave connectors we use CUDA signed-distance discrete collision detection (SDF-DCD)~\cite{giles2026sdfdcd}. Rigid bodies and articulated robots share a soft projected Gauss--Seidel (PGS) solver. We generate speculative contacts before the solve and apply a correction adapted from Divide and Truncate (DAT)~\cite{chen2026divide} to rigid bodies afterward.

\subsection{Substepped soft PGS}
\label{sec:pgs}

We detect collisions once per time step $\Delta t$ and divide the step into $n$ substeps of length $h=\Delta t/n$. Each contact manifold holds up to four points, each with a normal $\vect{n}$, anchors on the two bodies and an initial signed separation $s^0_k$. In each substep we first integrate velocities under gravity, joint drives and articulated dynamics. We initialize each row with its previous impulse and run a \emph{push} pass with a soft position bias. After integrating positions, we run a \emph{relax} pass without the bias to remove the added velocity. We retain the rows and update the separation at point $k$ from the accumulated displacements of the anchors,
\begin{equation}
  s_k = s^0_k + \vect{n}^{\mathsf T}\!\left(\vect{d}_{B,k} - \vect{d}_{A,k}\right),
  \label{eq:separation}
\end{equation}
so the solve remains nonlinear in position~\cite{macklin2019small} while each pass costs one linear PGS sweep.

We set the contact stiffness through the natural frequency $f$ and damping ratio $\zeta$. Let $\omega=2\pi f$, $a_1=2\zeta+h\omega$, $a_2=h\omega a_1$ and $a_3=1/(1+a_2)$. For a contact with relative normal velocity $v_n$, effective mass $m$ and accumulated impulse $\lambda$, the normal update is
\begin{equation}
  \Delta\lambda = -m\,\gamma_m\,(v_n + b) - \gamma_\lambda\lambda, \qquad
  \lambda \leftarrow \max(\lambda+\Delta\lambda,\,0),
  \label{eq:soft}
\end{equation}
where $\gamma_m=a_2a_3$ and $\gamma_\lambda=a_3$. For an overlapping point, the push pass uses $b=\max(\omega s_k/a_1,-v_{\max})$. The relax pass uses $\gamma_m=1$, $\gamma_\lambda=0$ and $b=0$. We set $f=\min(30,\,0.125/h)$\,Hz so that contact stiffness increases with the number of substeps up to the frequency cap.

Each manifold carries a twist impulse and a two-dimensional friction impulse at its friction center. We clamp the latter to a disk of radius $\mu\sum_k\lambda_k$. When the relative pose changes little, we reuse the manifold and update only the separations using~(\ref{eq:separation}). This preserves the contact points and their warm-start impulses.

\subsection{Speculative contacts}
\label{sec:speculative}

Collision detection also generates speculative contact points for features separated by up to a reach $r$. A point with $s_k>0$ is solved rigidly in both passes with bias $b=s_k/h$, permitting bodies to close the gap within a substep without crossing it. The GPU computes a reach for each body from its motion. This limits the number of speculative pairs for slow bodies. A rest offset moves the target surface outward so resting contacts settle slightly apart and the post-step below acts only where the solver would let real surfaces cross.

\subsection{Adapted DAT pass}
\label{sec:dat}

A rotating plate rim can cross a nearby surface even if the solver satisfies every constraint along the initial contact normals. DAT~\cite{chen2026divide} partitions space with separating planes and limits each primitive to its side of the plane. In vertex block descent this correction runs after each color~\cite{chen2024vertex}. We apply it once after the PGS step to rigid convex compounds and signed distance fields (SDFs).

We place one plane per manifold according to the bodies' relative approach speeds. Over three rounds of four passes, we project crossing bodies back along the normal and remove only the inward velocity, retaining sliding and rotation. If a crossing persists or the motion exceeds half the speculative reach, we bisect the sampled trajectory. When adjacent children of a compound cross without generating contact points, we add a one-point manifold. For SDFs, we sample surfaces conservatively and resolve compressed stacks from the bottom up.

\subsection{Robots inside the contact solver}
\label{sec:robots}

We represent each robot as a kinematic tree in reduced coordinates $(\vect{q},\dot{\vect{q}})$. Collision detection treats the links as separate bodies, but the contact solver computes the response of the entire robot. For a contact row with joint-space Jacobian $\vect{J}$, we propagate a unit impulse through the articulated-body algorithm (ABA)~\cite{featherstone2008rigid}. This gives $\vect{w}=\vect{M}^{-1}\vect{J}^{\mathsf T}$ without forming the mass matrix $\vect{M}$. An impulse $\Delta\lambda$ then changes the joint velocities by $\vect{w}\,\Delta\lambda$.

The implicit PD drives apply $\tau=k_p(q^\ast-q-h\dot q)-k_d\dot q$. We add the implicit terms $hk_d+h^2k_p$ to the joint armature. We compare the simulated response with that of the arm's torque-impedance controller in Sec.~\ref{sec:piperexp}. Coloring the contact graph~\cite{jones1993parallel} lets us solve robots without mutual contacts in parallel. We compute the coloring once for separate environments and at each step for interacting robots.

The four-bar mechanisms in DR Legs (Sec.~\ref{sec:throughput}) introduce strongly coupled bilateral constraints for which PGS converges slowly. We solve all loop constraints of a robot together. With stacked loop Jacobian $\vect{J}_L$ and position error $\vect{C}$, the update is
\begin{equation}
  \Delta\vect{\lambda}_L = -\left(\vect{J}_L\vect{M}^{-1}\vect{J}_L^{\mathsf T} + \epsilon\vect{I}\right)^{-1}
  \!\left(\vect{J}_L\dot{\vect{q}} + \tfrac{\alpha}{h}\vect{C}\right),
  \label{eq:loops}
\end{equation}
where the columns of $\vect{M}^{-1}\vect{J}_L^{\mathsf T}$ come from the same impulse propagation. We compute the Cholesky factor when we build the constraint rows and apply the Baumgarte term~\cite{baumgarte1972stabilization} ($\alpha=0.2$) only during the push pass. One Gauss--Newton step corrects the positions after integration~\cite{cline2003post}. Contacts still use PGS.

\subsection{Compiled analytical dynamics}
\label{sec:baked}

For a fixed robot, \texttt{tds\_bake} traces a dynamics step on a symbolic automatic differentiation tape~\cite{leal2024cppadcodegen,heiden2021neuralsim} and compiles the generated CUDA code with NVRTC. The kinematic tree, joint types and constant parameters are known at generation time. This eliminates runtime branches over the robot's structure and exposes sparsity~\cite{featherstone2008rigid}. State-dependent tests such as joint limits remain. For one robot per world, each CUDA thread advances one robot, so a full warp advances 32 copies of the same model.

The contact model is a separate choice. For quadruped locomotion, the baked kernel can solve a fixed set of ground contacts directly. For interacting humanoids, it passes the mass-matrix factorization to the same general contact solver used by ABA robots. In assembly, we use ABA with convex compounds and signed distance fields to resolve contact on the fingers and mating parts.

\section{Execution on CPUs and GPUs}
\label{sec:gpu}

The number of contacts changes at every step. Reading it back to the CPU before each kernel launch would force the GPU to wait. We keep the counts on the device and let the CPU adjust buffer capacity using earlier counts.

\textbf{Replaying a physics step.} We record one step as a CUDA graph. Each kernel launches enough threads for its buffer capacity and strides over the active entries. Conditional nodes skip work such as resolving the levels of a compressed stack in the SDF correction. The caller can also capture the physics step inside a larger graph that includes the policy.

At each step, a kernel writes the counts to a ring buffer in host-mapped memory. The CPU reads the entry from a fixed number of steps earlier. This fixed delay makes the sequence of resize decisions independent of how far ahead the host runs. We reserve virtual address ranges through the CUDA driver so that growing a buffer leaves the pointers in the recorded graph valid.

\textbf{Scheduling contacts.} We divide the work in two stages. First, we sort constraints into spatial cells and process the eight colors of a 3D checkerboard in turn. Cells of one color run in parallel. We choose the cell width so that these cells cannot update the same dynamic body. Within a cell, greedy graph coloring groups independent contact manifolds into batches. No two threads in a batch update the same body, so the solver needs no atomic velocity updates.

For interacting humanoids we instead color the robot contact graph at each step. Robots that touch each other or share a dynamic contact partner need different colors. One warp processes each robot in the current color and keeps its joint velocities in registers.

The single-GPU FP32 physics path gives bitwise identical results across repeated runs. The fixed delay, stable radix sort and deterministic Halton sampling for SDFs (App.~\ref{app:gears}) all matter for repeatability. We check numerical agreement separately for TF32 and BF16 training, multi-GPU NCCL reductions and collision kernels that use fast math. These paths do not guarantee bitwise agreement.

\textbf{Implementation and verification.} We started from the C++ and GPU implementations in PyBullet~\cite{coumans2016} and TDS~\cite{heiden2021neuralsim}. We used coding agents to translate and optimize dynamics, collision and learning kernels in CUDA. We checked the changes with unit tests, \texttt{compute-sanitizer} and comparisons with Newton Physics~\cite{newton2025} and MuJoCo~\cite{todorov2012mujoco}. For Go2, we used the original Isaac Lab task on Newton Physics with MuJoCo Warp to evaluate policies trained with specialized \MMP{} kernels (App.~\ref{app:training}). For Wuji Hand~2, the kernel selected from a search by six agents reduced collision time from 346 to 127\,$\mu$s per call and median iteration time from 303 to 272\,ms on one RTX~5090 (App.~\ref{app:wuji}).

\textbf{Training.} At more than $10^8$ physics steps per second on Go2, the PyTorch learner accounts for most of the training time. We capture the rollout and PPO update in the same graph, using either WarpPPO or our CUDA learner. The latter uses CUTLASS matrix products with fused activation functions and TF32 or BF16 tensor cores. We can also change the contact model during training, for example by enabling self-collision after the policy has learned to walk (Sec.~\ref{sec:throughput}).

\textbf{Execution across devices.} The same sources compile for the CPU, with a serial path for small scenes and a thread pool for larger ones (App.~\ref{app:parkour}). The Python interface exposes each stage of a step (App.~\ref{app:python}). A running world can migrate between CPU, single-GPU and multi-GPU execution. We can distribute independent environments across GPUs or partition one world.

\textbf{Coupling across the seam.} Each GPU advances its region and a narrow band of copies from the neighboring region. In the humanoid experiment this band spans one row on each side of the seam. After each step the owning GPU replaces the neighbor's copy with the state it computed. The exchange uses peer access when available. On our RTX~5090 pair it went through host memory. Coupling once per step reduces communication but can make contact across the seam more compliant than on one GPU.

\section{Physics Curriculum}
\label{sec:surrogates}

A policy need not pay for the most detailed physics on every training step. A \emph{physics curriculum} starts with cheaper simulation and increases fidelity as the policy learns. We can refine the physical model, use more solver iterations or switch solvers. Early rollouts cost less while later ones expose the policy to the final dynamics. This can save training time if the early behavior remains useful after the switches. Simplified contacts can also teach behavior that fails under the refined model, so speed alone does not establish a benefit.
Appendix~\ref{app:training} gives practical steps for accelerating PPO and testing physics and neural network curricula on existing tasks.

\textbf{Training schedule.} On MicroDuck we begin with four contact spheres per foot and projected Gauss--Seidel (PGS). We next use a four-point approximation to each convex sole against the ground, retaining PGS, and finally switch to the TDS cooperative primal Newton solver with the same sole geometry. Gait checks gate the switches. We retain the policy, optimizer, rollout state and normalization statistics. Section~\ref{sec:throughput} compares this schedule with fixed initial and fixed final physics using the same learner and transition budget; App.~\ref{app:physicscurriculum} gives the protocol. The articulated TDS solver used here is separate from \MMP{}'s native two-body rigid manifold solver.

\textbf{Execution-time model selection.} Neural surrogates extend the choice of physics model to execution. Here the direction can reverse: use the inexpensive learned dynamics during familiar motion and restore analytical contact dynamics during interaction. This is a separate test from changing analytical models during training. The clock-trained state predictor and the garment-trained Neural Deformable Optimizer (NeDO)~\cite{zhou2026nedo} provide two learned alternatives in our comparison: direct prediction and iterative learned optimization. We test transfer of NeDO to a reduced clock without retraining (Sec.~\ref{sec:clockexp}); using a learned model does not by itself guarantee lower cost or accurate timekeeping.

The escapement of a mechanical clock repeats nearly the same motion on each swing. A network can learn that motion, but a person pulling on the pendulum may drive the mechanism outside the range of its training data. We switch individual instances between a learned model and the analytical solver. The other instances continue to run in the same batch.
\begin{itemize}
  \item \textbf{Exit test (surrogate to solver).} A grasp or a potential collision flagged by a geometric overlap test can trigger a switch. The analytical solver starts from the last accepted state and resolves contact.
  \item \textbf{Return test (solver to surrogate).} Once the disturbance ends, a \emph{shadow} copy of the network starts from the solver state and advances alongside it. Agreement across all normalized feature groups over a characteristic period permits a return to neural stepping.
\end{itemize}
The overlap test gives no estimate of penetration depth or distance from the training distribution.

\textbf{Mechanical clock.} A small timing error at a tooth contact can accumulate over many swings. We model a gravity-driven clock with five SDF gear meshes, an anchor escapement that releases one tooth per swing, a pendulum and a weight on a 20-link cord. A three-layer network with 512 units per layer and \NcParams\,M weights predicts changes in joint state over 1/60\,s. The inputs encode tooth phase within a pitch, backlash, pendulum angle, joint velocities and cord state. We accumulate hinge angles in double precision outside the network. Training uses \NcFrames\,M frames from 100 randomly disturbed solver clocks and includes the network's own rollouts to limit drift. Inference runs in the CUDA graph with FP16 tensor cores and FP32 accumulation.

\textbf{Clock implementation.} Each neural step checks the five gear meshes in order. For adjacent arbors with angles $\theta_i,\theta_{i+1}$, the wheel and pinion tooth counts $n_i,m_{i+1}$ define the phase $n_i\theta_i+m_{i+1}\theta_{i+1}$. If this phase leaves the backlash interval observed in the recordings, we adjust the downstream angle to the nearest bound and cancel any relative rate that would drive the mesh farther past it. This local correction stays in the neural step. A grab transfers the affected clock to an isolated solver world.

After release we compare solver and shadow features in eight groups (tooth phases, mesh phases, pendulum angle, hinge rates, and cord orientations, spins, positions and velocities). We normalize differences by training standard deviations. Each group's RMS over 120 frames (one pendulum period) must be at most $0.5$ to resume from the shadow state. We restart the shadow from the solver state if any group exhausts its squared-error budget early.

\section{Experiments}
\label{sec:experiments}

We first test the twin against measurements from the Piper cell. In simulation, we compare \MMP{} with MuJoCo Warp~\cite{mujocowarp2025}, STEEL in Newton Physics~\cite{steel2026} and Isaac~Lab~\cite{mittal2025isaaclab} on RTX~5090 GPUs. Table~\ref{tab:bench_env} in App.~\ref{app:bench_env} lists the hardware and software versions.

\subsection{Calibration, perception and policy preview (H1, H2)}
\label{sec:piperexp}

\textbf{Calibration on the arm.} With nominal kinematics, the four points measured by touching the board corners deviated from the known rectangle by \PcTouchNominal\,mm. Fitting joint offsets reduced this error to about \PcTouchFit\,mm. We jointly fitted the kinematics and camera mount using \PcFrames{} wrist images. The fitted mount differed from the CAD model by \PcMountMm\,mm and \PcMountDeg$^\circ$. On held-out views, the RMS marker reprojection error fell from \PcReprojBefore{} to \PcReprojAfter\,pixels. Five finger contacts gave a board plane with an RMS residual of \PcPlaneRms\,mm. Hole positions on the printed board differed from their simulated positions by \PcHoleMean\,mm on average and at most \PcHoleMax\,mm.

We also measured the shoulder joint's step response at the gains used for training. The damping ratios were \PcRealZeta{} on the arm and \PcSimZeta{} in the twin. The corresponding natural frequencies were \PcRealOmega{} and \PcSimOmega\,rad/s. We account for wrist gear play (\PcGearPlay\,mrad) and joint friction (\PcFriction\,N\,m) through randomization during training.

\textbf{Calibration check in simulation.} We perturbed the camera mount and introduced a hidden board-height error of \PcSimHidden\,mm. Fitting touch and vision data together recovered \PcSimRecovered\,mm of the offset and reduced the held-out reprojection error from \PcSimReprojBefore{} to \PcSimReprojAfter\,pixels.

\begin{table}[t]
  \centering
  \caption{Pose estimation from synthetic depth for three NIST parts. Each part was rendered from 20 views with \PaNoiseMm\,mm depth noise, \PaOccPct\% foreground occlusion and a competing pose rotated by $35^\circ$.}
  \label{tab:partalign}
  \resizebox{\columnwidth}{!}{
\begin{tabular}{@{}lrrrr@{}}
\toprule
Part & Init (mm / $^\circ$) & Aligned (mm / $^\circ$) & Flip (\%) & Time (ms) \\
\midrule
Large gear (axis) & 5.62 / 5.8 & 2.03 / 0.56 & 80 & 11.6 \\
Round peg 16\,mm (axis) & 8.16 / 7.9 & 0.66 / 1.48 & 85 & 11.6 \\
Rect.\ peg 16\,mm (full) & 5.38 / 9.4 & 0.88 / 7.04 & 95 & 11.6 \\
\bottomrule
\end{tabular}
}
\end{table}

\textbf{Pose estimation from synthetic depth.} Using calibrated ZED Mini HD720 intrinsics, we rendered three NIST parts under the conditions in Table~\ref{tab:partalign}. We tested six pose hypotheses per image and ran five Levenberg--Marquardt iterations for each. On one RTX~5090, alignment took \PaMs\,ms per frame and resolved \PaFlipPct\% of the ambiguous orientations. Median translation errors across the three parts ranged from 5.38 to 8.16\,mm before alignment and from \PaRoundOutMm{} to \PaGearOutMm\,mm afterward.

\textbf{Selecting a view in simulation.} For a horizontal 16\,mm round peg, we could see only one tag, at a grazing angle. Its image measured \AvInitPx\,pixels on a side. The pose was ambiguous. We rendered \AvCandidates{} wrist views and checked the approach paths against \AvPairs{} convex pairs using \AvQueries{} GPU GJK queries. The selected path had \AvClearMm\,mm clearance for a required margin of \AvMarginMm\,mm. From the new view the pose error was \AvTransMm\,mm and \AvRotDeg$^\circ$.

In \GapTrials{} simulated grasps, we displaced the grasped part by 3--8\,mm and rotated it by 4--12$^\circ$. We scored pose estimates within 2\,mm and $3^\circ$ as correct. This test measures pose recovery alone. Open-loop transport left median errors of \GapOpenMm\,mm and \GapOpenDeg$^\circ$ (\GapOpenSucc\% within tolerance). With the fingers occluding 75\% of the part, passive alignment from both cameras gave \GapPassMm\,mm and \GapPassDeg$^\circ$ (\GapPassSucc\%). We then evaluated \GapCands{} presentation poses in \GapPlanS\,s with \GapClearMm\,mm clearance. Moving the part into view reduced median errors to \GapActMm\,mm and \GapActDeg$^\circ$ (\GapActSucc\%). For the large gear, \GapGearSucc\% of trials met the tolerances, with errors of \GapGearMm\,mm and \GapGearDeg$^\circ$.

\textbf{Gear lift on the Piper arm.} We trained a PPO policy in the twin to pick a large gear from the tray and lift it 10\,cm. From a snapshot of the physical cell, all \PpPreview{} simulated rollouts lifted the gear. The median simulated time to lift the gear was \PcPreviewMedian\,s. The first grasp succeeded in \PcPreviewFirst\% of rollouts, and \PcPreviewRegrasp\% succeeded after one regrasp.

On the arm, we replayed one trajectory from an earlier eight-rollout preview at \PpReplaySpeed$\times$ speed. The replay was open loop with respect to vision. The joint impedance controller remained active. The gripper regrasped the gear once before lifting it, as in simulation. Joint tracking errors stayed within \PpTrack$^\circ$ and estimated contact force peaked at \PpForce\,N.

In a second trial, the policy used live pose estimates. The arm reached the \PcClosedStop\,N force limit and stopped before lifting the gear. The synchronized recordings showed three discrepancies. The wrist camera saw the gear in only about a third of the policy steps. The tray slid when the fingers touched it, whereas the training model held it fixed. The two cameras also disagreed by about \PcCamDisagree\,mm. These observations suggest several possible causes for the failure, but the trial does not isolate their effects.

\textbf{Insertion in simulation.} In the calibrated twin, a separate policy trained with fixture offsets of $\pm$\PcFixtureErr\,mm picked up the gear and inserted it onto the pin in \PpSimInsert{} trials. The median time was \PcInsertMedian\,s. The \PcClearance\,mm radial clearance describes the assembled fit. The training offsets do not measure the maximum initial error the controller can correct.

\textbf{Choosing a command scale.} Given 24 rollouts per start, \MMP{} chose a multiplier for the PPO arm commands with the policy and impedance gains fixed. In \MMP{}, preview and unmodified PPO both completed 944 of 944 gear trials. Preview raised peg successes from 981 to 985 out of 992, a count also reached by a single fixed multiplier (App.~\ref{app:commandpreview}).

\textbf{RoboSimStudio integration.} RoboSimStudio~\cite{chen2026robosimstudio} lets humans and coding agents refine simulation models against observed behavior. We prototyped an external \MMP{} ABA bridge for a small Piper scene and a separate browser for inspecting candidate rollouts. The bridge checks coordinate conventions; in the rollout study the selected command tied the fixed baseline on all 32 held-out starts. This prototype supports inspection, but has not established a hardware benefit from action selection (App.~\ref{app:robosimstudio}).

\subsection{Contact-rich assembly in simulation (H3)}
\label{sec:nist}

\textbf{Policy transfer across simulators.} AssembleNIST~\cite{sun2026assemblenist} implements the AlphaNIST protocol~\cite{zhang2026alphanist}. One PPO policy controls a Franka arm on 20 assemblies involving rods, pegs, gears, nuts and connectors. Training uses a binary reward with a 1\,mm tolerance and samples initial states according to prior success. We evaluated the published policy, trained for 12,500 iterations in CPU MuJoCo, without retraining. Each engine ran 32 trials per task for each of five seeds (\AnEpisodes{} episodes). Success required completion within 15\,s without a safety violation.

In \MMP{}, the arm uses ABA with implicit PD drives and coupled fingers. We represented tight-fitting pegs and gears with \texttt{mjFit} convex compounds~\cite{bronars2026blind} and used SDF-DCD~\cite{giles2026sdfdcd} with speculative contacts for nuts and concave connectors. Each 40\,ms control interval contained four collision detection passes, each followed by 16 substeps. With native contacts, \MMP{} completed the evaluation in \AnMmpS\,s with \AnMmpSucc\% success. MuJoCo Warp took \AnMjwarpS\,s with \AnMjwarpSucc\% success on the same RTX~5090 (Table~\ref{tab:nist}). The corresponding speedups were \AnSpeedMjwarp$\times$ over MuJoCo Warp and \AnSpeedCpu$\times$ over 16-thread CPU MuJoCo.

\begin{table}[t]
  \centering
  \caption{Zero-shot evaluation of the published AssembleNIST policy across engines (\AnEpisodes{} episodes; GPU engines on one RTX~5090, CPU MuJoCo on 16 threads).}
  \label{tab:nist}
  \resizebox{\columnwidth}{!}{%
  \begin{tabular}{@{}lrrr@{}}
    \toprule
    Simulator & Success (\%) & Safety violations (\%) & Time \\
    \midrule
    CPU MuJoCo (training engine) & \AnCpuSucc & \AnCpuSafety & \AnCpuMin\,min \\
    MuJoCo Warp & \AnMjwarpSucc & \AnMjwarpSafety & \AnMjwarpS\,s \\
    MMP, MJWarp SDF contacts & \AnMmpMjSucc & \AnMmpMjSafety & \AnMmpMjS\,s \\
    MMP, native SDF contacts & \AnMmpSucc & \AnMmpSafety & \AnMmpS\,s \\
    \bottomrule
  \end{tabular}}
\end{table}

\textbf{Training from scratch.} With \AnTrainEnvs{} environments on two RTX~5090s, the policy trained in \MMP{} with native SDF-DCD contacts reached \AnTrainSucc\% success in \AnTrainHours\,h (\AnTrainIters{} iterations, \AnTrainBillion{} billion transitions). At the same number of transitions, the CPU MuJoCo reference achieved \AnRefSameSucc\%. It reached \AnRefFinalSucc\% after \AnRefFinalIter{} iterations on 960 CPU workers.

\textbf{Contact check.} In a passive train of ten gears, rotation could propagate only through tooth contact. Both SDF-DCD and \texttt{mjFit} convex decomposition transmitted rotation through all ten gears. Maximum axle drift ranged from 0.32 to 0.37\,mm. Separating the gears eliminated downstream motion.

\subsection{Thin nested geometry and penetration avoidance (H3)}
\label{sec:plates}

\begin{figure*}[t]
  \centering
  \begin{minipage}[b]{0.46\textwidth}
    \centering
    \includegraphics[width=\linewidth]{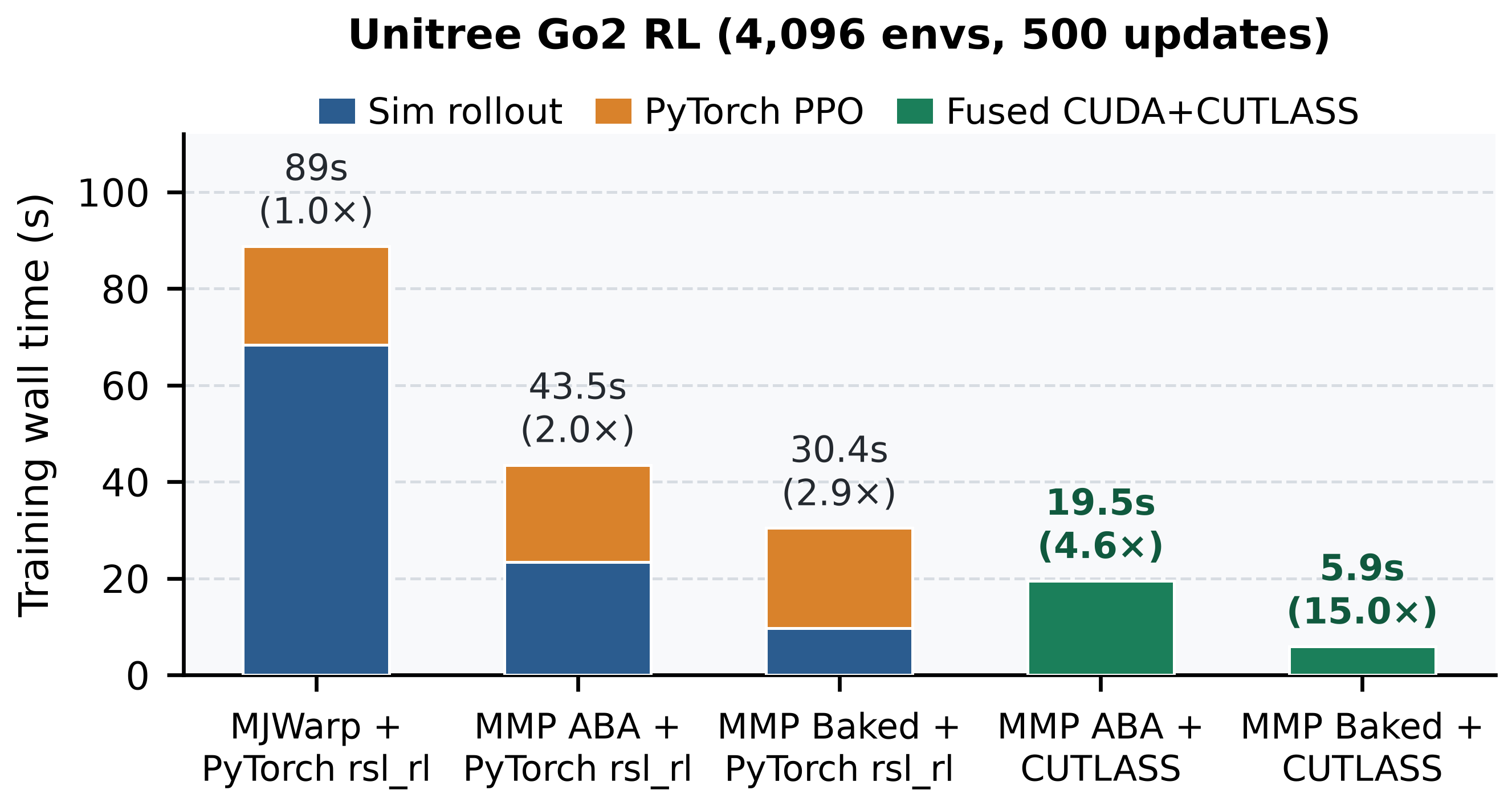}
  \end{minipage}\hfill
  \begin{minipage}[b]{0.39\textwidth}
    \centering
    \includegraphics[width=\linewidth]{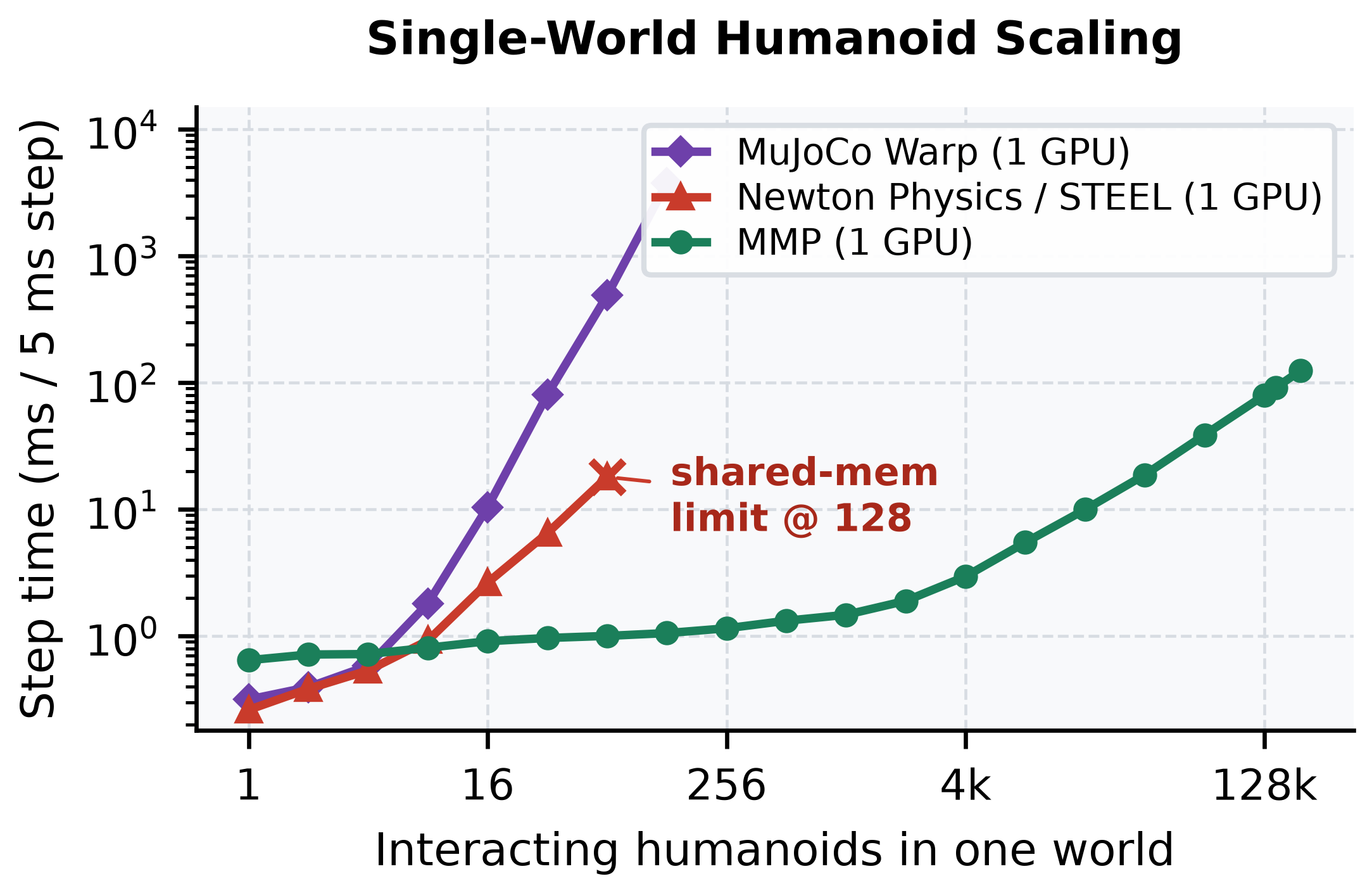}
  \end{minipage}
  \caption{Two measures of throughput on one RTX~5090. The left panel shows training time for 500 Go2 PPO updates with 4,096 environments. The right panel shows how the cost of a 5\,ms physics step grows as we add interacting 27-DOF humanoids to a single world.}
  \label{fig:sim_triptych}
  \vspace{-10pt}
\end{figure*}

A plate rim can slip sideways through the next plate even when the contact solver prevents motion along the initial normals. We modeled each plate with 193 convex hulls (Fig.~\ref{fig:app_plates}) and replayed a \PlSessSec\,s recording of stacking and dragging (7,350 steps). We measured overlap with an exact separating-axis test on the convex hulls.

Without the DAT correction (Sec.~\ref{sec:dat}), maximum overlap reached \PlDatOffTableMm\,mm with the table and \PlDatOffPlateMm\,mm between plates. With speculative contacts (5\,mm reach and 1\,mm rest offset) and the DAT correction (three rounds of four passes), the corresponding maxima were \PlDatOnTableMm\,mm and \PlDatOnPlateMm\,mm. The unrounded plate--plate maximum was 0.0204\,mm, slightly above the strict H3 target of 0.0200\,mm; the manifold-normal overlap diagnostic was 0.0206\,mm. Median step time increased from \PlDatOffMs{} to \PlDatOnMs\,ms. We observed no dropped contacts.

Table~\ref{tab:app_plates} gives timings for resting stacks on one RTX~5090. With DAT, one plate took \PlOneDat\,ms per step and a stack of 16 took \PlSixteenDat\,ms (medians of three runs). STEEL took \PlOneSteel\,ms for one plate and was unstable for the stack. For 4,096 plates on 16 tables, \MMP{} took \PlBigDat\,ms with DAT, \PlBigNoDat\,ms without it and \PlBigSdf\,ms with SDF geometry. STEEL requested 145\,GiB for the pair list and could not run that case.

\subsection{Training throughput, physics curriculum and scaling (H3, H4)}
\label{sec:throughput}

\textbf{Physics and learning on Go2.} We trained the Unitree Go2 on Isaac Lab's flat velocity-tracking task with 5\,ms physics steps and 20\,ms control intervals (Table~\ref{tab:go2}, Fig.~\ref{fig:sim_triptych}). Compared with MuJoCo Warp, kernels generated by \texttt{tds\_bake} accelerated physics by 13.9$\times$ and the full environment step by 9.4$\times$.

With PyTorch PPO (\texttt{rsl\_rl}) in both simulators, \MMP{} trained \GoSpeedupMjwarp$\times$ faster. PPO then accounted for 65\% of training time. Capturing learning and simulation in one CUDA graph reduced training time from \GoBakedWall\,s to \GoBakedWpgWall\,s with WarpPPO and \GoBakedCutlassWallTwo\,s with CUDA/CUTLASS in TF32, a \GoBakedCutlassSpeedup$\times$ speedup over MuJoCo Warp with PyTorch. Across nine training and evaluation engine pairs, we saw no falls in 10\,s trials with 64 robots and three velocity profiles. Velocity RMSE ranged from \GoCrossRmseMin{} to \GoCrossRmseMax\,m/s.

\textbf{Physics curriculum on MicroDuck (H4).} We varied the physics while holding BF16 CUDA PPO, 4,096 environments and 5,000 updates fixed. The schedule refined foot contacts after 3,500 updates and switched to primal Newton after another 1,000. Relative to the final contact model and solver throughout, training-loop time fell from 240.48 to 155.38\,s (35.4\%). CPU MuJoCo planar velocity error fell from 0.0234 to 0.0185\,m/s, while error under changing commands and pushes in MuJoCo Warp rose from 0.0923 to 0.1010\,m/s. Sphere-only training was fastest at 144.41\,s but had 0.0653\,m/s CPU error. These are one-seed results per condition; the evaluators measure different errors (App.~\ref{app:physicscurriculum}).

\textbf{Kinematic loops.} DR Legs~\cite{drlegs2025} has 31 links, 36 revolute joints, six four-bar loops and 337 self-collision pairs. With a direct Cholesky solve for the loops (Table~\ref{tab:drlegs}), one GPU advanced \DrCapRobots{} bipeds in \DrCapMs\,ms per step at capacity.

\begin{table*}[t]
  \centering
  \caption{Unitree Go2 locomotion on one RTX~5090 (4,096 environments, 500 PPO updates): physics throughput, median environment step, training wall time (mean$\pm$std over five seeds for baked CUDA/CUTLASS and three for the other \MMP{} runs) and mean return over the last 50 updates.}
  \label{tab:go2}
  {\footnotesize
\begin{tabular}{@{}lrrrr@{}}
\toprule
Simulator + learner & M steps/s & Env.\ (ms) & Train (s) & Return \\
\midrule
\textbf{MMP baked + CUDA/CUTLASS PPO} & \textbf{122.5 (13.9$\times$)} & \textbf{0.256 (9.4$\times$)} & \textbf{5.93$\pm$0.005 (15.0$\times$)} & 37.9 \\
MMP articulations + CUDA/CUTLASS PPO & 11.8 (1.3$\times$) & 1.474 (1.6$\times$) & 19.5$\pm$0.01 (4.6$\times$) & 36.1 \\
MMP baked + WarpPPO & 122.5 (13.9$\times$) & 0.256 (9.4$\times$) & 10.3$\pm$1.0 (8.6$\times$) & 38.1 \\
MMP baked + PyTorch rsl\_rl & 122.5 (13.9$\times$) & 0.256 (9.4$\times$) & 30.4$\pm$0.9 (2.9$\times$) & 38.4 \\
MMP articulations + WarpPPO & 11.8 (1.3$\times$) & 1.474 (1.6$\times$) & 24.9$\pm$2.0 (3.6$\times$) & 36.7 \\
MMP articulations + PyTorch rsl\_rl & 11.8 (1.3$\times$) & 1.474 (1.6$\times$) & 43.5$\pm$0.8 (2.0$\times$) & 36.7 \\
MuJoCo Warp + PyTorch rsl\_rl & 8.84 (1.0$\times$) & 2.405 (1.0$\times$) & 89 (1.0$\times$) & 37.1 \\
\bottomrule
\end{tabular}
}
  \vspace{-4pt}
\end{table*}

\begin{table}[t]
  \centering
  \caption{Closed-loop DR Legs walking on one RTX~5090 (4,096 environments, 1,000 PPO updates): standing physics step, total wall time (mean$\pm$std over 3 seeds for \MMP{}) and mean return over the last 50 updates.}
  \label{tab:drlegs}
  \resizebox{\columnwidth}{!}{
\begin{tabular}{@{}lrrr@{}}
\toprule
Simulator & Step (ms) & Train (min) & Return \\
\midrule
MMP baked loops (3 seeds) & 0.89 & 4.26$\pm$0.05 & 390.3 \\
MMP articulations, loops (3 seeds) & 1.01 & 8.0$\pm$1.7 & 384.8 \\
MuJoCo Warp + PyTorch rsl\_rl & 1.50 & 10.7 & 389.4 \\
\bottomrule
\end{tabular}
}
  \vspace{-6pt}
\end{table}

\textbf{When to enable self-collision.} For velocity tracking with 4,096 Unitree~G1 robots, we started with a two-capsule foot model and no self-collision. At iteration 1,000 we enabled penalty forces for 469 self-collision pairs. In MuJoCo transfer tests, the fall rate decreased from 36--58\% to 0.4\% at iteration 15,000 and was 2.1\% at iteration 30,000. At the end of training the return was 97.7, compared with 98.8 for \texttt{mjlab}~\cite{zakka2026mjlab} using MuJoCo Warp and \texttt{rsl\_rl}. The average iteration took 38.8\,ms in \MMP{} and 355\,ms in \texttt{mjlab} (App.~\ref{app:largescale}).

\textbf{In-hand reorientation.} With 16,384 hands on \texttt{Wuji-Hand2-Reorient-v0}~\cite{wuji2026isaaclab}, median iteration time was 0.272\,s on one RTX~5090 and 0.202\,s on two. Relative to Isaac~Lab on one uncontended GPU (2.772\,s), throughput rose 10.2$\times$ and 13.7$\times$, respectively. Single-GPU memory use was 4.2\,GiB in \MMP{} and 12.5\,GiB in Isaac~Lab. Full timings include contention on the baseline GPU (App.~\ref{app:wuji}).

In Isaac~Lab, the final BF16 policies trained in \MMP{} reached 29.1--30.3 goals per minute with 0.2--2.0\% drops. The Isaac~Lab policy reached 28.53 goals per minute with 1.6\% drops (one training seed per configuration).

\textbf{Parkour.} Collision geometry affected the comparison on the 34\,m ViSiR-Parkour course~\cite{wang2026visir}. For 4,096 Unitree~A2 quadrupeds, one 20\,ms control step took 22.0\,ms in MuJoCo Warp with the native MJCF obstacles. In \MMP{}, the step took 4.8\,ms with 32,000 boxes and 0.98\,ms with simplified sphere contacts. These correspond to speedups of 4.6$\times$ and 22.5$\times$. Training the teacher and the depth-based student took 7.1\,h on one GPU (App.~\ref{app:parkour}).

\textbf{Interacting humanoids.} In a shared world, contacts between robots couple their motions. We varied the number of 27-DOF humanoids in one scene with collision enabled on every link (Fig.~\ref{fig:sim_triptych}). Each 5\,ms step used four substeps, baked dynamics and dynamic coloring of the robots in the contact solver. With 64 humanoids, step times were \OwMmpAtSixtyFour\,ms in \MMP{}, \OwSteelMaxMs\,ms in STEEL and \OwMjwarpAtSixtyFour\,ms in MuJoCo Warp. At 128 humanoids, STEEL exceeded a shared-memory limit and MuJoCo Warp took \OwMjwarpMaxMs\,ms. Our largest run on one RTX~5090 contained \OwMaxHumanoids{} humanoids. It used \OwMaxGib\,GiB and took \OwMaxMs\,ms per step. Splitting that scene across two RTX~5090s reduced step time to 63.3\,ms, including the seam exchange (Sec.~\ref{sec:gpu}). We observed no dropped contacts or numerical divergence.

\subsection{Neural surrogates within the physics curriculum (H4)}
\label{sec:clockexp}

We measured both throughput and timekeeping error for the mechanical clock in Sec.~\ref{sec:surrogates}. For 1,024 clocks, the FP16 surrogate took \NcBatchNet\,ms to advance one 1/60\,s frame on an RTX~5090. The analytical \texttt{mjFit} solver took \NcBatchSolver\,ms, a ratio of \NcSpeedup$\times$. These timings include the local gear-mesh check and exclude interactive grabs. For a single clock, FP32 inference took \NcOneNet\,ms and the solver took \NcOneSolver\,ms. In one CUDA graph, the FP16 surrogate advanced 10,000 clocks in \NcFpSixteenTenK\,ms and 40,000 in \NcFpSixteenFortyK\,ms.

All 1,024 clocks passed the 60\,s timekeeping test. The measured pendulum period was \NcPeriodS\,s and the seconds wheel turned at \NcSecRate$^\circ$/s, a drift of \NcDriftPct\% from the target of $6^\circ$/s. Grabbing a clock transferred it to an isolated solver world. After some hard pulls the teeth skipped. In those cases the network continued to disagree with the solver after release, so the solver retained control.

\textbf{Transfer from cloth.} We applied the garment-trained Neural Deformable Optimizer (NeDO)~\cite{zhou2026nedo} without retraining to a seven-hinge clock model. Gear springs, a linearized escapement stop and constant drive torque replaced the SDF contacts and dynamic cord. In a separate comparison with 1,024 matched starts, our PyTorch implementation of NeDO took \NcNedoMs\,ms per frame with ten FP32 iterations. Of these clocks, \NcNedoPassed{} passed the 60\,s test. A direct solve of the reduced model took \NcDirectMs\,ms. The clock-trained surrogate took \NcMatchedFullMs\,ms in FP32 and \NcMatchedHalfMs\,ms in FP16, the latter about \NcNedoRatio$\times$ faster than NeDO. Both surrogate variants and the direct solve passed all trials. Timings are medians of three runs including angle recording. This comparison tests transfer of a garment-trained optimizer to a reduced clock against a clock-trained surrogate and a direct solve; it does not rank their accuracy on the full contact model.

\section{Limitations and Future Work}
\label{sec:limitations}

\textbf{Parallel twin (H1).} Both Piper trials tested lifting. Neither tested insertion or isolated the benefit of preview under matched impedance gains. The cameras disagree by about \PcCamDisagree\,mm. We plan to model tray motion, fit friction and backlash from recordings and reduce the camera discrepancy below 2\,mm. The primary test requires at least 20 closed-loop pick-and-insert trials, with separate ablations of calibration, preview and image comparison. We identified the discrepancies after the stop. Early warning remains untested.

\textbf{Active perception (H2).} Active viewing more than halved both median translation and rotation errors on synthetic depth. The \GapPlanS\,s search exceeded the 33\,ms target for an update. The corresponding comparison on real occluded parts remains open. For rectangular pegs, the median orientation error was \PaRectOutDeg$^\circ$. We plan to test whether RGB contours improve these estimates on real images.

\textbf{Contact and scaling (H3).} The plate replay reached about 0.02\,mm overlap, but the exact hull measurement of 0.0204\,mm exceeded the strict H3 target of 0.0200\,mm. A single replay cannot establish a general bound on penetration. PGS converges slowly for large mass ratios. We solve only kinematic loops directly. The DAT correction samples trajectories and excludes articulated links. We plan to isolate the effects of geometry, speculation and DAT on peg and thread insertion.

\textbf{Physics Curriculum (H4).} The MicroDuck schedule saved training time and improved fixed-command CPU tracking, but randomized Warp tracking favored the final physics throughout. One training seed per condition cannot establish preserved performance or training variance. We plan at least five matched seeds, equal-transition and equal-time tests, and a direct switch from spheres with PGS to soles with primal Newton to isolate the intermediate PGS stage. The clock exceeded the surrogate speed target during undisturbed motion. A surrogate can drift outside its training distribution without triggering a switch. Neither this clock timing nor the analytical training schedule establishes the $10\times$ end-to-end manipulation-preview target or the 2\% success tolerance. We still need to measure false and missed switches and complete previews including fallback and return.

When the learner dominates training time, a \emph{neural network curriculum} can start with a small network and add capacity while preserving its outputs at each switch~\cite{chen2016net2net,fehring2025growth}. We plan to test whether combining environment, physics and neural network curricula reduces the time to reach a target success rate.

\section{Conclusion}
\label{sec:conclusion}

A robot can keep using its simulator long after training ends. With Metamorphysics, it can rehearse a learned policy in an online digital twin of its surroundings. Our Piper twin anticipated a regrasp but missed the motion of a tray we had modeled as fixed.

\begin{figure}[!htb]
  \centering
  \vspace{-4pt}
  \includegraphics[height=4.4cm,width=0.92\columnwidth,keepaspectratio]{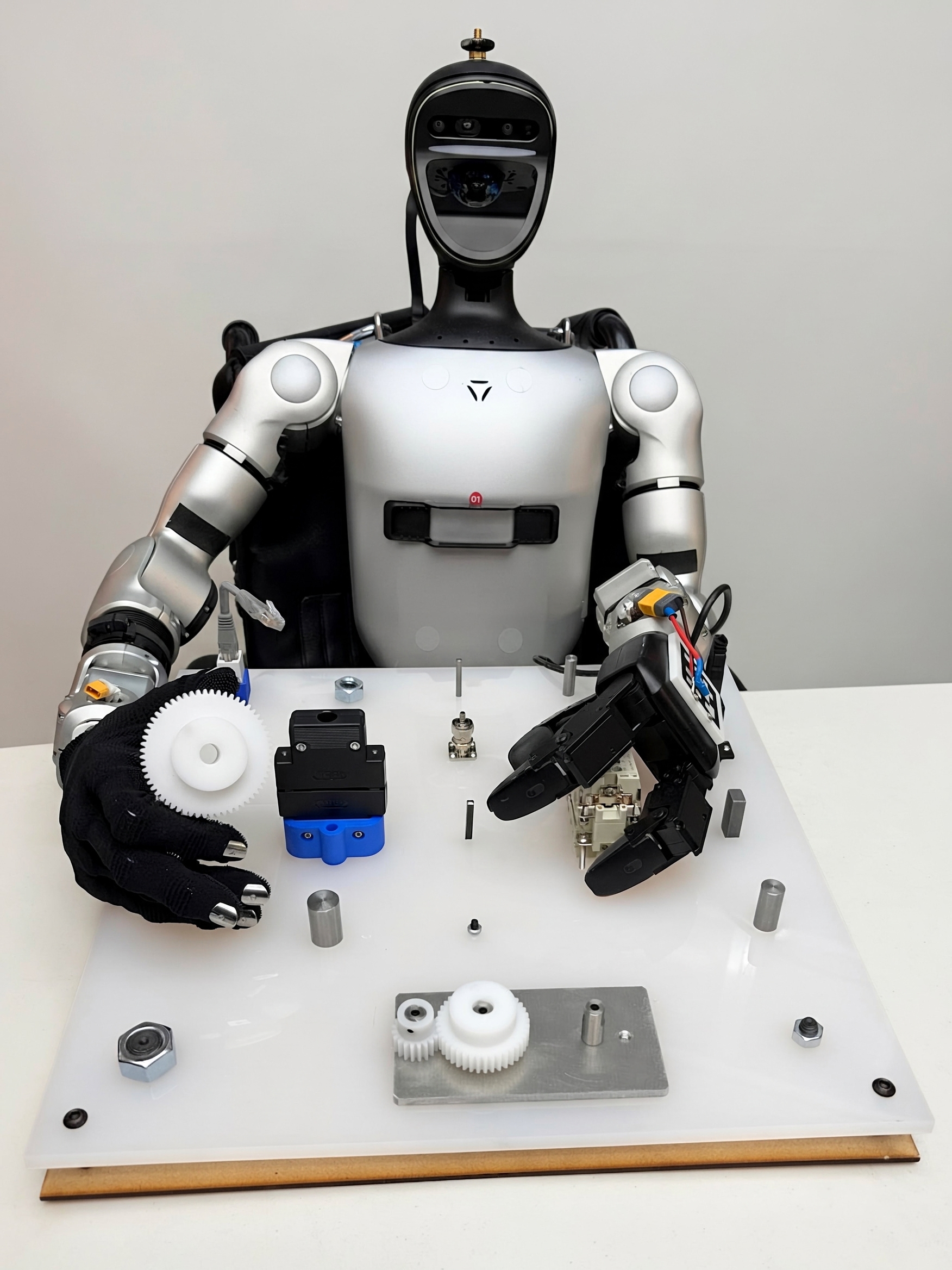}
  \caption{Unitree~G1 with a Wuji Hand~2 at NIST Task Board~1, the setup for planned bimanual experiments.}
  \label{fig:g1_wuji_stretch}
\end{figure}

We plan to compare preview and direct execution on a Unitree~G1 with a Wuji Hand~2 (Fig.~\ref{fig:g1_wuji_stretch}). We will release the source code for the physics engine and the experiments. We also plan to bring Metamorphysics into the Newton Physics ecosystem as another tool for accelerating robot learning.

We envision robots that learn how to spend the time between seeing and acting. Before inserting a gear, a robot could rehearse many approaches with a simple model, refine the contact physics for the most promising ones, or take another look to see whether the gear has slipped.

\clearpage
\bibliographystyle{IEEEtranN}
\bibliography{references}

\clearpage
\appendices
\section{Python Examples and Parallel Piper Simulations}
\label{app:python}

\subsection{Stepping a Simulation from Python}

The same Python interface runs on one GPU (\texttt{device=0}), multiple GPUs or the CPU (\texttt{device="cpu"}). A caller can advance the entire world in one call or run the stages of a step separately.

\textbf{One-call stepping.} We place four unit boxes above a fixed plane at $z=0$ and advance the simulation for half a second.
\begin{lstlisting}[style=mmppy]
import metamorphysics as mmp

world = mmp.World(device=0, max_bodies=16)
world.set_gravity([0, 0, -9.81])

plane = world.register_plane_shape(0, 0, 1, 0)
box   = world.register_box_shape(0.5, 0.5, 0.5)
world.add_body(0.0, [0, 0, 0], [0, 0, 0, 1], plane)
for i in range(4):
    world.add_body(1.0, [0, 0, 0.55 + 1.05 * i],
                   [0, 0, 0, 1], box)
world.finalize()

for _ in range(120):
    world.step(1.0 / 240.0)
pos = world.get_positions()
\end{lstlisting}

\textbf{Manual stages (\texttt{contact\_filter.py}).} Calling the stages separately lets us filter contacts after the narrow phase and before the solver uses them.
\begin{lstlisting}[style=mmppy]
def step_filtered(world, dt, filt=None):
    world.compute_aabbs()
    n_pairs = world.compute_overlapping_pairs()
    n_con = world.compute_contacts(0, n_pairs or 0)
    if filt is not None:
        filt(n_con)            # custom user stage
    world.solve_joints()
    world.solve_and_integrate(n_con, 0, dt)
\end{lstlisting}

\textbf{Filtering contacts on the GPU.} Each \texttt{MMP\_Contact4} record stores its point count in \texttt{worldNormalOnB.w}. A Warp kernel disables a manifold by setting this count to zero. The records stay in place.
\begin{lstlisting}[style=mmppy]
import warp as wp

@wp.kernel
def filter_contacts(
    cf: wp.array(dtype=wp.float32),
    ci: wp.array(dtype=wp.int32),
    group: wp.array(dtype=wp.int32),
    mask: wp.array(dtype=wp.int32),
    stride: int, npts: int, ba: int, bb: int):
    base = wp.tid() * stride
    a = wp.abs(ci[base + ba])
    b = wp.abs(ci[base + bb])
    if ((group[a] & mask[b]) == 0 or
        (group[b] & mask[a]) == 0):
        cf[base + npts] = 0.0
\end{lstlisting}
\noindent We wrap \texttt{world.contacts\_ptr} as a \texttt{wp.array} without copying the contacts and launch the kernel on the stream given by \texttt{world.stream\_ptr}. On the CPU, the example uses NumPy.

\newpage
\subsection{NIST Task Board~1 and Parallel Piper Grids}
\label{app:nist}

\begin{figure}[!ht]
  \centering
  \begin{minipage}[t]{0.48\linewidth}
    \centering
    \includegraphics[width=\linewidth]{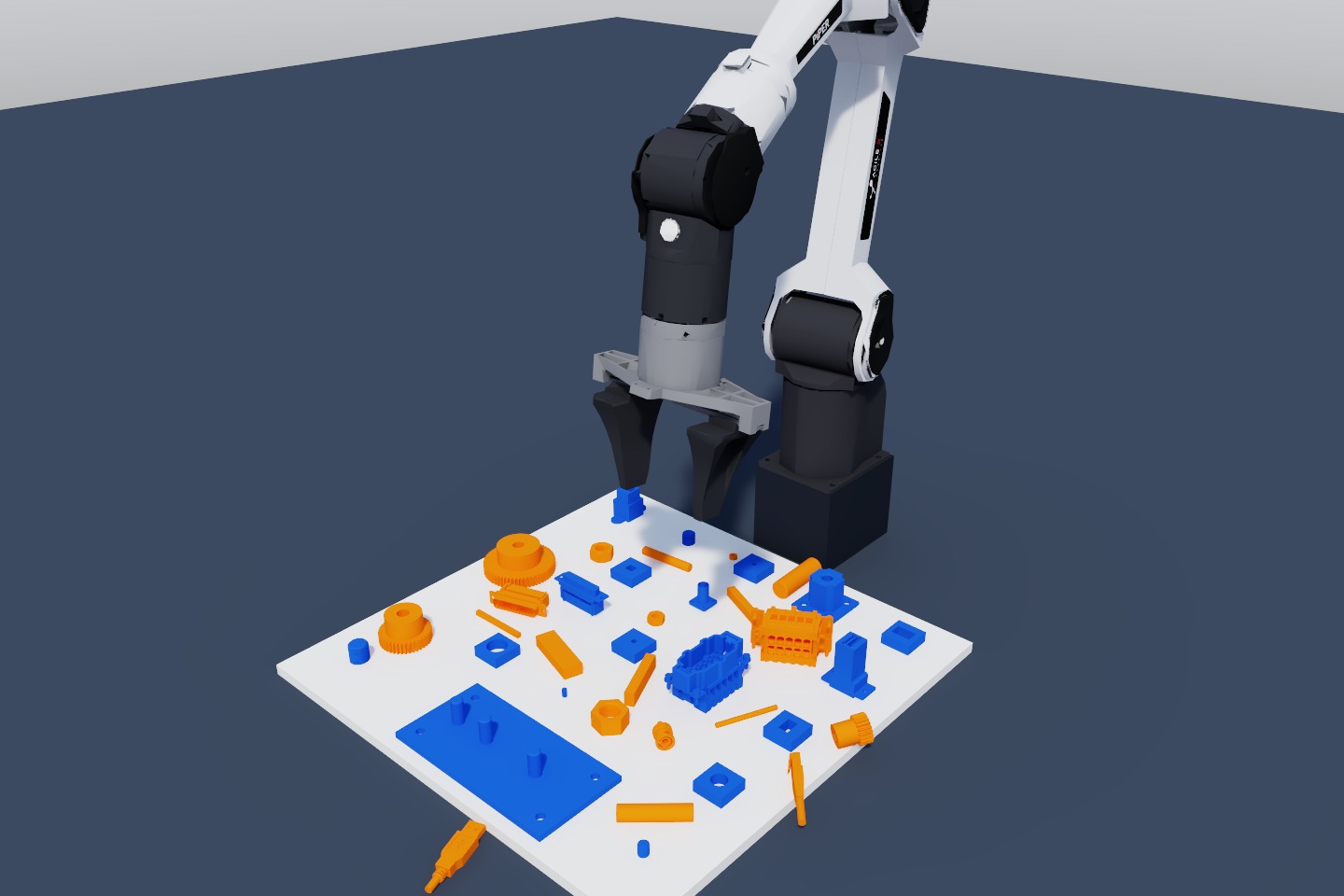}\\
    {\footnotesize (a) Initial board}
  \end{minipage}\hfill
  \begin{minipage}[t]{0.48\linewidth}
    \centering
    \includegraphics[width=\linewidth]{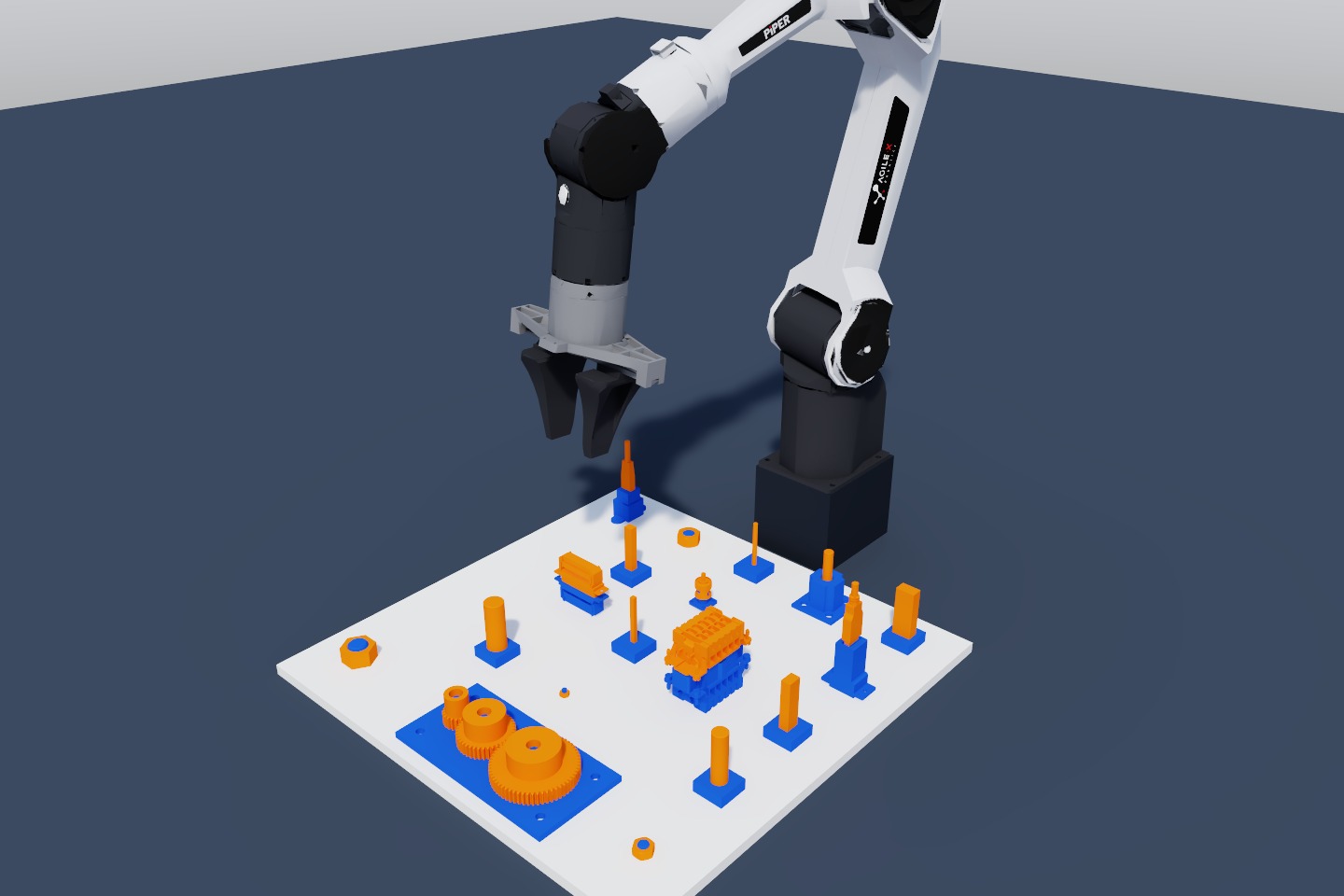}\\
    {\footnotesize (b) Assembled board}
  \end{minipage}\\[3pt]
  \begin{minipage}[t]{0.70\linewidth}
    \centering
    \includegraphics[width=\linewidth]{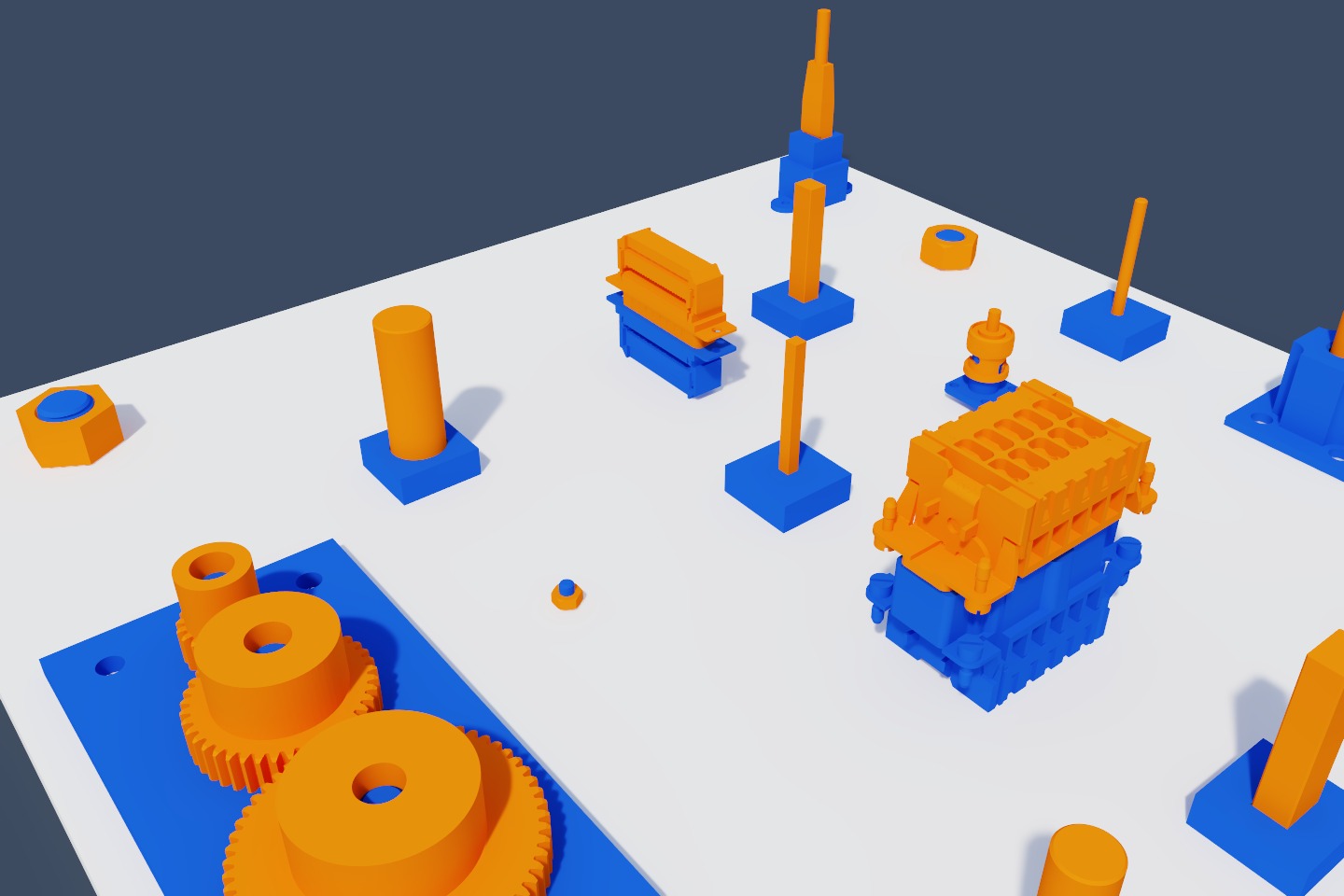}\\
    {\footnotesize (c) Gear teeth and threads}
  \end{minipage}
  \caption{NIST Task Board~1 in \MMP{}. (a)~The Piper arm with the loose parts for the 20 AssembleNIST~\cite{sun2026assemblenist} tasks. (b)~The assembled board. (c)~A closer view of the gear teeth, threaded nuts and connectors. The published policy in Sec.~\ref{sec:nist} controls a Franka arm.}
  \label{fig:app_nist}
\end{figure}

NIST Task Board~1~\cite{kimble2020benchmarking} includes pegs, gears, threaded nuts and connectors (Fig.~\ref{fig:app_nist}). We model the arm with the articulated-body algorithm (ABA) and implicit PD drives. Solving the fingers' \texttt{mimic} constraints together with contact constraints lets loads on the pads act on the gripper drive. For the AssembleNIST policy~\cite{sun2026assemblenist}, we used \texttt{mjFit} convex decomposition~\cite{bronars2026blind} to preserve the clearance of pegs and bores and SDF-DCD~\cite{giles2026sdfdcd} for threads and concave connectors. Section~\ref{sec:nist} reports the evaluation and training results.

In a separate throughput test, each Piper gripper lifted a 3\,cm cube by friction alone. On one RTX~5090 with rendering disabled, a step took 7.81\,ms for a $32\times32$ array of arms and 10.75\,ms for a $64\times64$ array. This corresponds to 131,000 and 381,000 arm steps per second (Table~\ref{tab:app_scale}).

\noindent\textbf{Example scripts.} These commands use the paths in \texttt{Metamorphysics/python/}.
\begin{lstlisting}[style=mmpsh]
# Piper XYZ preview & real-cell dual-ZED mirror
python piper_xyz.py --real --zed --external-zed \
  --marker-parts --sim-camera
# SfM hand-eye, joint-offset & board calibration
python piper_xyz_fit.py sfm_captures/<dir> --apply
python piper_board_calibration_imgui.py
# NIST Board 1 tasks (SDF-DCD) & DAT verification
python nist_imgui.py --robot piper --task N8 \
  --geometry sdfdcd
python nist_board_dat.py --check
# Parallel Piper contact-friction pick grid
python piper_pick.py 32 32 --exit-when-done
\end{lstlisting}

\clearpage
\section{Experimental Details and Additional Measurements}
\label{app:usecases}

We give the simulation settings for Sec.~\ref{sec:experiments} and report additional measurements on groups of manipulators, gear trains and clocks. We used NVIDIA RTX~5090 GPUs and AMD Threadripper~9970X CPUs. Appendix~\ref{app:pathtracer} describes the renderer.

\subsection{Choosing a command scale by simulation}
\label{app:commandpreview}

We froze a Piper PPO policy trained in both \MMP{} and MuJoCo Warp. Every 40\,ms we took the mean of the policy distribution over arm and gripper commands. Before each episode, we chose a multiplier for the six arm increments ($0.8$, $1.0$ or $1.2$) and held it fixed throughout the episode. We left the gripper output unscaled and kept the impedance gains, force clamp (50\,N) and stop threshold (65\,N) fixed in simulation.

We used every tray start in the evaluation bank for the large gear (118) and the 16\,mm rectangular peg (124). The planner had the exact initial state. The policy received noisy observations, tracking the part relative to the gripper once grasped. For each start, \MMP{} simulated each scale with the same eight draws of perception noise. We selected the scale with the most successes, breaking ties by fewer safety violations, then shorter mean time with failures charged 15\,s. Exact ties favored the default scale and then $0.8$. Pooling the previews across starts gave one fixed scale per task, $1.2$ for the gear and $0.8$ for the peg.

We saved the choices, then evaluated them in \MMP{} with eight fresh noise draws per start. We repeated the evaluation in MuJoCo Warp to test whether the choices transferred. We paired the draws across scales. A trial succeeded if all assembly keypoints came within 1\,mm of their targets by 15\,s without a safety violation.

\begin{table}[!ht]
  \centering
  \caption{Successful insertions out of 944 trials for the gear and 992 for the peg. The first three columns of counts use fixed multipliers. Preview selects one per start. The change from unmodified PPO (1.0) is in percentage points with a paired 95\% bootstrap interval (10,000 resamples of starts). A dash denotes identical outcomes on all trials.}
  \label{tab:commandpreview}
  \resizebox{\columnwidth}{!}{%
  \begin{tabular}{@{}llrrrrr@{}}
    \toprule
    Part & Evaluation & 0.8 & 1.0 & 1.2 & Preview & Change (pp) \\
    \midrule
    Gear & \MMP{} & 941 & 944 & 944 & 944 & --- \\
    Gear & MuJoCo Warp & 925 & 916 & 923 & 927 & $1.17\ [0.00,2.54]$ \\
    Peg & \MMP{} & 985 & 981 & 979 & 985 & $0.40\ [-0.20,1.11]$ \\
    Peg & MuJoCo Warp & 495 & 519 & 549 & 522 & $0.30\ [-2.82,3.33]$ \\
    \bottomrule
  \end{tabular}}
\end{table}

The selection changed the scale on 74 of 118 gear starts and 75 of 124 peg starts. For the gear, all 944 trials with the default scale already succeeded in \MMP{} (Table~\ref{tab:commandpreview}). In MuJoCo Warp, preview added 11 successes over the default and four over the pooled choice. For the peg, the pooled choice in \MMP{} was the least successful fixed scale in MuJoCo Warp. The results give little evidence that choosing a scale for each start improves on a well-chosen fixed scale.

For one start on an RTX~5090 we ran three successive batches of eight rollouts. After one warm-up per task, the median wall time for a decision over ten starts was 2.75\,s for the gear and 2.54\,s for the peg. This cost limits the current Python implementation to a choice before motion. It exceeds the 40\,ms available for an individual control step.

\textbf{RoboSimStudio prototype.}\label{app:robosimstudio} A narrow external \MMP{} ABA bridge to RoboSimStudio~\cite{chen2026robosimstudio} currently supports one Piper, a slab and a ground plane. A coordinate-convention check across 501 archived states differed by at most 0.000245\,mm; this tests the bridge rather than physical accuracy. A separate rollout browser compared TDS and ABA cube lifts under the shared \MMP{} contact solver. Its selected command tied the zero-offset baseline on all 32 held-out starts. General scene mapping and contact predicates remain open. The sponge-wiping example runs separately in \MMP{} and is not a validation of the bridge.

\subsection{Depth-Based Locomotion on ViSiR-Parkour}
\label{app:parkour}

\begin{figure}[t]
  \centering
  \includegraphics[height=3.4cm]{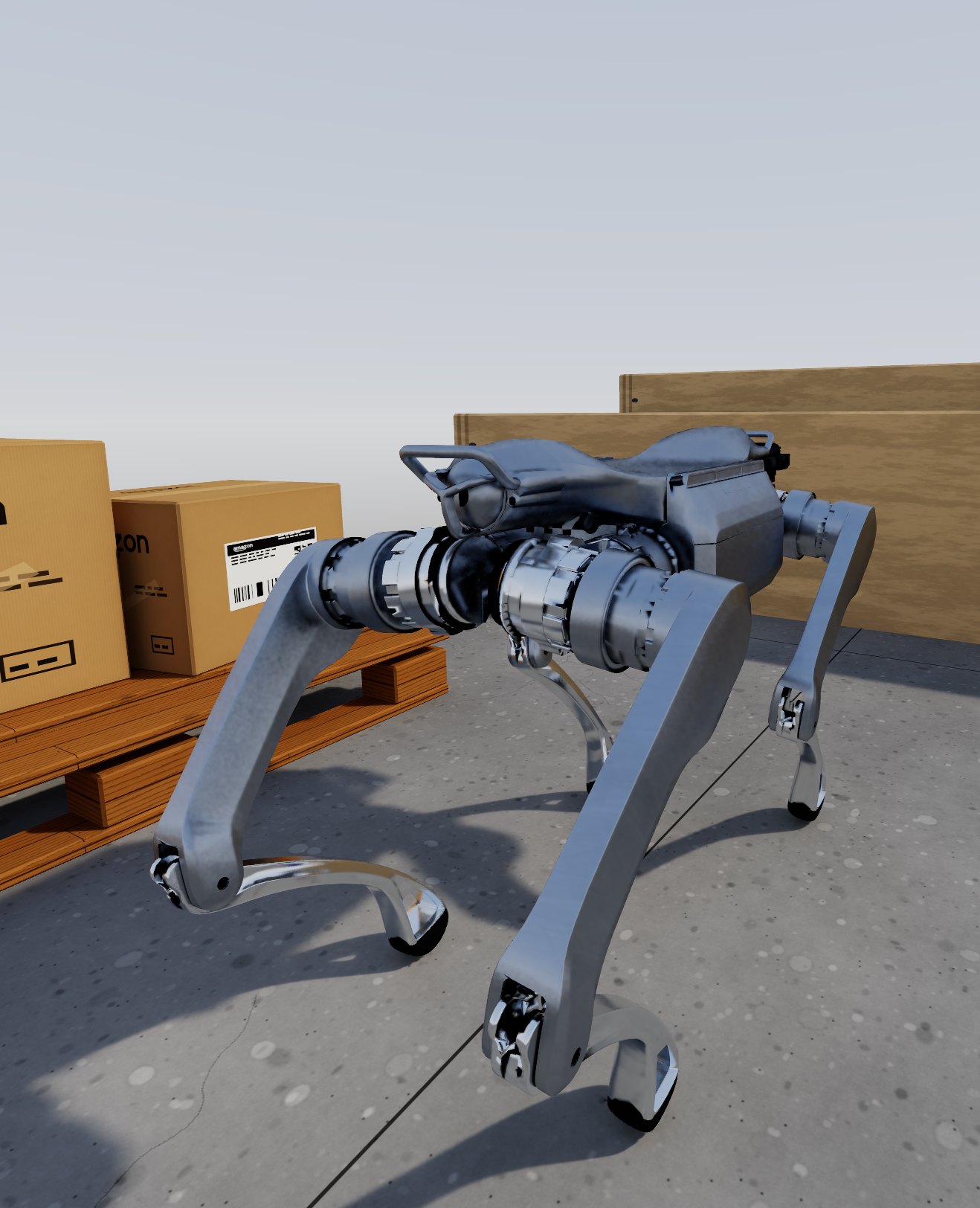}\hfill
  \includegraphics[height=3.4cm]{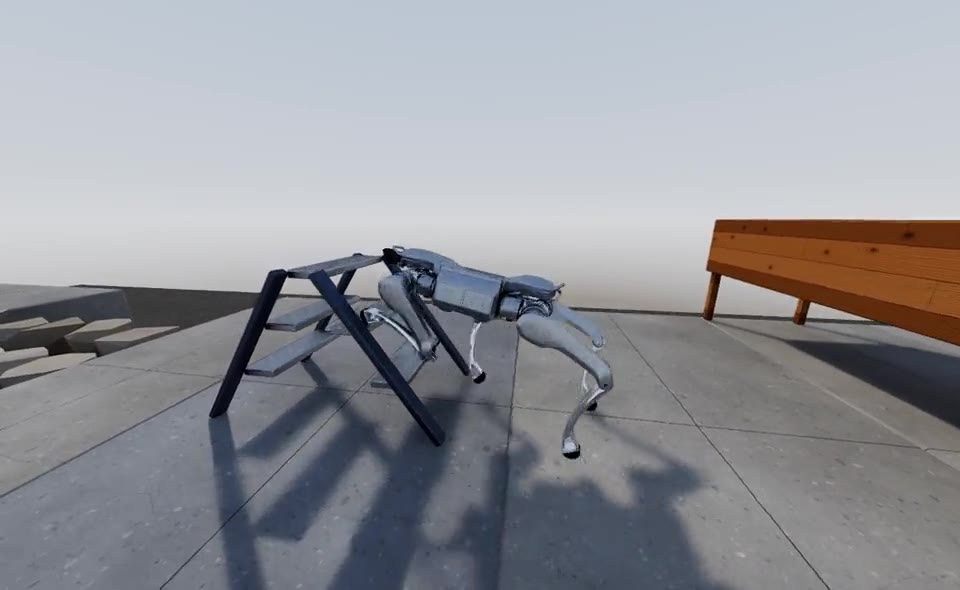}
  \caption{ViSiR-Parkour~\cite{wang2026visir} reproduction in \MMP. Left: Unitree~A2 quadruped on the 34\,m parkour course. Right: The distilled depth-vision student (\texttt{h12}) climbing the open-tread step ladder.}
  \label{fig:app_parkour}
\end{figure}

We reproduced the 34\,m ViSiR-Parkour course~\cite{wang2026visir} for the Unitree~A2 quadruped (Fig.~\ref{fig:app_parkour}). The controller operated at 50\,Hz with implicit PD gains $k_p=118$ and $k_d=7.54$. The policy received 45 proprioceptive inputs and depth images from two $64\times48$ cameras, one facing forward and one facing down. Both cameras updated every three policy steps with a delay of three steps.

We trained 4,096 robots in one world on one RTX~5090. Training took 7.1\,h for 12.9 billion transitions, or about 34 million episodes. A Warp kernel computed sphere--terrain contacts and passed them to \texttt{solve\_and\_integrate}. A 20\,ms control step took 0.98\,ms with these simplified contacts and 4.8\,ms with 32,000 boxes. MuJoCo Warp took 22.0\,ms with the original MJCF boxes and capsules (Table~\ref{tab:app_parkour}). Ray casting both depth images in Warp took 3.8\,ms. For more than 99.8\% of pixels, the depth agreed with MuJoCo's \texttt{mj\_multiRay} to within 2\,cm.
\begin{itemize}
  \item \textbf{Teacher.} We trained a policy with privileged state information using CUDA/CUTLASS PPO. One iteration took 35\,ms (2.7 million transitions/s). The curriculum included 12 obstacle types, from gaps and beams to open-tread ladders. We sampled starting states according to the teacher's success. With the full collision geometry, the teacher (\texttt{t23}) completed 83.2\% of 256 course runs involving the ladder.
  \item \textbf{Student.} We distilled the teacher into a CNN--GRU--MLP with 1.03 million parameters. We used both DAgger and the ViSiR combination of PPO and DAgger. Each iteration took 114\,ms. In addition to robots with sphere contacts, the training batch included 1,024 robots with full collision geometry in \MMP{} and 1,024 in CPU MuJoCo. From 32 randomized starts, the student (\texttt{h12}) finished the course 23 times in GPU \MMP{}, 21 times in CPU \MMP{} and six times in MuJoCo. All finishes required climbing the ladder. In MuJoCo, most failures occurred on the narrow zigzag beam or the ladder. Two runs ended when the robot bypassed the ladder. The engines differed in both contact response and step size (2\,ms in MuJoCo and 5\,ms in \MMP{}), so this test cannot separate their effects.
\end{itemize}

For one A2 on one Threadripper~9970X thread, a 20\,ms control step took 0.124\,ms in \MMP{} with $4\times4$ TGS substeps and 0.174\,ms in MuJoCo~C~3.14.

\begin{table}[t]
  \centering
  \caption{ViSiR-Parkour~\cite{wang2026visir} reproduction metrics in \MMP{} (RTX~5090 GPU and Threadripper~9970X CPU, 20\,ms policy step).}
  \label{tab:app_parkour}
  \resizebox{\columnwidth}{!}{%
  \begin{tabular}{@{}llr@{}}
    \toprule
    Stage / Benchmark & Configuration & Result \\
    \midrule
    Batched physics (4,096 A2s) & Simplified sphere contacts vs.\ MJW (native MJCF) & 0.98\,ms vs.\ 22.0\,ms (\textbf{22.5$\times$}) \\
    Batched physics (4,096 A2s) & \MMP{} native collision (32k boxes) vs.\ MJW & 4.8\,ms vs.\ 22.0\,ms (4.6$\times$) \\
    Depth raycasting (4,096 A2s) & $2\times 64\times 48$ Warp vs.\ \texttt{mj\_multiRay} & 3.8\,ms ($>99.8\%$ $<$2\,cm) \\
    Teacher PPO (\texttt{MMP\_PPO}) & 1 CUDA graph/iter, CUTLASS & 35\,ms/iter (2.7M/s) \\
    Student DAgger & Graph-captured rollout + update & 114\,ms/iter (7.1\,h total) \\
    Single-robot CPU step & 1 thread (TGS $4\times 4$ vs.\ MuJoCo~C) & 0.124\,ms vs.\ 0.174\,ms \\
    34\,m course (32 starts, ladder) & \MMP{} CUDA / \MMP{} CPU / MuJoCo & \textbf{23} / \textbf{21} / 6 of 32 \\
    \bottomrule
  \end{tabular}}
\end{table}

\subsection{Thin-Plate Stacking with CUDA SDF-DCD and Adapted DAT}
\label{app:plates}

\begin{figure}[t]
  \centering
  \includegraphics[width=0.92\columnwidth]{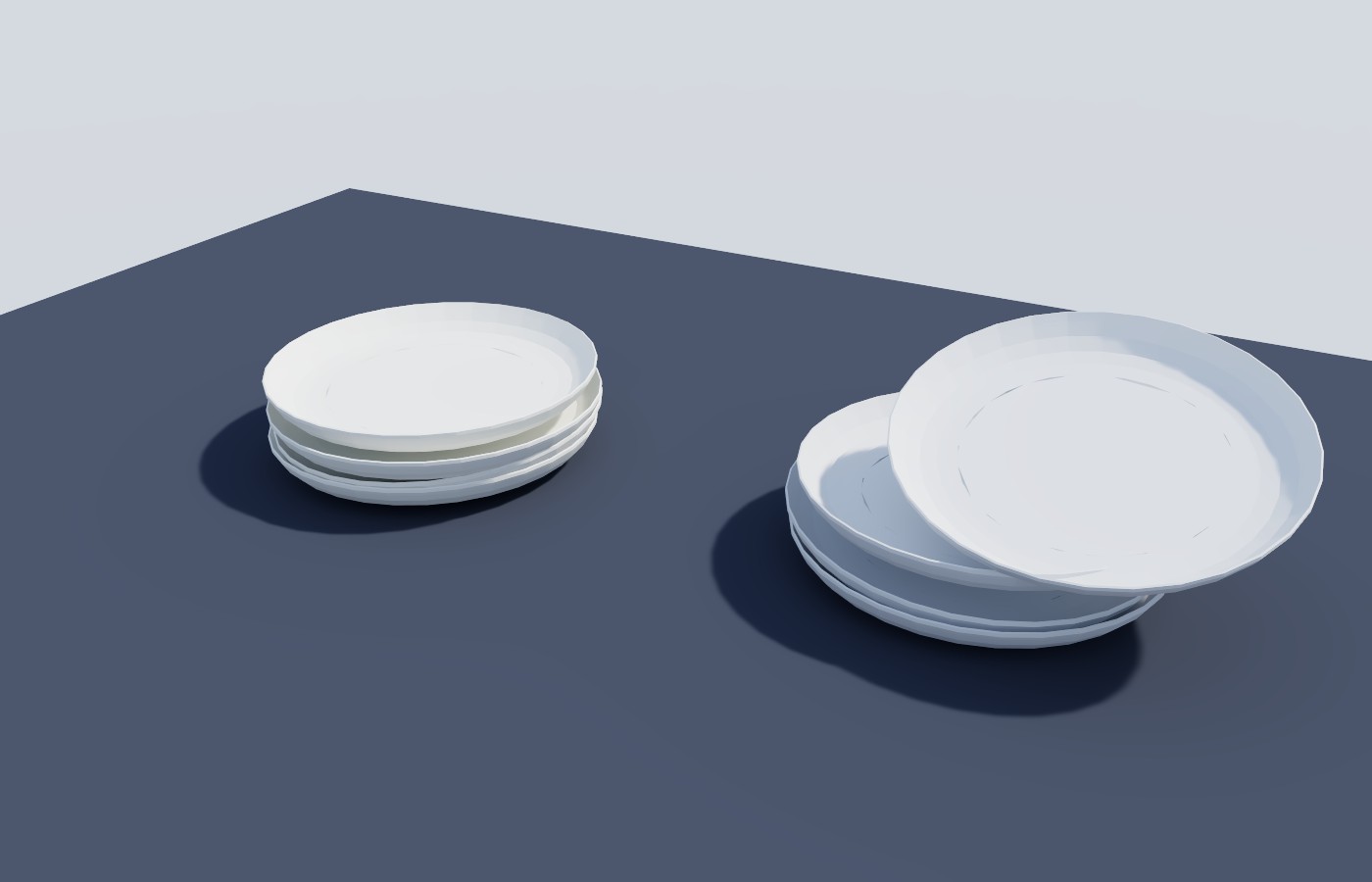}
  \caption{Monochrome ceramic dinner plates simulated with \MMP's CUDA SDF-DCD collider and adapted DAT post-step: two settled stacks with rim-on-rim leaning contact and no tunneling.}
  \label{fig:app_plates}
\end{figure}

The rotating rims in Fig.~\ref{fig:app_plates} can pass between contact normals. We tested two representations of each plate, a compound of 193 convex hulls and a voxel SDF. For the convex model we used speculative contacts with a 5\,mm reach and a 1\,mm rest offset. Our adaptation of DAT~\cite{chen2026divide} uses three rounds of four passes, with rescue manifolds and a bisection fallback (Sec.~\ref{sec:dat}). Table~\ref{tab:app_plates} separates measurements of overlap during a recorded stacking and dragging sequence from timings for resting stacks. We measured overlap with an exact separating-axis test on the convex hulls.

\begin{table}[t]
  \centering
  \caption{Thin dinner-plate stacking (193 hulls/plate or voxel SDF) on one RTX~5090: 3-run median step time (ms) at rest and \PlSessSec\,s interactive overlap.}
  \label{tab:app_plates}
  \resizebox{\columnwidth}{!}{%
  \begin{tabular}{@{}lrrrr@{}}
    \toprule
    Scene / Metric & \MMP{} Convex+DAT & \MMP{} No-DAT & \MMP{} SDF+DAT & STEEL \\
    \midrule
    1 plate (ms/step) & \PlOneDat & \PlOneNoDat & \PlOneSdf & \PlOneSteel \\
    16-plate stack (ms/step) & \PlSixteenDat & \PlSixteenNoDat & \PlSixteenSdf & \PlSixteenSteel\textsuperscript{*} \\
    4,096 plates, 16 tables (ms/step) & \PlBigDat & \PlBigNoDat & \PlBigSdf & OOM (145\,GiB) \\
    \midrule
    \PlSessSec\,s max plate--table overlap (mm) & \PlDatOnTableMm & \PlDatOffTableMm & ---\textsuperscript{\dag} & ---\textsuperscript{*} \\
    \PlSessSec\,s max plate--plate overlap (mm) & \PlDatOnPlateMm & \PlDatOffPlateMm & ---\textsuperscript{\dag} & ---\textsuperscript{*} \\
    \bottomrule
  \end{tabular}}
  \vspace{2pt}\\
  {\scriptsize \textsuperscript{*}Unstable 16-plate stack with STEEL in Newton Physics (omitted from overlap test). \textsuperscript{\dag}Overlap measured on 193-hull geometry with an exact separating-axis hull ruler.}
\end{table}

\textbf{Native primal Newton replay.} A separate 7,350-step plate replay with speculative contacts and DAT compared \MMP{}'s native two-body rigid manifold solvers. The recorded overlap diagnostic fell from 0.02059 to 0.00105\,mm with primal Newton, while median step time rose from 1.28 to 3.47\,ms and p99 from 2.13 to 77.65\,ms. These diagnostic values are separate from the exact hull measurement above. An exact comparison from identical poses and inputs, with identical sampling and the DAT fix in revision \texttt{4642cea}, remains necessary before reassessing H3. This native solver is distinct from the articulated TDS primal Newton solver in the MicroDuck curriculum.

\subsection{MicroDuck Physics Curriculum}
\label{app:physicscurriculum}

All three conditions used BF16 CUDA PPO on one RTX~5090, seed 42, 4,096 environments, 24 policy steps per rollout and 5,000 updates (491,520,000 transitions). Control ran at 50\,Hz with four 5\,ms physics steps. The curriculum used four 4\,mm contact spheres per foot with PGS for 3,500 updates, a four-point convex-sole approximation with PGS for 1,000, and the same soles with TDS cooperative primal Newton for 500. Both gait checks passed at the first opportunity. Switches retained the policy, optimizer, rollout state and normalization statistics and recaptured the CUDA graph. The final stage and the fixed primal Newton run share a contact model. Its manifold, self-contact and actuator approximations can differ from stock MuJoCo.

\begin{table}[!ht]
  \centering
  \caption{MicroDuck at equal training transitions, one training seed per condition. CPU and Warp planar errors (m/s) have different definitions; compare rows within each column. Falls are out of 256 randomized Warp worlds.}
  \label{tab:physicscurriculum}
  \resizebox{\columnwidth}{!}{%
  \begin{tabular}{@{}lrrrr@{}}
    \toprule
    Training physics & Loop (s) & CPU error & Warp error & Falls \\
    \midrule
    Physics curriculum & 155.38 & 0.0185 & 0.1010 & 8 \\
    Spheres + PGS throughout & 144.41 & 0.0653 & 0.0971 & 11 \\
    Soles + primal Newton throughout & 240.48 & 0.0234 & 0.0923 & 10 \\
    \bottomrule
  \end{tabular}}
\end{table}

CPU error is the mean norm of trial-average world velocity error over four commands and ten held-out actuator-delay seeds per command, each for five seconds. All 40 trials per policy remained upright. Warp reports stepwise body-frame planar velocity error before termination under changing commands and pushes, for up to 20\,s. These evaluation samples measure inference variability, not training variance, equivalence or hardware transfer.

Training-loop times sum synchronized updates, including graph capture and metric reads, but exclude setup, exports, gait checks and checkpointing. Including those costs through the last checkpoint with cached builds gives 158.83 versus 241.22\,s for the curriculum and fixed primal Newton (34.2\% reduction). In a separate equal-time check at the curriculum's 155.38\,s budget, the last checkpoint from the fixed primal Newton run was update 3,250 at 154.99\,s, with 0.0428\,m/s CPU error. The sphere-only run had already finished. Intermediate curriculum checkpoints cannot separate geometry refinement from additional learning.

\textbf{Learner control with Warp fixed.} In short timing windows, replacing PyTorch PPO with CUDA PPO while holding MuJoCo Warp fixed raised overall throughput by 1.27\% in TF32 and 7.76\% in BF16. The full Warp/CUDA PPO run contained a pause and GPU contention, so we do not rank the two full Warp training times. The matched physics controls in Table~\ref{tab:physicscurriculum} hold the learner fixed.

\subsection{Large-Scale Locomotion and Multi-Robot Worlds}
\label{app:largescale}

\begin{figure*}[p]
  \centering
  \begin{minipage}[t]{0.49\textwidth}
    \centering
    \includegraphics[width=\linewidth]{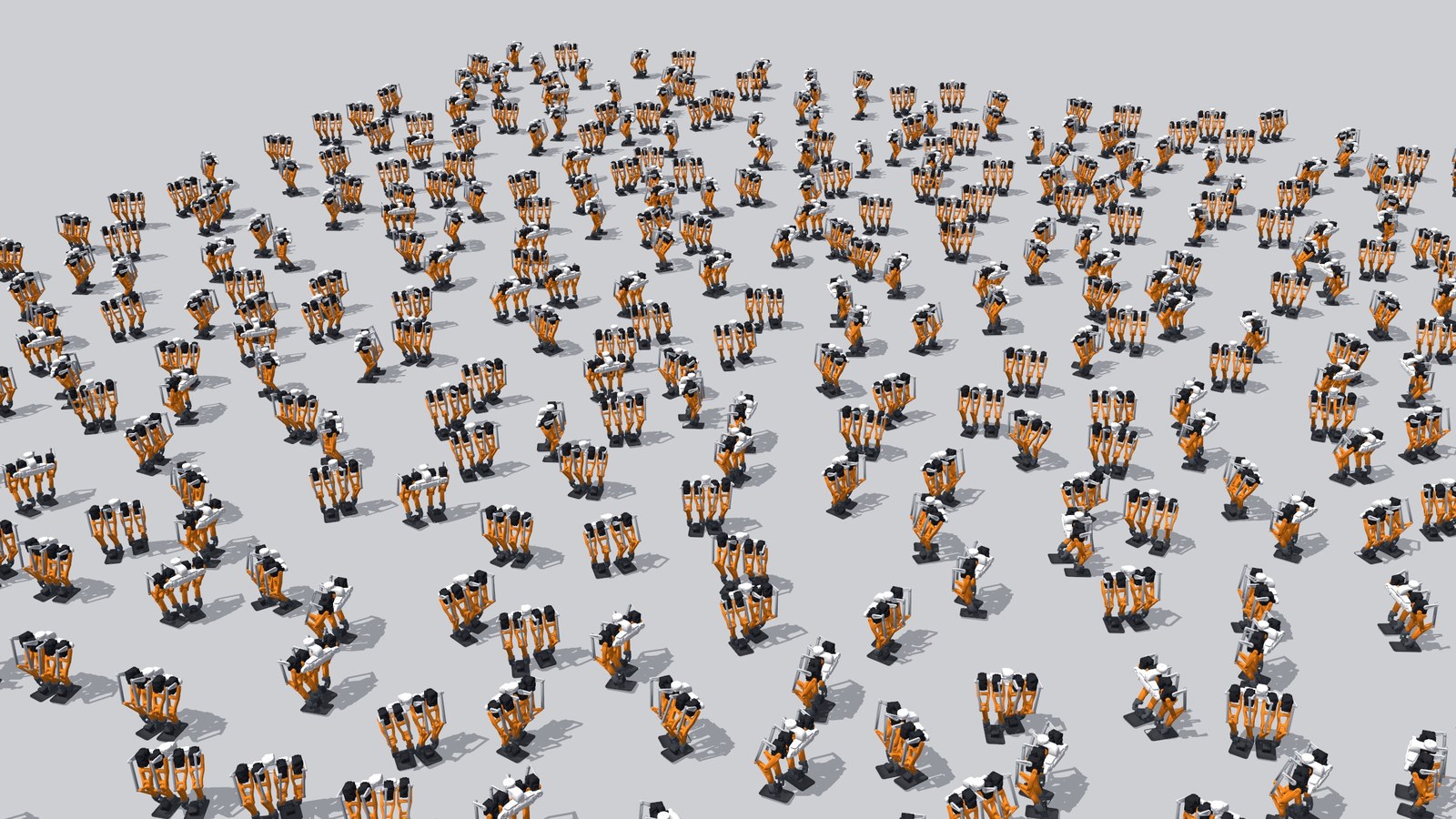}\\
    {\footnotesize (a) Closed-loop DR Legs biped swarm (up to \DrCapRobots{} on 1 GPU)}
  \end{minipage}\hfill
  \begin{minipage}[t]{0.49\textwidth}
    \centering
    \includegraphics[width=\linewidth]{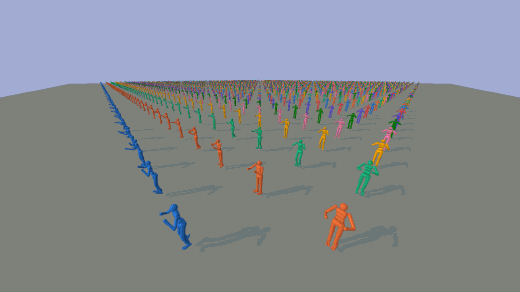}\\
    {\footnotesize (b) Single interacting world (\OwMaxHumanoids{} humanoids on 1 GPU)}
  \end{minipage}
  \caption{Large-scale articulated locomotion and single-world multi-robot simulation in \MMP{} on one RTX~5090.}
  \label{fig:app_scale}
\end{figure*}

We measured two different scaling limits (Fig.~\ref{fig:app_scale} and Table~\ref{tab:app_scale}). Independent environments share the GPU but can advance separately. In a single world the solver must also account for contacts between robots.
\begin{itemize}
  \item \textbf{Unitree G1.} For 4,096 robots with 44 links each, a 360\,Hz physics step took \GoneMmp\,ms with ABA, \GoneTds\,ms with baked TDS dynamics~\cite{heiden2021neuralsim} and \GoneNewton\,ms with MuJoCo Warp in Newton Physics. On \texttt{mjlab}'s flat velocity-tracking task~\cite{zakka2026mjlab}, a CUDA graph captured baked physics, task kernels and BF16 CUDA/CUTLASS PPO. Each iteration (24 steps per robot) took 38.8\,ms versus 355\,ms with MuJoCo Warp and \texttt{rsl\_rl}, or 21.5\,min versus about 3\,h for 30,000 iterations. To measure transfer we ran 512 robots for 20\,s in MuJoCo. After enabling 469 self-collision pairs at iteration 1,000, we observed fall rates of 0.4\% at iteration 15,000 and 2.1\% at iteration 29,999.
  \item \textbf{Unitree Go2.} With PyTorch PPO, 500 updates in 4,096 environments took \GoMjwarpWall\,s in MuJoCo Warp and \GoBakedWall\,s in \MMP{}. With \MMP{} fixed, WarpPPO took \GoBakedWpgWall\,s and CUDA/CUTLASS PPO took \GoBakedCutlassWallTwo\,s.
  \item \textbf{DR Legs.} Each biped has six four-bar loops and 337 self-collision pairs. With a direct Cholesky solve for the loops, one RTX~5090 held \DrCapRobots{} robots and advanced the batch in \DrCapMs\,ms per step (Fig.~\ref{fig:app_scale}a).
  \item \textbf{Interacting humanoids.} We enabled contact on all links and used dynamic coloring to schedule the contact solve. The largest scene contained \OwMaxHumanoids{} humanoids (Fig.~\ref{fig:app_scale}b). It used \OwMaxGib\,GiB and took \OwMaxMs\,ms to advance by 5\,ms.
\end{itemize}

\begin{table}[t]
  \centering
  \caption{Large-scale multi-robot, manipulation-grid, and single-world scaling summary on one NVIDIA RTX~5090.}
  \label{tab:app_scale}
  \resizebox{\columnwidth}{!}{%
  \begin{tabular}{@{}llrr@{}}
    \toprule
    Robot / Benchmark & Scale (GPUs) & \MMP{} & Baseline \\
    \midrule
    Piper pick grid (headless) & 1,024 arms (1) & 7.81\,ms (131k/s) & --- \\
    Piper pick grid (headless) & 4,096 arms (1) & 10.75\,ms (381k/s) & --- \\
    Unitree~G1 (44 links, 360\,Hz) & 4,096 robots (1) & \GoneMmp\,ms (ABA) & \GoneNewton\,ms (Newton Physics) \\
    Unitree~G1 PPO (LOD, 30k it.) & 4,096 envs (1) & 38.8\,ms/it (9.2$\times$) & 355\,ms/it (\texttt{mjlab}/MJW) \\
    Unitree~Go2 PPO (500 upd.) & 4,096 envs (1) & \GoBakedCutlassWallTwo\,s (15.0$\times$\textsuperscript{a}) & \GoMjwarpWall\,s (MJW+PyTorch \texttt{rsl\_rl}) \\
    DR Legs loops (1,000 upd.) & 4,096 envs (1) & \DrBakedWall\,min (2.5$\times$) & \DrMjwarpWall\,min (MJW+PyTorch \texttt{rsl\_rl}) \\
    DR Legs max capacity & \DrCapRobots{} robots (1) & \DrCapMs\,ms/step & --- \\
    1-world humanoids ($k=64$) & 64 robots (1) & \OwMmpAtSixtyFour\,ms/step & \OwSteelMaxMs\,ms (STEEL) \\
    1-world humanoids ($k=128$) & 128 robots (1) & 1.06\,ms/step & \OwMjwarpMaxMs\,ms (MJW) \\
    1-world humanoids (max) & \OwMaxHumanoids{} robots (1) & \OwMaxMs\,ms (\OwMaxGib\,GiB) & OOM/limit \\
    \bottomrule
  \end{tabular}}
  \vspace{2pt}\\
  {\scriptsize \textsuperscript{a}Fused CUDA+CUTLASS PPO vs.\ MuJoCo Warp + PyTorch \texttt{rsl\_rl}; 2.9$\times$ under matched PyTorch \texttt{rsl\_rl} (30.4\,s vs.\ 89\,s).}
\end{table}

\subsection{CUDA SDF-DCD Gears, Meshing Trains, and Mechanical Clock}
\label{app:gears}

\begin{figure*}[p]
  \centering
  \begin{minipage}[t]{0.42\textwidth}
    \centering
    \includegraphics[height=4.5cm,width=\linewidth,keepaspectratio]{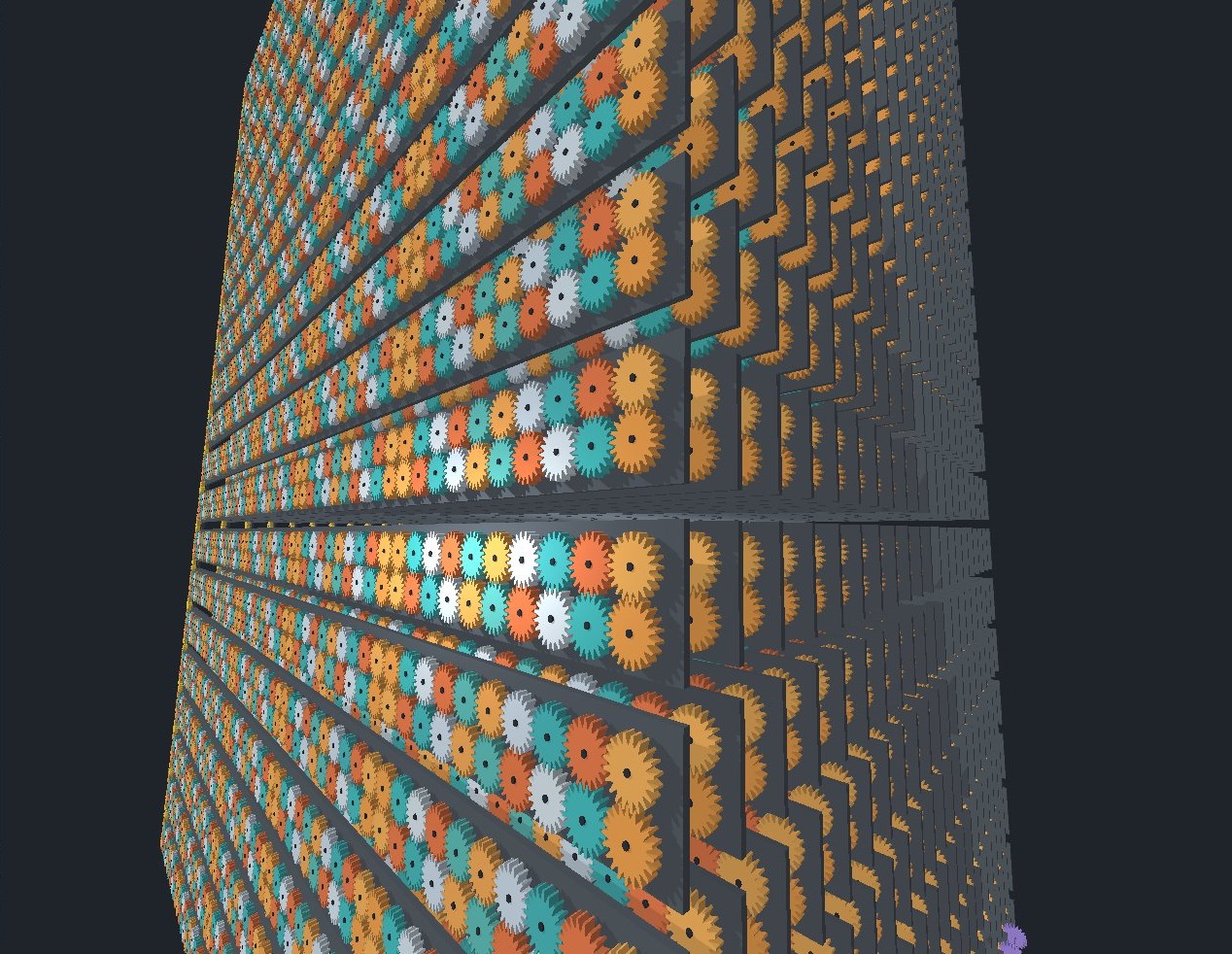}\\
    {\footnotesize (a) 44,100 connected SDF-DCD train gears}
  \end{minipage}\hfill
  \begin{minipage}[t]{0.26\textwidth}
    \centering
    \includegraphics[height=4.5cm,width=\linewidth,keepaspectratio]{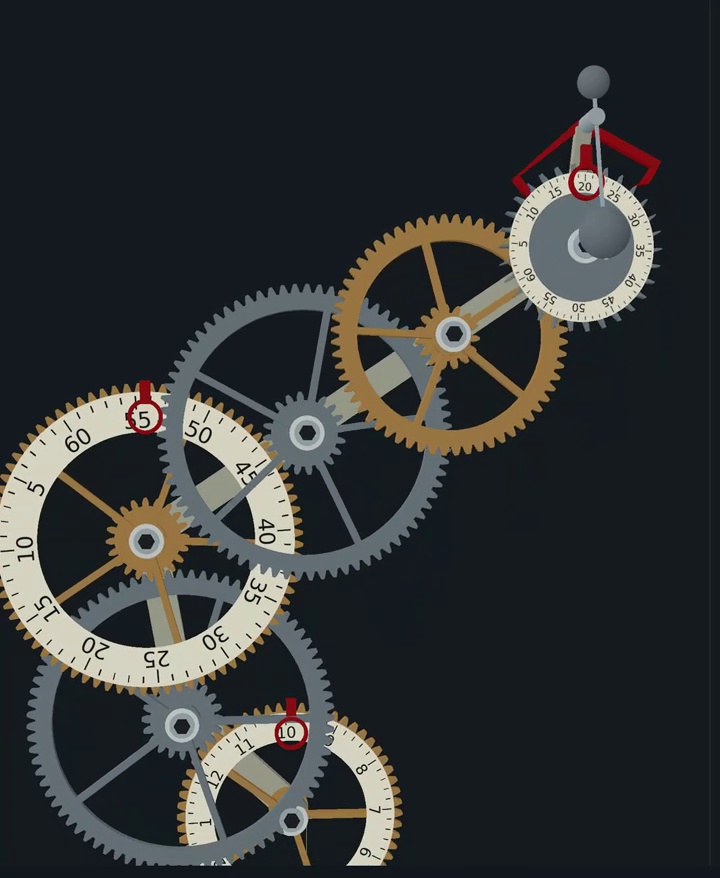}\\
    {\footnotesize (b) SDF clock \& escapement}
  \end{minipage}\hfill
  \begin{minipage}[t]{0.26\textwidth}
    \centering
    \includegraphics[height=4.5cm,width=\linewidth,keepaspectratio]{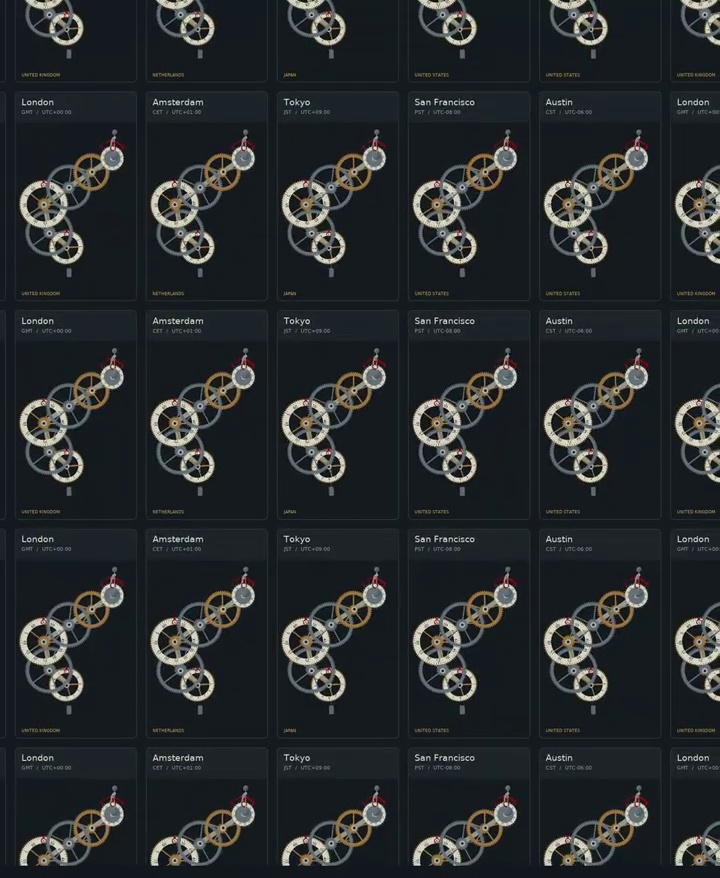}\\
    {\footnotesize (c) Batched neural clocks}
  \end{minipage}
  \caption{Concave signed-distance collision detection (CUDA SDF-DCD) and hybrid surrogate simulation in \MMP. (a)~Single coupled 3D gear board (\texttt{sdf\_gear\_board} $100\times 20\times 20$: 44,100 train gears across $21\times 21$ boards, 420 gold idlers, and 20 violet compound layer connectors; 29.48\,ms/frame on one RTX~5090). (b,c)~Gravity-driven mechanical clock with five meshing SDF gears, anchor escapement, pendulum, and 20-link cord running analytically or batched via the FP16 tensor-core surrogate.}
  \label{fig:app_gears}
\end{figure*}

A signed distance field lets us represent the concave surfaces between gear teeth directly. Our CUDA implementation of SDF-DCD~\cite{giles2026sdfdcd} uses conservative bounds on the transformed fields in the broad phase. We cache four features across steps and use importance sampling and Nelder--Mead optimization to find contacts. Deterministic Halton sampling is optional. The \texttt{SdfStep} stage and the articulated dynamics run in the same CUDA graph. Figure~\ref{fig:app_gears} and Table~\ref{tab:app_gears} cover three tests.
\begin{itemize}
  \item \textbf{Gear stacks and boards.} We used four collision steps per $1/60$\,s frame for stacks of ten gears. A $25\times25$ grid of stacks took 6.79\,ms per frame. A $50\times50$ grid took 17.35\,ms including host validation. We also measured a single connected gear board (\texttt{sdf\_gear\_board}, $100\times20\times20$). Its 44,100 train gears, 420 idlers and 20 compound shafts took 29.48\,ms per frame on one RTX~5090.
  \item \textbf{Passive gear train.} We applied torque only to the first gear. All ten gears rotated through about $103^\circ$--$110^\circ$, with adjacent gears turning in opposite directions. Maximum axle drift was 0.32\,mm with SDF-DCD and 0.37\,mm with \texttt{mjFit}. The peak numbers of contact manifolds were 52 and 13, respectively. When we separated the gears, only the first gear turned.
  \item \textbf{Clock.} A weight on a 20-link cord drives five gears and an anchor escapement (Fig.~\ref{fig:app_gears}b,c). The FP16 network has \NcParams{} million parameters. At each step we check the tooth phases against the measured backlash limits. A grab transfers the clock to the analytical solver. If a tooth skips, the two models can continue to disagree after release (Sec.~\ref{sec:clockexp}).
\end{itemize}

\begin{table*}[p]
  \centering
  \caption{CUDA SDF-DCD gear systems and hybrid FP16 mechanical clock surrogate benchmarks on one RTX~5090.}
  \label{tab:app_gears}
  {\footnotesize
  \begin{tabular}{@{}lrrr@{}}
    \toprule
    System / Workload & Scale & Time / Drift & Speedup / Notes \\
    \midrule
    Voxel-SDF gear stacks ($25\times 25$) & 6,250 gears & 6.79\,ms/frame & 92.0k stack-FPS \\
    Voxel-SDF gear stacks ($50\times 50$) & 25,000 gears & 17.35\,ms/frame & 144.1k stack-FPS \\
    Coupled SDF gear board ($100\times 20\times 20$) & 44,100 train gears & 29.48\,ms/frame & 33.9\,FPS (44,540 total) \\
    10-gear train (CUDA SDF-DCD) & 10 meshing gears & 0.32\,mm drift & 52 peak manifolds \\
    10-gear train (\texttt{mjFit} convex) & 10 meshing gears & 0.37\,mm drift & 13 peak manifolds \\
    \midrule
    Clock surrogate vs.\ solver & 1 clock & \NcOneNet\,ms vs.\ \NcOneSolver\,ms & \NcOneSpeedup$\times$ (FP32) \\
    Clock surrogate vs.\ solver & 1,024 clocks & \NcBatchNet\,ms vs.\ \NcBatchSolver\,ms & \textbf{\NcSpeedup$\times$} (FP16) \\
    Clock surrogate scaling & 10,000 clocks & \NcFpSixteenTenK\,ms (FP16) & \NcFpThirtyTwoTenK\,ms (FP32) \\
    Clock surrogate scaling & 40,000 clocks & \NcFpSixteenFortyK\,ms (FP16) & \NcDriftPct\% 60\,s drift \\
    \bottomrule
  \end{tabular}}
\end{table*}

\textbf{NeDO comparison protocol.} We fixed the garment-trained NeDO checkpoint~\cite{zhou2026nedo} and used 1,024 matched clock starts (0.002\,rad jitter, seed 0), 120 warm-up frames and 3,600 timed frames at 60\,Hz (Sec.~\ref{sec:clockexp}). Synchronized wall times include angle recording and host transfer, excluding setup and graph capture. The direct solve uses the same reduced seven-hinge model as NeDO, with gear springs, a linearized pallet stop and constant torque but no cord, SDF contacts or grabs. NeDO runs ten FP32 iterations. The clock-trained predictor uses FP32 or FP16. The comparison combines differences in training, architecture and precision. We have yet to measure full interaction previews and manipulation success.

\subsection{Hardware and Software Versions}
\label{app:bench_env}

Table~\ref{tab:bench_env} lists the hardware and software used in Sec.~\ref{sec:experiments} and Appendices~\ref{app:python}--\ref{app:wuji}.

\begin{table*}[p]
  \centering
  \caption{Pinned hardware, CUDA/driver stack, and baseline software revisions used for all timed benchmarks.}
  \label{tab:bench_env}
  {\footnotesize
  \begin{tabular}{@{}l p{0.74\textwidth}@{}}
    \toprule
    Component & Version / Pinned Revision \\
    \midrule
    GPU / CPU & 2$\times$ NVIDIA RTX~5090 (\texttt{sm\_120}); AMD Threadripper~9970X \\
    NVIDIA driver / CUDA & Driver 610.57.04; CUDA Toolkit 13.4 (\texttt{V13.4.59}) \\
    CUTLASS / PyTorch & CUTLASS 4.x (\texttt{0383f97}); PyTorch 2.16 (CUDA~13.2) / 2.11 (\texttt{cu130}) \\
    MuJoCo Warp & \texttt{4.0.1} (Go2, DR Legs, \texttt{mjlab} G1; \texttt{warp-lang 1.17/1.19}); \texttt{3.14.0} (NIST, 1-world, ViSiR) \\
    Newton Physics / STEEL & \texttt{1.9.0.dev0}: \texttt{c96684ee} (plates, 1-world); \texttt{b3528c6c} / \texttt{c805dd8d} (Go2/DR Legs) \\
    Isaac~Lab / \texttt{mjlab} / \texttt{rsl\_rl} & Isaac~Lab 2.3.2 (Isaac~Sim 5.1, PhysX~5.6.1 GPU, \texttt{omni.physx 107.3.26}) + \texttt{rsl\_rl} 5.4.2 (\texttt{be53b71}, Wuji); Isaac~Lab \texttt{47.2.0} (\texttt{a6443bf92}, \texttt{d5a2e5921}) + \texttt{rsl\_rl} 5.4.1 (Go2/DR Legs); \texttt{mjlab} \texttt{1.6.0} (\texttt{447b0edb9}) + \texttt{rsl\_rl} 5.5.2 (G1) \\
    MuJoCo C & \texttt{3.14.0} (AssembleNIST \& ViSiR-Parkour CPU timings) \\
    \bottomrule
  \end{tabular}}
\end{table*}

\clearpage
\section{Wuji Hand~2 In-Hand Reorientation and End-to-End CUDA Optimizations}
\label{app:wuji}

We implemented the 20-DOF \texttt{Wuji-Hand2-Reorient-v0} task from \texttt{wuji-isaaclab}~\cite{wuji2026isaaclab} in CUDA. The implementation runs independently of Isaac~Sim, Isaac~Lab, PhysX and \texttt{rsl\_rl}. Each run uses 16,384 hands and a 54\,mm cube of mass 120\,g per hand. We kept the nine reward terms, goal schedule, curricula, disturbances and initial domain randomization fixed. The actor receives 207 inputs and the critic 413, including histories. We used the \texttt{rsl\_rl}~5.4.2 PPO settings, with layer widths 207--512--256--128--40 for the actor and 413--512--512--256--128--1 for the critic. All runs used RTX~5090 GPUs.

Each physics step lasts 10\,ms and comprises two 5\,ms substeps. The policy runs at 50\,Hz. We combine \texttt{tds\_bake} articulated dynamics with the \MMP{} contact solver. We test the cube against 27 convex link hulls using the separating axis theorem, reducing the vertex budget from 64 to 32 per hull. Capsules and hulls supply self-collision penalties. A single CUDA graph contains 40 policy steps, generalized advantage estimation and four epochs of 32 minibatches each. The learner uses CUTLASS matrix products in TF32 or BF16. No host transfers are needed within the iteration. Checkpoints are compatible with \texttt{rsl\_rl}~5.4 and can be exported to ONNX.

\begin{figure*}[t]
  \centering
    \begin{minipage}[t]{0.42\textwidth}
      \centering
      \includegraphics[height=5.0cm,width=\linewidth,keepaspectratio]{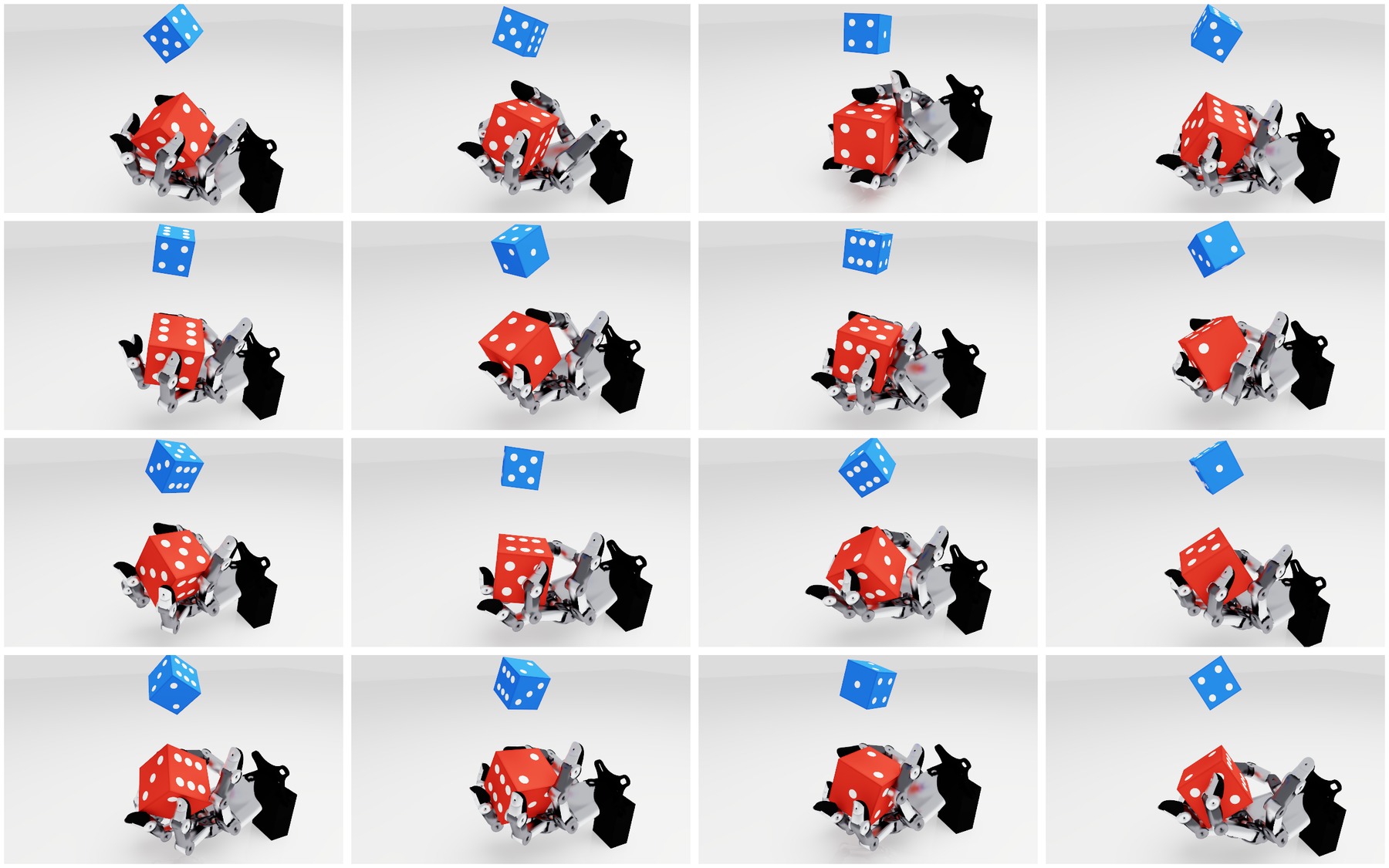}\\[2pt]
      {\footnotesize (a) 16 parallel hands at goal-alignment moments}
    \end{minipage}\hfill
    \begin{minipage}[t]{0.56\textwidth}
      \centering
      \includegraphics[height=5.0cm,width=\linewidth,keepaspectratio]{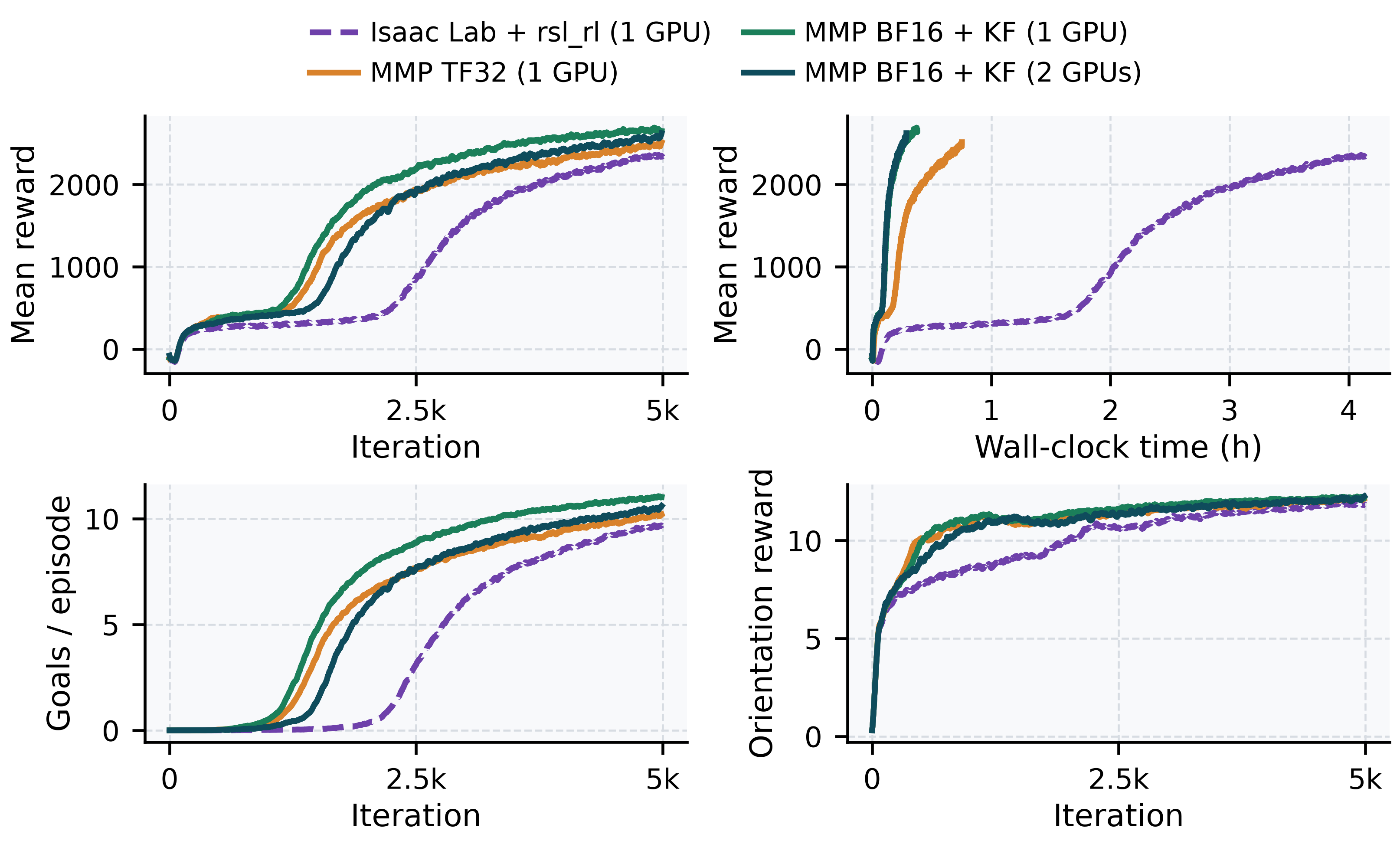}\\[2pt]
      {\footnotesize (b) Reward and goals per episode vs.\ iterations and wall-clock time}
    \end{minipage}
  \caption{Wuji Hand~2 reorientation with 16,384 environments. (a)~Each of 16 hands is shown when the red cube matches the blue target. (b)~The two-GPU run reached eight goals per episode after 8.3\,min and the Isaac~Lab final training average of 9.67 goals after 12.4\,min (iteration 3,399). The corresponding times for the Isaac~Lab run were 3\,h\,02\,min and 4\,h\,09\,min. Table~\ref{tab:app_wuji_xeval} gives the timing conditions.}
  \label{fig:app_wuji}
\end{figure*}

\begin{table*}[t]
  \centering
  \caption{Training cost and transfer for Wuji Hand~2. We evaluated each policy on 512 hands in deterministic 60\,s episodes with self-collision enabled. Each configuration used one training seed. We compute speedups using Isaac~Lab's uncontended median of 2.772\,s per iteration (iterations 0--2,450). The median over all 5,000 iterations was 3.011\,s because the second half overlapped another workload. Time to eight goals can vary with training.}
  \label{tab:app_wuji_xeval}
  \resizebox{\textwidth}{!}{%
  \begin{tabular}{@{}lcrrrrrr|rrr|rrr@{}}
    \toprule
    & & \multicolumn{6}{c|}{Training Cost (5,000 iters, 16,384 envs)} & \multicolumn{3}{c|}{Eval in \MMP/\texttt{tds\_bake}} & \multicolumn{3}{c}{Eval in Isaac~Lab (PhysX)} \\
    Policy & GPUs & Time & s/iter & Speedup & To 8 goals & GPU & Host & Goals & Drops & Ori.\ err & Goals & Drops & Ori.\ err \\
    \midrule
    Isaac~Lab + \texttt{rsl\_rl} (it 2450) & 1 & 1\,h\,55\,m & 3.011 & 1.0$\times$ & --- & 12.5\,GiB & 17.8\,GiB & 6.97 & 6.4\% & 0.884 & 8.01 & 4.5\% & 0.872 \\
    Isaac~Lab + \texttt{rsl\_rl} (final) & 1 & 4\,h\,09\,m & 3.011 & 1.0$\times$ & 3\,h\,02\,m & 12.5\,GiB & 17.8\,GiB & 27.68 & 3.3\% & 0.627 & 28.53 & 1.6\% & 0.593 \\
    \midrule
    \MMP{} TF32 (it 2349) & 1 & 20.7\,m & 0.490 & 5.7$\times$ & --- & 4.4\,GiB & 1.4\,GiB & 22.12 & 1.4\% & 0.725 & 20.53 & 2.9\% & 0.748 \\
    \MMP{} TF32 (final) & 1 & 45.2\,m & 0.490 & 5.7$\times$ & 25.0\,m & 4.4\,GiB & 1.4\,GiB & 28.87 & 1.6\% & 0.607 & 27.87 & 2.1\% & 0.598 \\
    \MMP{} BF16 (final) & 1 & 25.4\,m & 0.303 & 9.2$\times$ & 12.3\,m & 4.2\,GiB & 1.2\,GiB & 30.17 & 1.0\% & 0.600 & 29.58 & 1.2\% & \textbf{0.584} \\
    \MMP{} BF16 (final) & 2 & 18.0\,m & 0.215 & 12.9$\times$ & \textbf{8.3\,m} & 2$\times$3.1\,GiB & 2$\times$1.6\,GiB & 29.91 & 0.8\% & 0.610 & 29.10 & 2.0\% & 0.601 \\
    \textbf{\MMP{} BF16 + KF collide (final)} & 1 & 22.7\,m & 0.272 & \textbf{10.2$\times$} & 9.6\,m & \textbf{4.2\,GiB} & \textbf{1.2\,GiB} & \textbf{30.75} & \textbf{0.2\%} & \textbf{0.598} & \textbf{30.25} & \textbf{0.2\%} & 0.586 \\
    \textbf{\MMP{} BF16 + KF collide (final)} & 2 & \textbf{17.3\,m} & \textbf{0.202} & \textbf{13.7$\times$} & 9.4\,m & 2$\times$3.2\,GiB & 2$\times$1.6\,GiB & 29.85 & 1.0\% & 0.602 & 29.28 & 0.6\% & 0.591 \\
    \bottomrule
  \end{tabular}}
\end{table*}

\subsection{Cost of each optimization}
\label{app:wuji_opt}

We timed simulation and learning separately (Table~\ref{tab:app_wuji_ladder}). The reference used Isaac~Lab~2.3.2, PhysX~5.6.1 GPU TGS with eight position and four velocity iterations, and \texttt{rsl\_rl}~5.4.2. It used 12.5\,GiB of device memory and 17.8\,GiB of host memory. We report iteration speedups relative to the uncontended part of this run.
\begin{enumerate}
  \item \textbf{Single graph.} With collision detection, baked dynamics, task evaluation and TF32 PPO in one CUDA graph, the median iteration took 0.490\,s. Simulation took 263\,ms and PPO took 218\,ms. The run finished in 45.2\,min, using 4.2--4.4\,GiB on the GPU and 1.2--1.4\,GiB on the host.
  \item \textbf{Contact rows.} By default, \texttt{tds\_bake} stores the impulse response $W=M^{-1}J^\top$ over all 20 degrees of freedom. For a fixed palm, a contact on one finger has zero response on the other fingers. Storing and applying the response only on the four active degrees of freedom reduced storage from 5,755 to 2,675 floats per world. Simulation time fell from 263 to 179\,ms per iteration. The states agreed to floating-point precision.
  \item \textbf{Learner precision.} Using BF16 matrix products and separate streams for the actor and critic reduced PPO time from 221 to 117\,ms per iteration. The median iteration took 0.303\,s over the full 25.4\,min run.
  \item \textbf{Self-collision.} In a sweep of joint limits with a 0.1\,rad margin, 79 of 310 link pairs never approached within 2\,mm. Omitting these checks gave bitwise identical states in our test but saved only 0.5\,ms per iteration. Forward kinematics and gravity torques accounted for most of the substep cost. Doubling the batch to 32,768 hands increased throughput by 12\%. We observed no further gain at 65,536 hands or above. Sharing one GPU between two runs reduced total throughput from 2.22 to 2.14 million transitions per second.
  \item \textbf{Hull--cube collision.} We gave six coding agents the production \texttt{k\_collide} kernel in an NVIDIA Kernel Factory run (\texttt{wuji-hand2-collide}). Candidate \texttt{4d465c0e} distributes hull vertices across the lanes of one warp per pair and precomputes face normals at startup. Kernel time fell from 0.433 to 0.155\,ms on an RTX~PRO~6000 and from 346 to 127\,$\mu$s per call during training on an RTX~5090. The latter reduced time per policy step from 0.69 to 0.26\,ms. An iteration took 0.272\,s and training took 22.7\,min. The four \texttt{compute-sanitizer} checks (memory, races, synchronization and initialization) reported no errors. Differences exceeded $10^{-4}+10^{-3}|x|$ for 0.02\% of contacts and 0.06\% of impulses, below the 0.1\% tolerance for near ties.
  \item \textbf{Two GPUs.} We assigned 8,192 hands to each RTX~5090 and used NCCL to average gradients and reduce normalization and advantage statistics. An iteration took 0.202\,s and 5,000 iterations took 17.3\,min. Halving the batch on each device sped up simulation by about 1.4$\times$. The final parameters were bitwise identical across the two ranks. This check measures agreement within one run.
\end{enumerate}

\noindent\textbf{GPU profile.} With 16,384 hands, the time per policy step fell from 3.9 to 3.4\,ms. Each step comprises two world steps with two substeps each. In the \texttt{nsys} profile, the soft step in \texttt{tds\_bake} took 2.01\,ms (58\%). Preparing solver rows took 0.41\,ms, self-collision and gravity torques took 0.39\,ms, and rewards, resets and observations took 0.38\,ms. The time in \texttt{k\_collide} fell from 0.69 to 0.26\,ms. Only PPO used tensor cores. The simulation kernels ran sequentially in FP32.

\begin{table*}[t]
  \centering
  \caption{Wuji Hand~2 optimization ladder (16,384 hands, 40 steps $\times$ 4 epochs $\times$ 32 minibatches, RTX~5090; iteration-throughput speedup vs.\ Isaac~Lab's uncontended 2.772\,s/iter median).}
  \label{tab:app_wuji_ladder}
  {\footnotesize
  \begin{tabular}{@{}lrrrr@{}}
    \toprule
    Configuration & Sim & PPO & Bench & Full Run (5k iters) \\
    \midrule
    TF32, original solver rows & 263\,ms & 218\,ms & 0.48\,s (5.8$\times$) & 0.490\,s (5.7$\times$, 45.2\,min) \\
    + \texttt{response\_dofs} rows patch & 179\,ms & 221\,ms & 0.40\,s (6.9$\times$) & --- \\
    + BF16 tensor-core PPO & 179\,ms & 117\,ms & 0.296\,s (9.4$\times$) & 0.303\,s (9.2$\times$, 25.4\,min) \\
    + self-collision pruning & 176\,ms & 118\,ms & 0.294\,s (9.4$\times$) & bit-identical \\
    \textbf{+ Kernel Factory \texttt{k\_collide}} & \textbf{154\,ms} & \textbf{119\,ms} & \textbf{0.273\,s (10.2$\times$)} & \textbf{0.272\,s (10.2$\times$, 22.7\,min)} \\
    2 GPUs (NCCL), BF16 + patch & --- & --- & --- & 0.215\,s (12.9$\times$, 18.0\,min) \\
    \textbf{2 GPUs (NCCL) + KF \texttt{k\_collide}} & --- & --- & --- & \textbf{0.202\,s (13.7$\times$, 17.3\,min)} \\
    \bottomrule
  \end{tabular}}
\end{table*}

\subsection{Cross-Simulator Transfer and Policy Quality}
\label{app:wuji_xeval}

We evaluated every policy in both simulators with 512 hands, deterministic actions, 60\,s episodes and self-collision enabled (Table~\ref{tab:app_wuji_xeval}). The simulators use different contact algorithms and time steps. \MMP{} uses 5\,ms substeps and PhysX uses TGS at 10\,ms. In Isaac~Lab, the four final BF16 policies trained in \MMP{} averaged 29.1--30.3 goals per episode, compared with 28.53 for the Isaac~Lab policy. Their drop rates ranged from 0.2\% to 2.0\%, compared with 1.6\% for the baseline. The single-GPU BF16 policy with the optimized collision kernel averaged 30.75 goals in \MMP{} and 30.25 in Isaac~Lab, with 0.2\% drops in both. These comparisons are descriptive because we have only one training seed per configuration.

\newpage
\noindent\textbf{Contact accuracy.} Compared with the full CUDA hull test, the hull--cube contact error was 0.15\,mm at the median and 1.1\,mm at the 95th percentile. We found no missed penetrating pairs in this test. For the self-collision capsules, the median difference from GJK/EPA was 0.6\,mm.

\newpage
\noindent\textbf{Numerical checks.} In FP32, the relative error between \texttt{MMP\_PPO} and \texttt{rsl\_rl}~5.4.1 was at most $4\times10^{-8}$ for log probabilities, normalization statistics, losses and parameters after an update. Deterministic actions agreed with \texttt{rsl\_rl} to $3\times10^{-6}$ and with the exported \texttt{policy.onnx} to $2\times10^{-6}$. We also tested the contact rows and the optimized \texttt{k\_collide} kernel and ran \texttt{compute-sanitizer}. Pruning self-collision pairs gave bitwise identical results over 500 steps in 4,096 worlds.

\clearpage
\section{Rendering with TinyPathTracer}
\label{app:pathtracer}

The OpenGL rasterizer and CUDA \texttt{TinyPathTracer} in \texttt{pytinyopengl3} share GPU instance buffers for interactive and headless rendering. The path tracer builds a bounding volume hierarchy and traces rays without OptiX. \texttt{pytinydiffsim} ships kernels for \texttt{sm\_75} through \texttt{sm\_120} and supports runtime compilation with NVRTC.

\begin{itemize}
  \item \textbf{Shading.} The renderer supports diffuse, metallic, dielectric and clear-coated surfaces, analytic spheres and emissive meshes. Lighting options include area lamps, a sun disk and a sky gradient. We can adjust exposure, contrast and saturation and select ACES, Reinhard or clamped tone mapping.
  \item \textbf{Sampling.} By default the path tracer samples at half resolution along each axis and upsamples temporally. An \emph{\`a trous} filter makes one to six passes with separate histories for diffuse and reflected light. When the camera and scene are static, the renderer averages successive frames. The panel (\texttt{H}) shows the albedo and normal buffers.
  \item \textbf{Parallel rendering.} With \texttt{second\_device} enabled, the renderer divides rows between two GPUs according to measured shading time. Tiled rendering allows a different camera and lights in each environment (Fig.~\ref{fig:app_wuji}a). Headless EGL supports still images and NVENC video capture.
\end{itemize}

\begin{figure}[!ht]
  \centering
  \begin{minipage}[t]{0.558\linewidth}
    \centering
    \includegraphics[height=2.55cm,width=\linewidth,keepaspectratio]{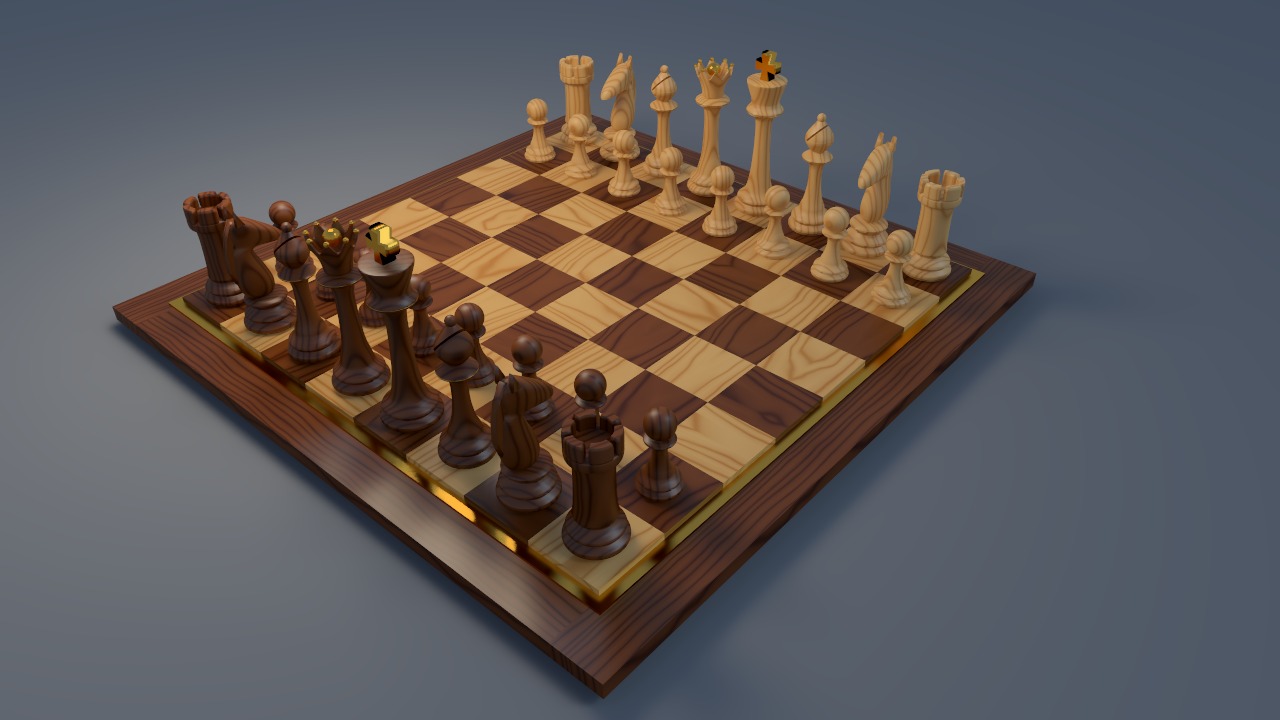}\\[1pt]
    {\scriptsize (a) \texttt{chess}: 173\,FPS (107 native)}
  \end{minipage}\hfill
  \begin{minipage}[t]{0.422\linewidth}
    \centering
    \includegraphics[height=2.55cm,width=\linewidth,keepaspectratio]{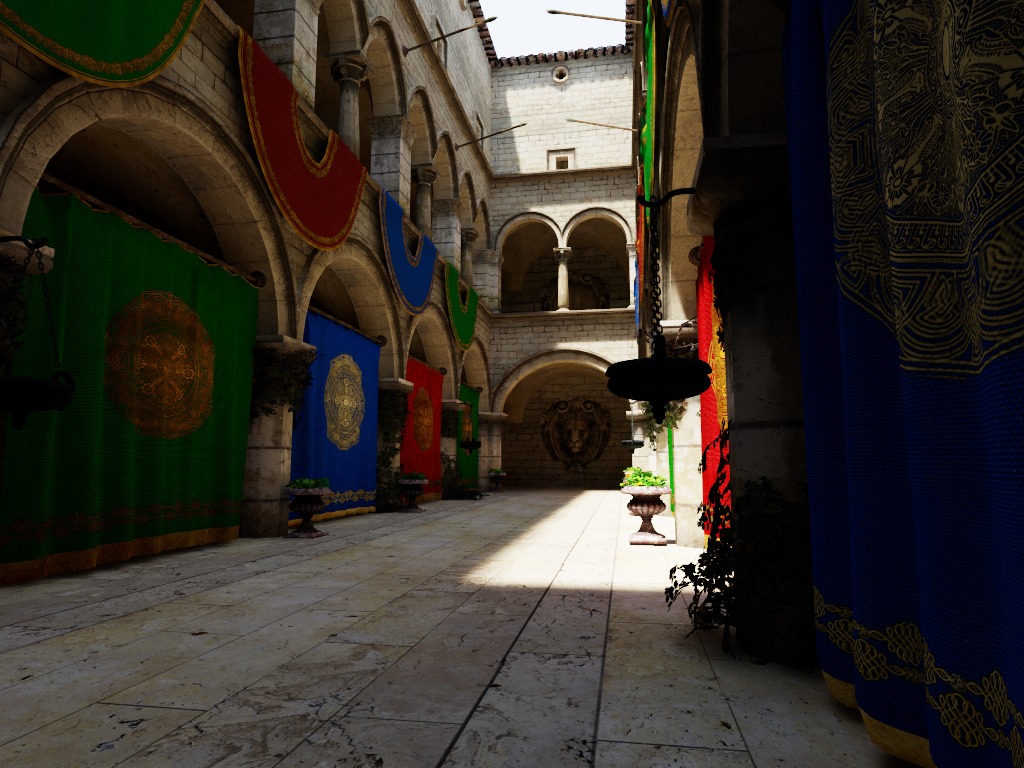}\\[1pt]
    {\scriptsize (b) \texttt{sponza}: 126\,FPS (79 native)}
  \end{minipage}\\[4pt]
  \includegraphics[width=0.75\linewidth]{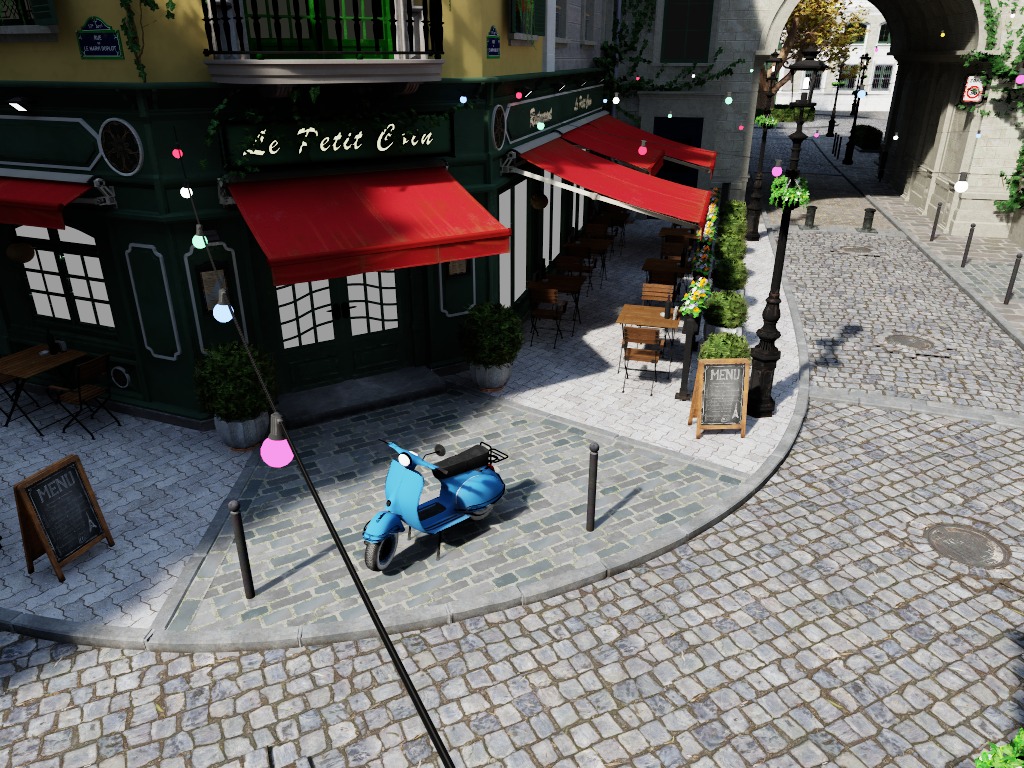}\\[1pt]
  {\scriptsize (c) \texttt{bistro}: 40\,FPS default (20\,FPS native at $1024\times 768$)}
  \caption{Sample scenes from \texttt{pathtracer\_demo.py} on one RTX~5090 (5\,s interactive averages at default resolutions: $1280\times 720$ for \texttt{chess}, $1024\times 768$ for \texttt{sponza}/\texttt{bistro}; 128-frame native stills). (a)~Procedural chess (\copyright{} NVIDIA, Apache-2.0): clear-coat wood, metallic accents, Reinhard tone mapping. (b)~Crytek Sponza (\copyright{} Frank Meinl, Crytek, CC~BY~3.0): multi-bounce indirect GI. (c)~Amazon Lumberyard Bistro (\copyright{} 2017 Amazon, CC~BY~4.0; 1,615 shapes): morning sun, ACES tone mapping.}
  \label{fig:app_pathtracer}
\end{figure}

\textbf{Examples.} The demo includes procedural scenes and cached models from the Computer Graphics Archive.
\begin{lstlisting}[style=mmpsh]
# Interactive (H: panel, V: denoise, T: scale
# 0.5/0.75/1.0, G: 1/2 GPUs, P: save PNG)
python pathtracer_demo.py bistro
# Headless benchmark & PNG capture at defaults
python pathtracer_demo.py chess --headless 128 \
  --save chess.png
\end{lstlisting}
\noindent\begin{minipage}{\columnwidth}
The following Python example renders one frame and reads back the pixels from an existing scene.
\begin{lstlisting}[style=mmppy]
renderer.enable_path_tracer()
pt = renderer.path_tracer
pt.set_default_lights(sun=1.0, sky=1.0)
pt.tonemap = pytinyopengl3.TONEMAP_ACES
pt.denoise = True
pt.second_device = 1   # 2nd GPU (-1: off)
renderer.render_scene()
rgba = pt.read_pixels()  # H x W x 4 uint8
\end{lstlisting}
\end{minipage}
\vspace{4pt}

\noindent\textbf{Single-GPU throughput.} We varied the internal rendering scale while keeping the output resolution fixed (Table~\ref{tab:app_pathtracer}). For the \texttt{bistro} scene, increasing the scale from 0.5 to 1.0 increased the frame time from 25.24 to 49.91\,ms.

\begin{table}[!ht]
  \centering
  \caption{Interactive \textup{\texttt{pathtracer\_demo.py}} throughput on one RTX~5090 (\textup{\texttt{{-}{-}idle 100000 {-}{-}second-gpu -1}}, 5\,s average at default resolutions).}
  \label{tab:app_pathtracer}
  \resizebox{\linewidth}{!}{%
  \begin{tabular}{@{}llccc@{}}
    \toprule
    Scene & Resolution & \texttt{scale=0.5} (default) & \texttt{scale=0.75} (\texttt{T}) & \texttt{scale=1.0} (\texttt{T} native) \\
    \midrule
    \texttt{chess}  & $1280\times 720$ & \textbf{173\,FPS} (5.78\,ms) & \textbf{137\,FPS} (7.29\,ms) & \textbf{107\,FPS} (9.32\,ms) \\
    \texttt{sponza} & $1024\times 768$ & \textbf{126\,FPS} (7.94\,ms) & \textbf{103\,FPS} (9.71\,ms) & \textbf{79\,FPS} (12.69\,ms) \\
    \texttt{bistro} & $1024\times 768$ & \textbf{40\,FPS} (25.24\,ms) & \textbf{28\,FPS} (35.59\,ms) & \textbf{20\,FPS} (49.91\,ms) \\
    \bottomrule
  \end{tabular}}
\end{table}

\begin{figure}[!b]
  \centering
  \includegraphics[width=0.84\linewidth]{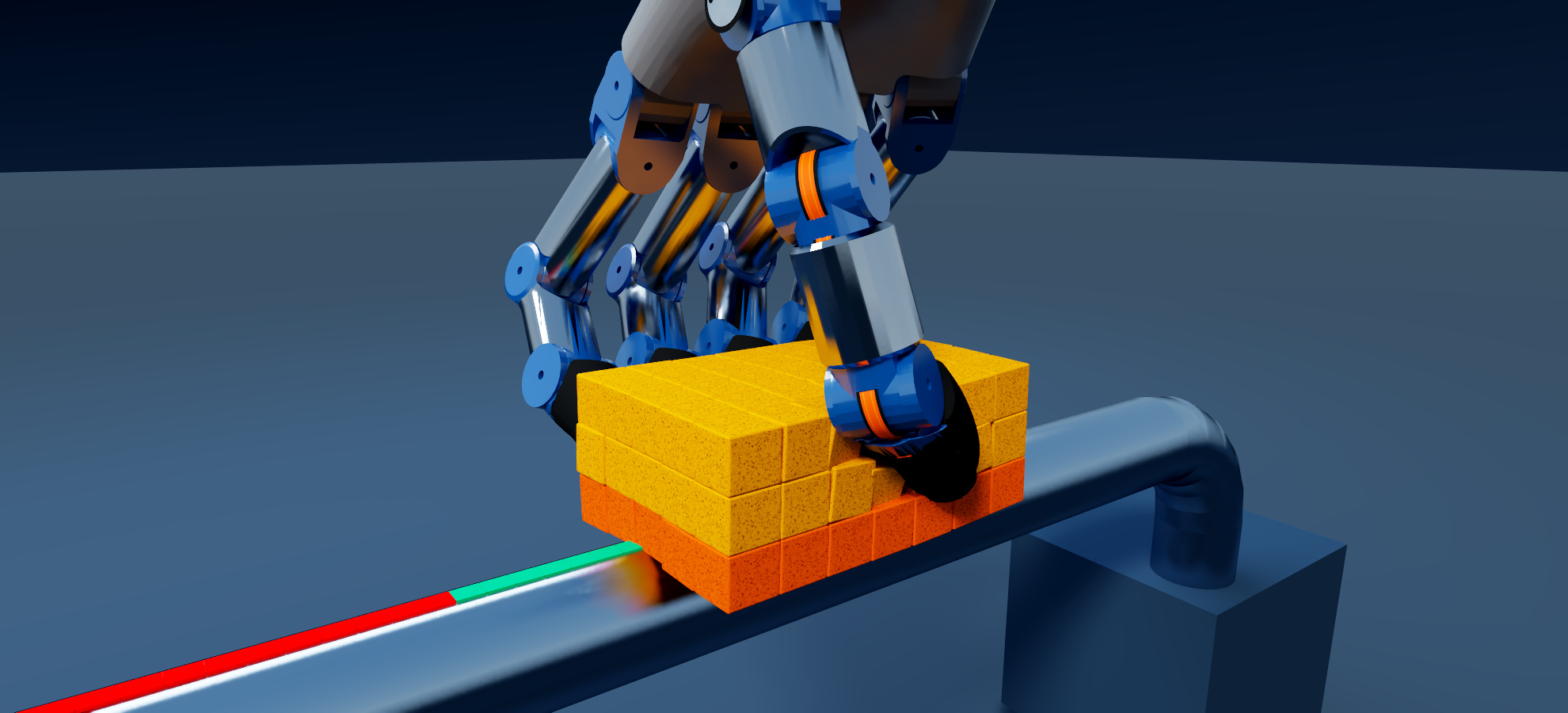}
  \caption{Wuji Hand~2 wipes a bar from RoboSimStudio~\cite{chen2026robosimstudio}. TDS TinyPathTracer shows the neo-Hookean sponge (105 nodes, 288 tetrahedra). Green marks where sponge nodes slid along the bar.}
  \label{fig:sponge_rub}
\end{figure}

\textbf{Finite element models (FEM).} In \texttt{sponge\_rub.py}, all five models covered the 40 marked segments with the same prescribed hand motion and PGS settings (Fig.~\ref{fig:sponge_rub}). We measured RMS node deviation from a 128-iteration neo-Hookean reference over the 102-frame wipe. Replacing 32-iteration neo-Hookean FEM with 24 elastic modes cut median physics time from \SpongeNeoMs{} to \SpongeReducedMs\,ms per frame but raised deviation from \SpongeNeoRms{} to \SpongeReducedRms\,mm. Corotated FEM took \SpongeCorotatedMs\,ms (\SpongeCorotatedRms\,mm). With eight NeDO~\cite{zhou2026nedo} iterations, assigning half the volume penalty to 16 XPBD sweeps reduced deviation from \SpongeNedoRms{} to \SpongeHybridRms\,mm and raised time from \SpongeNedoMs{} to \SpongeHybridMs\,ms. Timings cover physics only (three runs each, RTX~5090, 60\,Hz, 24 substeps per frame).

\FloatBarrier
\clearpage
\section{Reproducing the AgileX PiPER cell}
\label{app:piperhardware}

The cell in Fig.~1(b) combines a six-axis PiPER, its parallel gripper, two ZED Mini cameras and a printed NIST Task Board~1. We added a wrist mount, a calibrated frame model, a joint-impedance interface and a CUDA marker detector. The drives respond to disturbances between camera frames.

\subsection{Physical assembly and calibration}
We attached the wrist camera to the gripper housing with the printed \texttt{ZED\_Mini-Piper-Mount\_new2.stl} bracket. Its two slots are about 56\,mm apart along the gripper's $y$ axis. The bracket sits on the $-x$ side and the camera looks along $+z$. We include the camera and bracket in the arm model. A second camera observes the board from outside the arm. In our dual-camera configuration the wrist delivers $1280\!\times\!720$ images at 30\,Hz and the external camera $2208\!\times\!1242$ at 15\,Hz. We identify them by serial number and use rectified intrinsics for the selected resolution and image orientation.

Let $^A T_B$ map coordinates from frame $B$ to $A$. With world $W$, arm base $B$, gripper $G$, wrist optical frame $C$ and board $D$, the projection uses
\begin{align}
 {}^W T_C(t) &= {}^W T_B\,{}^B T_G(q(t)+\delta q)\,{}^G T_C,\\
 {}^C p &= ({}^W T_C(t))^{-1}\,{}^W T_D\,{}^D p .
\end{align}
For synchronized comparison, interpolate the encoder readings to image time $t$. We fitted the joint zero corrections $\delta q$ and mount transform with \PcFrames{} views (Sec.~\ref{sec:piperexp}). In one calibrated cell, the optical center in $G$ was $(-48.63,32.59,53.00)$\,mm. The six angle corrections in degrees were $(0,-5.389,-1.963,-0.246,2.037,0)$. These values describe a particular assembly. Refit after changing the mount, pedestal or board. One contact constrains height locally. Separated touches and marker views constrain tilt and in-plane position.

The second plate revision carries four 30\,mm and twelve 20\,mm markers. The first had only four markers, with a different layout. We pair each print with its own \texttt{markers.json} and check projections on held-out views. A low reprojection error for one camera does not measure tool-to-hole error.

\subsection{Drive matching and contact feedback}
The controller in \texttt{piper\_mit.py} uses PiPER's MIT mode for joint impedance. It converts model targets to drive coordinates, compensates gravity using the mounted tool model and requests zero reference velocity. The host schedules six commands every 5\,ms over a 1\,Mbit/s CAN bus. The drives close the feedback loop locally. The policy period is 40\,ms. The parallel gripper receives separate total-opening and effort commands.

\begin{table}[!ht]
\centering
\caption{PiPER interface parameters in the controller source. Each column gives per-axis values. Drive inputs depend on the arm and firmware.}
\label{tab:piperinterface}
\small
\begin{tabular}{@{}lrrr@{}}
\toprule
Quantity & J1--3 & J4--5 & J6\\
\midrule
Desired stiffness (N\,m/rad) & 200 & 60 & 30\\
Stiffness per drive gain unit & 28 & 1.6 & 1.6\\
Damping input (drive units) & 0.05 & 0.2 & 0.2\\
Gravity torque per input unit (N\,m) & 4 & 1 & 1\\
Torque per ampere (N\,m/A) & 4.725 & 0.95844 & 0.95844\\
\bottomrule
\end{tabular}
\end{table}

We estimated gain conversions from joint deflection under load, changes in gravity feed-forward and step responses. We used the J4--5 stiffness conversion for J6 and assumed unit gravity scaling for the lightly loaded wrist. The controller tracks slow drive-to-encoder offset changes on J2--3 and keeps the initial wrist offsets to avoid following backlash. These drive offsets are separate from $\delta q$ in the geometric calibration.

For a quasi-static load estimate we solve a regularized least-squares problem $J_v^\top f \simeq g(q)-K_I I$, with translational Jacobian $J_v$, gravity torque $g$, signed currents $I$ and the conversion $K_I$ in Table~\ref{tab:piperinterface}. Friction, acceleration and payload errors also contribute to this residual. A separate target limiter bounds joint lead. The recorded half-speed gear lift used a 25\,N target clamp. The peak in Sec.~\ref{sec:piperexp} is a current-derived estimate. The replay linearly interpolated simulated arm references while keeping impedance feedback active.

\subsection{CUDA ArUco and host pose estimation}
The detector in \texttt{aruco\_cuda.py} accepts the ZED image in GPU memory. We compile the kernels with NVRTC and replay a CUDA graph for each frame. Adaptive thresholds of both polarities support white markers on a dark plate. Connected components yield quadrilateral candidates. We sample their sides, refine the corners, decode the cells and test rotations against the ArUco $4\!\times\!4$ dictionary of 50 codes.

The detector copies a fixed 2,576-byte buffer to the host for pose estimation. It holds a 16-byte header and up to 64 records of 40 bytes each, with ID, decoding error and four image corners. The host solves perspective-$n$-point using known marker geometry. For ambiguous planar solutions it can compare projected part silhouettes (Sec.~\ref{sec:tracking}). Display and recording may copy images separately. To repeat the checks, log exposure timestamps, intrinsics, marker corners, joint angles and currents together. Compare views at the same time before attributing disagreement to contact or slip.

\subsection{Checking a rebuilt cell}
Compare measured wrist markers with their projections at unseen poses. Refit the external camera after each move and test on withheld markers. For a known resting contact, compare the lowest pad point with the local board plane. Wrist tilt can leave the pad center above the plane. Measure unloaded current residuals in both motion directions and validate load estimates against an independent force reference.

\FloatBarrier
\clearpage
\section{Selecting a simulated PiPER rollout from an observed scene}
\label{app:piperzoom}

A single measured scene can lead to very different outcomes. We use an interactive preview to inspect the distribution of motions before choosing one to examine closely. Here the PiPER starts beside the P16 rectangular peg, which lies flat on the printed board. The task includes picking up the peg, turning it upright, seating it in the matching socket, releasing it and withdrawing the gripper.

\begin{figure}[!ht]
\centering
\includegraphics[width=\columnwidth]{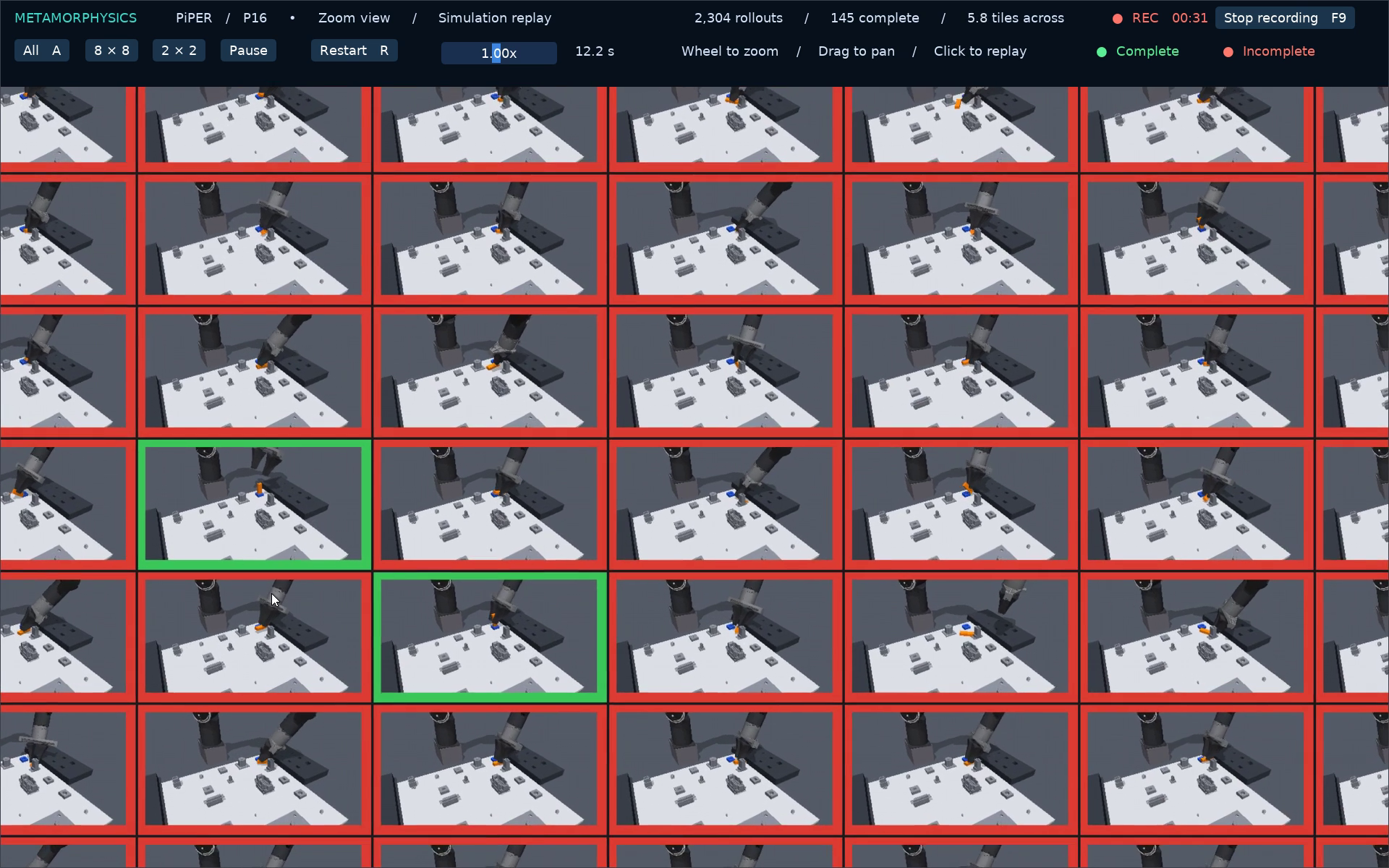}
\caption{Zoom view during the operator's recorded session. This is a magnified region of the $48\times48$ grid. Each tile plays a different simulation. After the first pass a green border marks completion and a red border marks an incomplete attempt.}
\label{fig:piperzoomgrid}
\end{figure}

\subsection{From observation to parallel simulation}
We saved joint feedback, jaw opening, camera intrinsics, timestamps and marker corners. We used the arm calibration estimated from multiple wrist views and estimated the peg pose from its two visible tags. The external camera reported a calibration warning. Occlusion prevented individual frames from passing our board registration check. For this simulation we instead fitted six board tags using their median corners over 53 frames. We obtained 1.51 pixels RMS for the board and 0.70 pixels for the peg. These are fit residuals in one camera.

We checked the initial pose for intersections. A simulated 4\,mm socket absent at the peg location overlapped it by 7.67\,mm. We discarded that batch, removed the extra fixture and repeated the collision check before running the preview. Other fixtures follow the simulated task model. The scene approximates the measured setup.

We initialized 2,304 environments from the same estimated state. The policy sampled actions at 25\,Hz with synthetic wrist and external tracker observations. The tracker approximates visibility and noise. The recorded camera images initialize the scene and do not supply future observations. We used four collision updates per action, 16 solver substeps per update and a 0.02\,mm DaT skin on the peg and socket. Each attempt had up to 375 policy steps followed by 80 verification steps after a release trigger.

\subsection{From the grid to a single replay}
Save the poses, termination ticks, outcome flags, simulation period and scene XML with \texttt{zoom\_grid.save\_rollouts}. Open \emph{Zoom view} in replay mode. Scroll over a point to magnify it, drag to pan and click a tile to replay it from the beginning. The viewer assigns episodes in rings from the center. Save the episode identifier with the tile coordinates and the source archive to reproduce the choice. Our replay window records its own framebuffer and logs the selection.

\begin{figure}[!ht]
\centering
\includegraphics[width=\columnwidth]{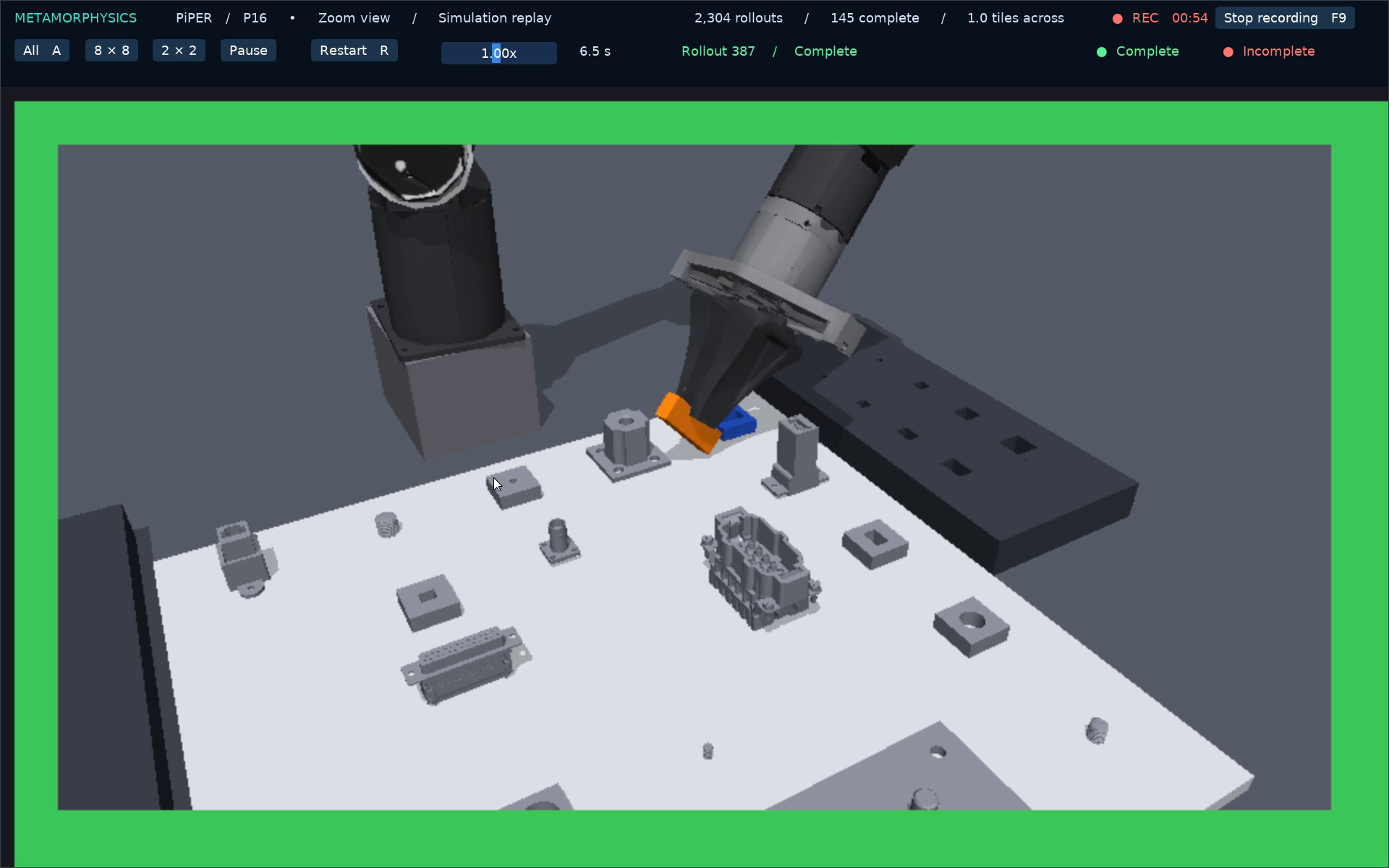}\\[2pt]
\includegraphics[width=.49\columnwidth]{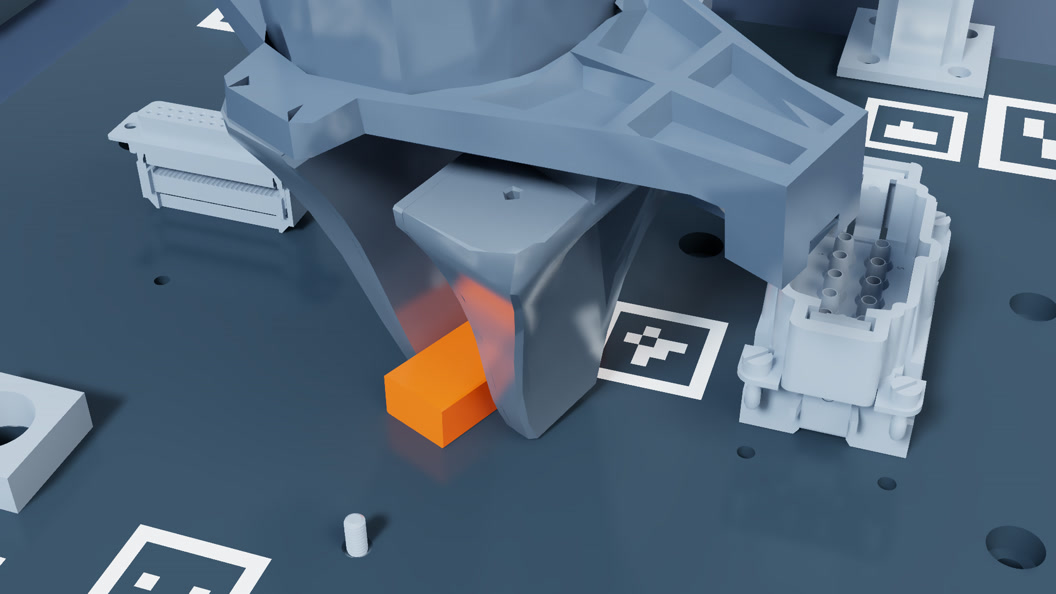}\hfill
\includegraphics[width=.49\columnwidth]{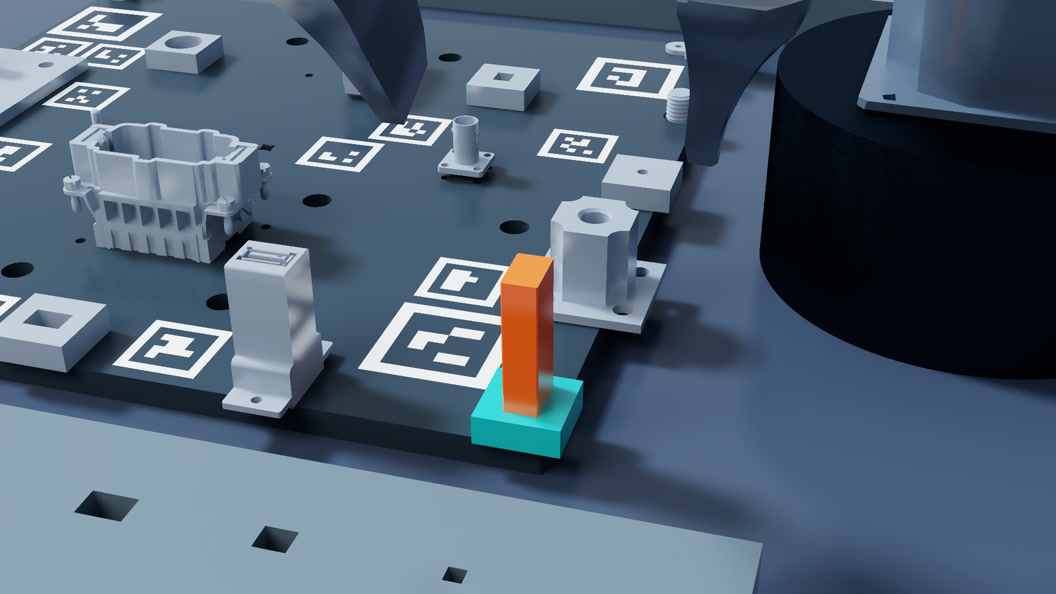}
\caption{The operator selected rollout 387 at row 33, column 17 (zero-based). The screenshot above shows the interactive replay. The TDS path tracer below renders the grasp and the released peg from the same saved joint and free-body states.}
\label{fig:piperzoomchoice}
\end{figure}

\subsection{Check the choice independently}
We counted 2,292 lifts and 145 completions (6.3\%). Completion requires a lift, a stable seat with the jaws open, at least 55\,mm of withdrawal, separation from the tool and no simulated stop. During the final check, both axial test points must be within 1\,mm of their goals, with yaw and tilt errors below $3^\circ$. This fraction describes stochastic attempts from one start. A selected video cannot estimate performance across placements.

Rollout 387 put the peg down near the rim and grasped it again. It finished seating as the fingers opened. Its maximum two-point error during the last second was 0.31\,mm. A separate 25\,Hz geometry check found 0.021\,mm peak peg--socket overlap and 3.68\,mm peak finger--peg overlap. Only seven completions passed the stricter 1\,mm overlap screen across all tested pairs. These discrete checks cannot bound contact between samples or predict physical forces. We used the chosen episode for visualization only. No pickup was commanded from the preview.

\FloatBarrier
\clearpage
\section{Accelerating PPO and Designing a Physics Curriculum}
\label{app:training}

A working task in Newton Physics~\cite{newton2025}, MuJoCo Warp~\cite{mujocowarp2025} or Isaac Lab~\cite{mittal2025isaaclab} gives a coding agent a reference for testing each optimization. Keep the original PyTorch PPO trainer and evaluator. Once the task is fixed, specialize the stages that limit throughput. Measure time to meet score and failure thresholds on held-out scenarios.

\subsection{Measure one update and save a reference rollout}

\textbf{1. Time the whole loop.} Fix the GPU, number of environments $N$, rollout length $T$, control period, network and PPO settings. After warm-up, use CUDA events to time physics, task logic, inference and learning separately. Synchronize before and after $K$ updates. Divide $KNT$ by elapsed seconds to get policy transitions per second. Count an action held over four physics steps once. Report setup, capture and checkpoint costs separately.

\textbf{2. Save a small test case.} Record the resolved task configuration, checkpoint, initial states, random draws and actions through a reset. Include one failure and one time limit. Save actor and critic observations, each reward term, termination flags and the observation used to bootstrap the value. Replay the actions with noise disabled first, then restore noise, delays and randomization. Compare the first differing quantity before comparing long trajectories.

\subsection{Change one component at a time}

\textbf{3. Move task logic onto the GPU.} In Isaac Lab, trace one action through scaling, joint ordering, drive targets, physics substeps, sensors, rewards and resets. Port those operations in the same order. In our Go2 example, compare \texttt{go2\_env.py} with \texttt{go2\_task.py}. Three Warp kernels write targets, sample contacts at each substep and compute rewards, masked resets and observations. Use views of the simulator's device arrays and retain separate termination and timeout masks. Rerun PyTorch PPO to measure this change alone.

\textbf{4. If physics dominates, try \MMP{}.} For Go2 we kept the collision pipeline from Newton Physics. In \texttt{go2\_mmp.py}, we map its body indices, contact points, normals and signed distances into \MMP{}'s solver. Match joint frames, masses, armatures, gains and torque limits. Test free motion and a joint step response, then check force direction and friction on a resting and a sliding foot.

For a fixed articulation, follow \texttt{go2\_tds.py}. Define a \texttt{tds\_bake.World}, add the robot and contact pairs, call \texttt{tds\_bake.bake} once, then create a CUDA batch and bind its state and target arrays. Keep the PyTorch learner for this test. The baked Go2 uses only four foot spheres against the ground. Record any such simplification and retest falls and body contacts in the original simulator.

For many rigid objects, try one bake with per-world mass and inertia. In \texttt{MMP\_Dex}, \texttt{model.py} builds one robot and a free body. A contact kernel selects each object's geometry.

\textbf{5. If PPO dominates, keep the simulator fixed.} Try Warp PPO with MuJoCo Warp from the root of \href{https://github.com/eric-heiden/warp-rl-benchmarks}{\texttt{eric-heiden/warp-rl-benchmarks}}.

\begin{lstlisting}[style=mmpsh]
cd mujoco_playground
PYTHONPATH=../warp-playground .venv/bin/python \
    -m wpg.train --env CartpoleBalance --iterations 200
\end{lstlisting}

In \texttt{warp-playground}, follow \texttt{VENDORED.md} to export the cube task. Run \texttt{bench/validate\_pick.py} to compare PyTorch and Warp from identical states. In \texttt{wpg/envs/pick\_cube.py}, \texttt{step(actions)} updates observations, rewards, termination flags and timeouts in place for \texttt{wpg/ppo.py}. For \MMP{}, compare \texttt{train\_wpg.py} with \texttt{train\_mmp\_ppo.py}.

Replay one FP32 minibatch with identical weights. Compare log probabilities, values, advantages, losses, normalizers and parameters after one Adam step. Then test TF32 or BF16.

\textbf{6. Capture one update.} Capture rollout, advantages and PPO epochs in one CUDA graph with fixed buffers. Keep random counters and learning rates on the GPU. Log outside capture. Compare two replays with eager execution across a reset. Check for stale inputs, repeated samples and contact buffer overflow.

\subsection{Timing two learners on the same baked Go2}

In \MMP{} revision \texttt{4991b43}, set \texttt{MMP\_PPO\_CUTLASS} to the CUTLASS checkout. Both runs start from scratch. The template supplies the checkpoint format.

\begin{lstlisting}[style=mmpsh]
cd examples/Metamorphysics/python/go2
python train_go2.py --backend tds --iterations 500 \
    --seed 701 --log-dir trial/torch
python train_mmp_ppo.py --backend tds --iterations 500 \
    --seed 701 --template trial/torch/final.pt \
    --log-dir trial/cuda
\end{lstlisting}

Read wall time from \texttt{result.json}. For equal transitions, count the warm-up update and save before the CUDA and Warp trainers' 20 extra timing replays.

Use \texttt{cross\_eval.sh} to compare falls and tracking errors under identical commands in both \MMP{} variants and the original Isaac Lab task (Newton Physics with MuJoCo Warp).

On baked \MMP{}, training took \GoBakedWall\,s with PyTorch, \GoBakedWpgWall\,s with Warp PPO and \GoBakedCutlassWallTwo\,s with CUDA PPO (Table~\ref{tab:go2}). The \GoBakedCutlassSpeedup$\times$ comparison also changes the simulator.

\subsection{Instructions for a coding agent}

Supply commands, paths and revisions. For PyBullet, try Bullet~4's partial compatibility layer (\texttt{pybullet\_emu}). Ask the agent to port bottlenecks to the native \texttt{metamorphysics} module and test against the original script.

\begin{lstlisting}[style=mmpbase]
Profile <baseline>. Trace one step and PPO update
in <task> and <reference>. List the files and
buffers that correspond. Port the most expensive
stage behind a flag. Keep the original defaults.
Replay <trace> and report the first mismatch.
Test both policies in <original task>. Return the
patch, commands, timings, scores and failure counts.
\end{lstlisting}

Agents can split tests, simulation and PPO. Agree on shapes, units and reset order. Time each change on an idle GPU.

\clearpage
\subsection{Choosing what to change during training}
\label{app:curriculumtips}

An \emph{environment curriculum} changes the tasks the policy encounters. A \emph{physics curriculum} changes how the simulator computes their dynamics. A \emph{neural network curriculum} changes the capacity of the actor or critic. Vary one schedule at a time. The file names below refer to our research checkouts.

\textbf{Environment difficulty.} Early ViSiR-Parkour students walked around the ladder. We counted bypasses as failures, trained on progressively harder ladders and sampled starts near obstacles. Under \texttt{mmp\_visir\_parkour/train}, see \texttt{terrain.py} for sampling, \texttt{a2\_task.py} for resets and rewards, and \texttt{train\_a2.py} for CUDA PPO. Save a bypass trajectory to test the evaluator. Check transfer with the original geometry. Of 32 starts the student finished 23 in GPU \MMP{} and six in MuJoCo (App.~\ref{app:parkour}).

\textbf{Physics fidelity on Wuji Hand~2.} In a separate experiment from App.~\ref{app:wuji}, we changed the maximum contact points per hand hull--cube pair. We kept all 27 hulls and self-contact. A single point removes the twist friction row. With two points, we kept the deepest point and the one farthest from it. The three-stage schedule used one point for 500 updates, two for 2,500 and four for the final 2,000. The two-stage schedule started with two and switched after 3,000 updates.

\begin{table}[!ht]
  \centering
  \caption{Wuji Hand~2 contact schedules. Each run used 16,384 hands, 40 steps per update and 5,000 BF16 CUDA PPO updates. Goals and drop rates use the same 49,152 randomized first episodes per policy in the four-point model, each lasting up to 50\,s. A drop ends the episode.}
  \label{tab:wuji_curriculum}
  {\footnotesize
\begin{tabular}{@{}lrrr@{}}
\toprule
Points per pair & Train (s) & Goals & Drops (\%) \\
\midrule
4 & 1,450.8 & 22.79 & 5.36 \\
2 & 1,285.4 & 23.33 & 7.20 \\
2$\to$4 & 1,304.0 & 22.39 & 6.48 \\
1$\to$2$\to$4 & 1,289.6 & 22.79 & 6.42 \\
\bottomrule
\end{tabular}
}
\end{table}

The three-stage run took \WujiTimeSaved\% less time than fixed four-point training. Both averaged 22.79 goals to two decimals, yet drops increased from 5.36\% to 6.42\% (Table~\ref{tab:wuji_curriculum}). Two points throughout gave the most goals and the most drops. We used one training seed per schedule. The fixed and staged runs used different RTX~5090 cards. Timings include logging and switches. Evaluation repeats cannot measure variation across training seeds.

For a hand task, compare \texttt{wuji-isaaclab}~\cite{wuji2026isaaclab} with our \texttt{Wuji-Hand2-Metamorphysics} implementation. Use \texttt{tests/test\_mmp\_ppo\_rsl.py} to check learner agreement. At a physics switch, retain the policy, optimizer, normalization statistics, physical state and observation history. Clear incompatible contact caches, rebuild contacts and recapture the graph. Check the state before and after each switch.

Before advancing, test grasp retention under disturbances in the next model. If the policy drops the cube, try a smaller change in contact count.

\textbf{Solver settings.} Hold geometry and time step fixed. Try fewer PGS iterations early in training, then increase the count. Test a solver switch separately. On MicroDuck, we kept the sole geometry fixed when switching from PGS to primal Newton after a gait check (App.~\ref{app:physicscurriculum}). Compare each schedule with training on each fixed model, including the cheapest one.

\textbf{Preliminary throughput on Rizon--Sharpa.} We compared \href{https://github.com/NVlabs/Dex}{Dex} in Isaac Lab with \texttt{MMP\_Dex} on one RTX~5090 using 4,096 environments. For recurrent peg insertion, each PPO update included 16 steps and four epochs. Median update time was \DexIsaacSeconds\,s in Isaac Lab and \DexMmpSeconds\,s in \MMP{} (\DexInsertionSpeedup$\times$). We used the last 18 Isaac Lab updates and four groups of ten synchronized \MMP{} updates after critic warm-up.

For lifting, both implementations used the same actor and critic MLP widths, 24 steps and five epochs. Over the last 18 updates, median times gave \MMP{} speedups of \DexLiftTf$\times$ in TF32 and \DexLiftBf$\times$ in BF16. These ratios measure rollout and PPO throughput. Controllers, contacts, initialization, precision and learners differ. Time to a common success rate remains under study.

\textbf{Profiling network capacity.} In a separate BF16 peg test with 2,048 environments on a shared RTX~5090, network choice affected update time more than contact refinement. With standard contacts, median updates took \DexMlpMs\,ms for the MLP, \DexSmallMs{} and \DexWideMs\,ms for the growing networks with 256 and 512 actor LSTM cells, and \DexFullMs\,ms for the full recurrent model. Finer contacts raised the latter to \DexFineMs\,ms. These timings motivate testing a smaller network early in training.

Net2Net~\cite{chen2016net2net} widens or deepens a network while preserving its function. GrowNN~\cite{fehring2025growth} applies progressive growth to reinforcement learning.

\textbf{Growing the network.} In \texttt{MMP\_Dex}, \texttt{grow\_peg.py} retains the feed-forward paths and adds a 256-cell LSTM to the actor and a 512-cell LSTM to the critic. New output connections start at zero. To double the widths, copy the gates and normalization parameters. Keep Adam moments for existing parameters and zero them for new ones. Replay identical histories including resets. Check action means, standard deviations and critic values before recapturing the update.

In \texttt{curriculum\_trial.py}, three branches share a checkpoint. One keeps the original network, one adds recurrence and one adds recurrence followed by widening. Match seeds and physics schedules. Include conversion and capture costs.

\textbf{Time to task success.} Define the required sequence up front. For example, \texttt{score\_sequence.py} checks pickup, lift and seating of both peg tips. Add a release check if required. Score the first episode from each held-out start at every checkpoint.

For a combined trial, give the agent a common budget.
\begin{lstlisting}[style=mmpbase]
Keep the final task and evaluator fixed. Run fixed
small and full models, then vary task difficulty,
physics and network size one at a time. Log each
switch and its cost. Compare matched seeds at equal
transitions and equal wall time. Test the combined
schedule last. Report time to <success target> and
all runs that miss it within <budget>.
\end{lstlisting}

\FloatBarrier
\clearpage
\section{Relation to Real2Sim2Real Coding Agents and Approximate World Models}
\label{app:r2s2r}

Piriyakulkij et al.~\cite{piriyakulkij2026imperfect} ask when an approximate simulator is accurate enough to guide a robot. Their coding agent writes a simulator and tests a policy on eight variants sampled from a distribution over models. It also generates monitors that can stop execution as soon as a trajectory leaves the range of behavior seen in simulation.

In the Piper cell we start with a geometric model calibrated from touch, vision and joint measurements (Sec.~\ref{sec:calibration}). We run \PpPreview{} rollouts from a single snapshot with different realizations of perception noise. A change of more than \PcSceneTol\,mm in the position of the arm or a tracked part invalidates the preview (Sec.~\ref{sec:active}). If the part is hard to see, we can also search for a better view.

An approximate model can be useful if it ranks the available actions correctly. A fixed tray may suffice to compare camera views, for example, but sampling more pose estimates cannot reveal what happens when the gripper pushes the tray aside. We found this discrepancy by comparing synchronized camera and joint recordings with the simulated motion (Sec.~\ref{sec:piperexp}). The insertion tests in App.~\ref{app:commandpreview} show how even the preferred command scale can change across simulators. Table~\ref{tab:app_r2s2r} contrasts what each approach varies and monitors.

\begin{table}[!ht]
  \centering
  \caption{How two systems use simulation before and during execution. The tasks and sources of uncertainty differ, so the sample counts do not measure relative throughput.}
  \label{tab:app_r2s2r}
  \resizebox{\columnwidth}{!}{%
  \begin{tabular}{@{}lll@{}}
    \toprule
    & Coding agents~\cite{piriyakulkij2026imperfect} & \MMP{} in the Piper cell \\
    \midrule
    Model & Generated simulator code & Calibrated physics model \\
    Preview & 8 model variants & \PpPreview{} noisy rollouts \\
    Observations & Labeled point clouds & Touch, stereo, joint states \\
    Tasks & Kitchen manipulation & Grasping and assembly \\
    Monitoring & Execution prefixes & Force, slip, pose error \\
    Updates & Revise code and priors & Track parts, refit parameters \\
    \bottomrule
  \end{tabular}}
\end{table}

\end{document}